\pdfoutput=1

\documentclass[10pt,twocolumn,letterpaper]{article}

\usepackage[pagenumbers]{cvpr} %

\usepackage{microtype}

\usepackage[dvipsnames]{xcolor}
\usepackage{amsmath}
\usepackage{amsthm}
\usepackage{amsfonts}
\usepackage{amssymb}
\usepackage{graphicx}
\usepackage{adjustbox}
\usepackage{multicol}
\usepackage{mathtools}
\usepackage{bm}
\usepackage{caption}
\usepackage{subcaption}
\usepackage{multirow}
\usepackage{tikz}
\usetikzlibrary{arrows.meta, positioning, shapes.geometric}

\theoremstyle{definition}

\usepackage{array}
\usepackage{pifont}
\usepackage{threeparttable}
\usepackage{booktabs}
\definecolor{darkgreen}{rgb}{0.0, 0.5, 0.0}
\newcommand{\cmark}{\ding{51}}
\newcommand{\xmark}{\ding{55}}

\makeatletter
\renewcommand\paragraph{\@startsection{paragraph}{4}{\z@}%
  {6pt \@plus 2pt \@minus 2pt}{-1em}{\normalfont\normalsize\bfseries}}
\makeatother

\definecolor{cvprblue}{rgb}{0.21,0.49,0.74}
\usepackage[pagebackref,breaklinks,colorlinks,allcolors=cvprblue]{hyperref}
\usepackage{adjustbox}
\usepackage{graphicx}
\usepackage{booktabs}
\usepackage{array}
\usepackage{multirow}
\usepackage{mwe}          %
\usepackage{xcolor}
\usepackage{colortbl}
\usepackage{rotating}     %
\usepackage{booktabs,array,caption,float,adjustbox,graphicx,makecell}
\usepackage{tabularx}
\usepackage{algorithm}
\usepackage{algpseudocode}
\usepackage{times,amsmath,tikz}
\usetikzlibrary{positioning,fit,backgrounds}
\usepackage{placeins} %

\newcommand{\sysname}{Tartan*}

\def\confName{CVPR}
\def\confYear{2027}

\title{\sysname: Scaling Multimodal Perception\\with 100h of Radar, Thermal, and Event Data}

\author{\normalsize\begin{tabular}{@{}c@{}}
Jui-Te Huang$^{1*}$ \quad
Parv Maheshwari$^{1*}$ \quad
Tianshu Huang$^{1*}$ \quad
Jihwan Kim$^{1}$ \quad
Eungchang Mason Lee$^{1}$ \quad
Ayaan Shaikh$^{1}$ \\
Gunhee Shin$^{2}$ \quad
Kritan Bhandari$^{1}$ \quad
Mayuri Murugan$^{1}$ \quad
Trevor Chartier$^{1}$ \quad
Geethika Hemkumar$^{1}$ \quad
Bill Chang$^{1}$ \\
Jiting Cai$^{1}$ \quad
Brian Ebiyau$^{1}$ \quad
Xiang Fei$^{1}$ \quad
Sejun Ahn$^{1,3}$ \quad
Hyeokjoon Kwon$^{1}$ \quad
Nicholas Leone$^{1}$ \quad
Junbin Yuan$^{1}$ \\
Michael Kaess$^{1}$ \quad
Shehryar Khattak$^{4}$ \quad
Sebastian Scherer$^{1}$ \quad
Wenshan Wang$^{1}$ \quad
Anthony Rowe$^{1,5}$ \\[0.5em]
$^{1}$Carnegie Mellon University \quad
$^{2}$KAIST \quad
$^{3}$GIST \quad
$^{4}$FieldAI \quad
$^{5}$Bosch Research \\
$^{*}$Equal contribution
\end{tabular}}

\begin{document}
\twocolumn[{%
\renewcommand\twocolumn[1][]{#1}%
\maketitle
\begin{center}
    \centering
    \captionsetup{type=figure}
    \includegraphics[width=\textwidth]{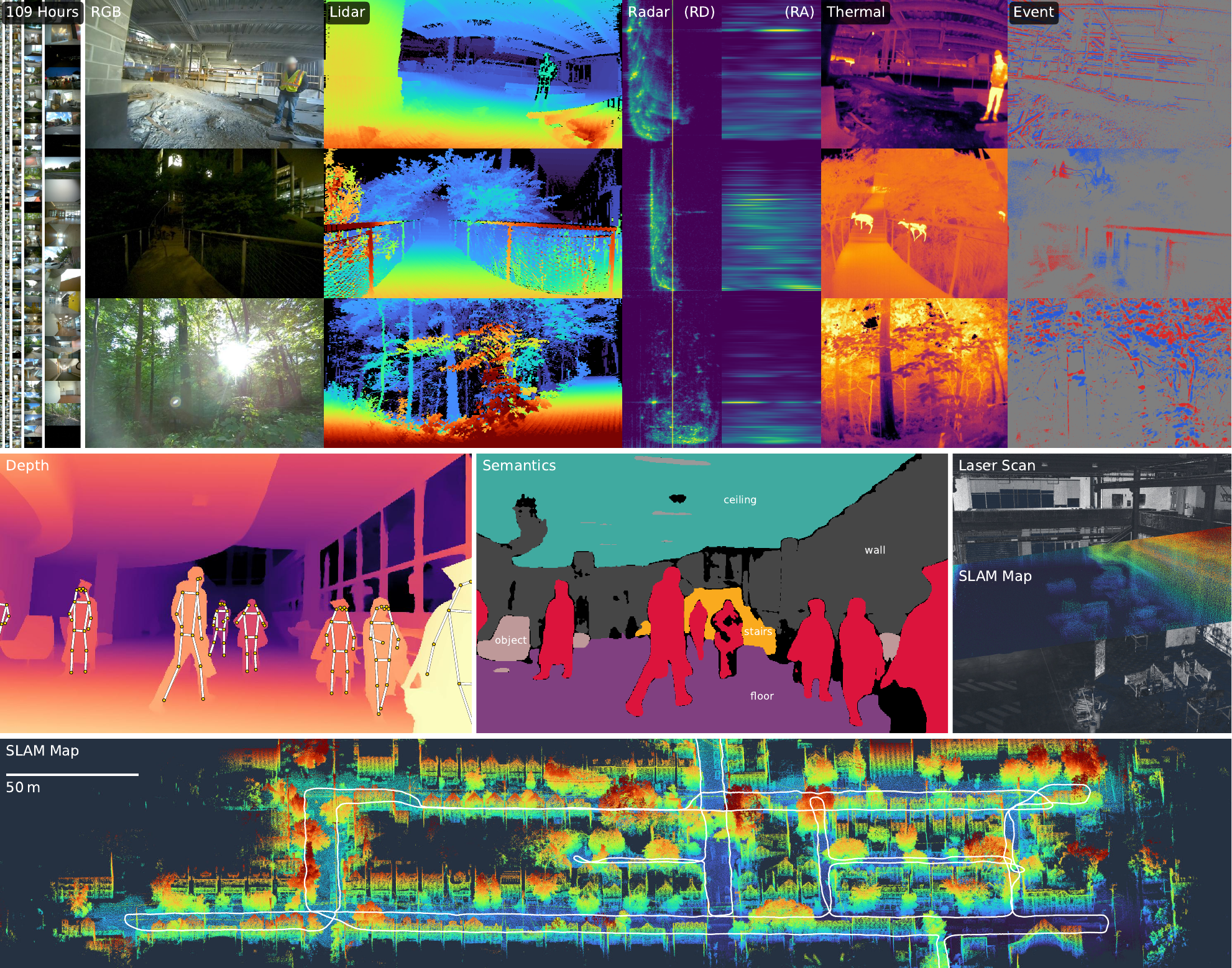}%
    \vspace*{-6pt}%
    \caption{
    \sysname\ is a \textbf{109 hour} multimodal dataset collected using a handheld platform combining conventional sensors (Stereo RGB and 128-beam lidar) with underexplored sensing modalities, including \textbf{mmWave radar} with raw time signals and a continuous-chirp modulation, high-resolution \textbf{stereo thermal} cameras ($640\times512$), and high resolution, high event-rate \textbf{stereo event} cameras (1280$\times$720, 24 mEV/s average, 325mEV/s peak). \sysname\ also includes rich pseudo-labels (stereo depth, panoptic segmentation, human pose), baseline trajectories (up to 4.8km in length) from a state-of-the-art lidar-visual-inertial SLAM system, and terrestrial laser scans for select sequences.
    }
    \label{fig:hero}
\end{center}%
\vspace{1em}
}]

\clearpage

\begin{abstract}
Foundation models trained at scale on large datasets have revolutionized computer vision and perception. While this progress has centered on widely studied sensors such as cameras and lidar, underexplored modalities such as mmWave radar, thermal cameras, and event cameras stand to benefit just as much from data scaling. However, these sensors lack datasets of the size and diversity needed to train or develop such models. To address this gap, we present \sysname: a 109-hour multimodal dataset which includes conventional lidar and stereo RGB cameras with raw time-domain mmWave radar, stereo thermal cameras, and stereo event cameras. \sysname\ is collected using a compact and lightweight handheld system, enabling coverage across a diverse set of environments (indoor, outdoor, and off-road) in both day and night conditions, including spaces difficult for vehicles and robots to access. In addition to being the first dataset to combine these modalities, \sysname\ provides stereo pairs in all three camera modalities, diverse coverage across environments and conditions, hardware time synchronization between sensors, accurate cross-modal calibrations, and high-fidelity large-scale SLAM reconstructions.\footnote{
Our dataset (CC-BY 4.0) and SDK (MIT) can be found at \url{http://tartanstar.github.io/}
}
\end{abstract}

\section{Introduction}

Data is widely understood to be the foundation of modern machine learning~\cite{halevy2009unreasonable}. Vision and perception are no exception~\cite{li2026stellar,henighan2020scaling}; however, the availability of large-scale training data remains highly uneven across sensing modalities, especially for mmWave radar, thermal cameras, and event cameras, where collecting data at scale requires specialized---and often custom-built---sensing hardware and infrastructure. This scarcity not only limits the effectiveness of existing perception models, but also constrains our ability to develop new techniques and evaluate how they scale~\cite{huang2025towards,event_scaling, maheshwari2026anythermal}. Indeed, while scaling laws have been extensively studied in language and vision, whether similar trends hold for these underexplored modalities largely remains an open question due to the limited scale of existing datasets.

\begin{figure}
\includegraphics[width=\columnwidth]{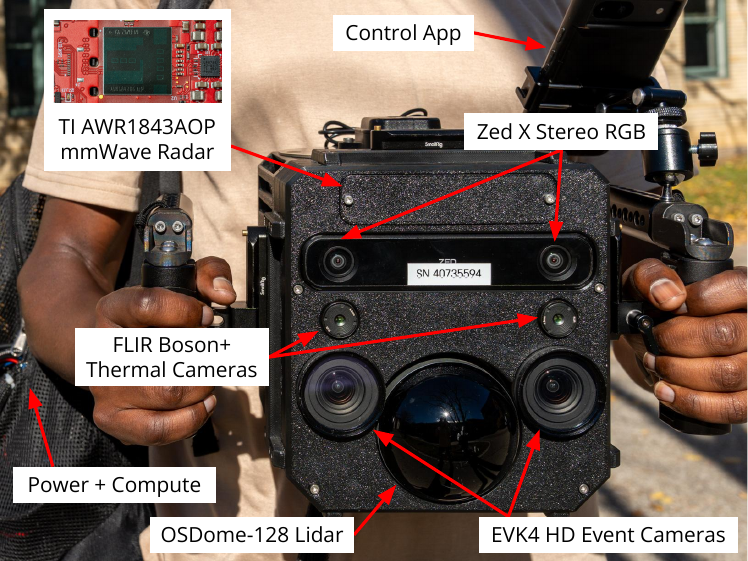}%
\vspace{-6pt}%
\caption{\textbf{The \sysname\ system} is a lightweight handheld device with stereo RGB cameras, a lidar, a mmWave radar, stereo thermal cameras, stereo event cameras, and an IMU. Batteries and a Jetson Orin are carried in a backpack unit.}
\label{fig:deathstar}
\end{figure}

\sysname\ is a \textbf{109-hour multimodal dataset combining raw millimeter-wave (mmWave) radar time signals, stereo thermal cameras, and stereo event cameras with conventional lidar and stereo RGB cameras} which provide rich geometric and semantic supervision. Collected using a compact handheld platform (Fig.~\ref{fig:deathstar}), \sysname\ spans diverse indoor, outdoor, and off-road environments, including crowded spaces inaccessible to vehicle-mounted systems and both daytime and nighttime conditions.

\begin{figure}
\vspace{-6pt}%
\includegraphics[width=\columnwidth]{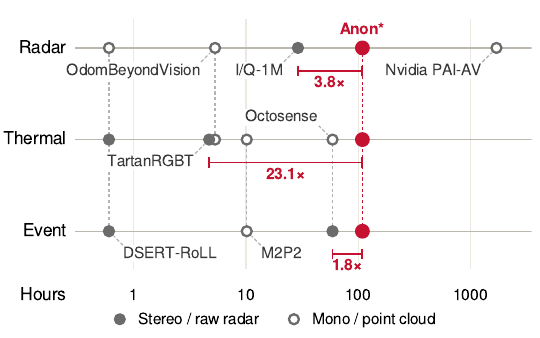}%
\vspace{-6pt}%
\caption{\textbf{\sysname\ sets a new dataset scale benchmark independently in all three modalities: raw radar time signals, stereo thermal cameras, and stereo event cameras.} Durations are shown on a logarithmic scale; hollow markers indicate datsets which only include radar point clouds or monocular cameras.}
\label{fig:dataset_comparison_plot}
\vspace{-1em}
\end{figure}

\begin{table*}[t]
\centering
\footnotesize
\renewcommand{\cmark}{\textcolor{darkgreen}{\ding{51}}}
\renewcommand{\xmark}{\textcolor{red}{\ding{55}}}
\setlength{\tabcolsep}{4.5pt}
\captionsetup{skip=4pt}
\caption{\textbf{\sysname\ is the simultaneously largest dataset in three modalities}: radar time signals, thermal cameras, and event cameras. In addition to its scale, \sysname\ offers a combination not found together in any existing dataset: (1) stereo RGB, thermal, and event cameras, (2) a wide range of environments and operating conditions, and (3) hardware-level time synchronization.
}%
\label{tab:dataset_comparison}
\begin{adjustbox}{max width=\textwidth}
\begin{tabular}{@{}lc cccc cccccc c ccc@{}}
\toprule
 & Size &
\multicolumn{3}{c}{Environment} &
 &
\multicolumn{6}{c}{Sensors} &
 &
\multicolumn{3}{c}{Platforms} \\
\cmidrule(lr){3-5} \cmidrule(lr){7-12} \cmidrule(l){14-16}
Dataset & (hours) &
Indoor & Urban & Offroad & Night &
RGB\textsuperscript{\dag} & THR\textsuperscript{\dag} & Event\textsuperscript{\dag} & Radar\textsuperscript{\ddag} & Lidar & IMU &
Sync\textsuperscript{\S} &
Handheld & Vehicle & UAV \\
\midrule
Nvidia PAI-AV~\cite{nvidia_phy_ai} & 1700 &
\xmark & \cmark & \xmark & \cmark &
\textcolor{orange}{\textbf{\texttt{M}}} & \xmark & \xmark & \textcolor{orange}{\textbf{\texttt{P}}} & \cmark & \cmark &
\xmark &
\xmark & \cmark & \xmark \\
Octosense~\cite{bisulco2026octosense} & 59 &
\xmark & \cmark & \xmark & \cmark &
\textcolor{darkgreen}{\textbf{\texttt{S}}} & \textcolor{orange}{\textbf{\texttt{M}}} & \textcolor{darkgreen}{\textbf{\texttt{S}}} & \xmark & \cmark & \cmark &
\xmark &
\xmark & \cmark & \xmark \\
I/Q-1M~\cite{huang2025towards} & 29 &
\cmark & \cmark & \xmark & \xmark &
\textcolor{orange}{\textbf{\texttt{M}}} & \xmark & \xmark & \textcolor{darkgreen}{\textbf{\texttt{T}}} & \cmark & \cmark &
\xmark &
\cmark & \cmark & \xmark \\
M2P2~\cite{m2p2} & 10.2 &
\xmark & \xmark & \cmark & \cmark &
\textcolor{darkgreen}{\textbf{\texttt{S}}} & \textcolor{orange}{\textbf{\texttt{M}}} & \textcolor{orange}{\textbf{\texttt{M}}} & \xmark & \cmark & \cmark &
\cmark &
\xmark & \cmark & \xmark \\
OdomBeyondVision~\cite{li2022odombeyondvision} & 5.3 &
\cmark & \xmark & \xmark & \xmark &
\textcolor{orange}{\textbf{\texttt{M}}} & \textcolor{orange}{\textbf{\texttt{M}}} & \xmark & \textcolor{orange}{\textbf{\texttt{P}}} & \cmark & \cmark &
\xmark &
\cmark & \cmark & \cmark \\
TartanRGBT~\cite{maheshwari2026anythermal} & 4.7 &
\cmark & \cmark & \cmark & \xmark &
\textcolor{darkgreen}{\textbf{\texttt{S}}} & \textcolor{darkgreen}{\textbf{\texttt{S}}} & \xmark & \xmark & \xmark & \cmark &
\cmark &
\cmark & \xmark & \xmark \\
ViViD++~\cite{vivid++} & 4.5 &
\cmark & \cmark & \xmark & \cmark &
\textcolor{orange}{\textbf{\texttt{M}}} & \textcolor{orange}{\textbf{\texttt{M}}} & \textcolor{orange}{\textbf{\texttt{M}}} & \xmark & \cmark & \cmark &
\xmark &
\cmark & \cmark & \xmark \\
DSERT-RoLL~\cite{dsert_roll} & 0.6 &
\xmark & \cmark & \xmark & \cmark &
\textcolor{darkgreen}{\textbf{\texttt{S}}} & \textcolor{darkgreen}{\textbf{\texttt{S}}} & \textcolor{darkgreen}{\textbf{\texttt{S}}} & \textcolor{orange}{\textbf{\texttt{P}}} & \cmark & \cmark &
\xmark &
\xmark & \cmark & \xmark \\
\midrule
\textbf{\sysname{} (Ours)} & \textbf{109} &
\cmark & \cmark & \cmark & \cmark &
\textcolor{darkgreen}{\textbf{\texttt{S}}} & \textcolor{darkgreen}{\textbf{\texttt{S}}} & \textcolor{darkgreen}{\textbf{\texttt{S}}} & \textcolor{darkgreen}{\textbf{\texttt{T}}} & \cmark & \cmark &
\cmark &
\cmark & \xmark & \xmark \\
\bottomrule
\end{tabular}
\end{adjustbox}
\par\vspace{2pt}
{\raggedright\footnotesize
THR: thermal cameras.\quad
\xmark: modality not provided.\quad
\textsuperscript{\dag}\textcolor{darkgreen}{\textbf{\texttt{S}}}: stereo cameras; \textcolor{orange}{\textbf{\texttt{M}}}: monocular only.\quad
\textsuperscript{\ddag}\textcolor{darkgreen}{\textbf{\texttt{T}}}: time signal; \textcolor{orange}{\textbf{\texttt{P}}}: point cloud only.\quad
\textsuperscript{\S}Hardware time synchronization (PTP, PPS, or hardware triggering) across all cameras, lidar, and IMU in the dataset.\quad
\par}
\vspace{-1em}
\end{table*}

To facilitate study of learning-based perception across these historically unexplored modalities, we carefully select a sensor configuration that enables both robust data collection and flexible downstream learning. This includes frame-syncronized and vertically aligned stereo camera pairs to facilitate cross-modal learning, a continuous-chirp radar to preserve flexibility in Doppler resolution, and a dome lidar (instead of a traditional turret) for a high vertical field of view and robust SLAM in crowded and confined spaces. 
Integrating these sensors into a handheld platform also imposes tight constraints on size, weight, power, and thermal management, while concurrent, high-bandwidth sensor streams introduce stringent real-time constraints on a resource-constrained embedded computer. Finally, the resulting data volumes---averaging $\approx$1 TB/hr---require substantial storage and processing infrastructure, alongside robust SLAM pipelines capable of reconstructing long trajectories through GPS-denied environments.

\paragraph{Contributions} To enable learning on underexplored perception modalities at scale, we develop \sysname: a handheld multimodal sensor system and dataset spanning diverse indoor, outdoor, off-road, and nighttime environments.
\begin{enumerate}[(1)]
\item At 109 hours, \sysname\ is 3.8$\times$, 23.1$\times$, and 1.8$\times$ the size of the largest prior public radar time-signal, stereo thermal, and event camera datasets, respectively. To our knowledge, \sysname\ is also the first to use a continuous radar chirp modulation from a mobile platform.
\item We provide rich geometric and semantic annotations, including camera-based pseudo-labels and reference trajectories from a state-of-the-art lidar-visual-inertial SLAM pipeline which achieves 5.8\,cm median ATE against terrestrial laser scans on the testing set.
\item Using \sysname, we benchmark multimodal odometry and evaluate learning-based perception, identifying scaling laws for radar, thermal, and event perception models consistent with trends seen in language and vision.
\end{enumerate}

\paragraph{Limitations}

As we focus on wide-angle, short-range sensor configurations, \sysname\ is not well suited for long-range perception. Its coverage also excludes vehicle-mounted settings and inclement weather (e.g., rain, snow, or heavy fog). Finally, we use a low-resolution single-chip radar due to the high data rates and poor tooling of existing imaging radar systems which would hinder large-scale data collection.

\section{Related Work}

\paragraph{mmWave Radars} provide range-independent metric depth, native velocity sensing, and robustness to occlusions and darkness, while remaining compact and inexpensive~\cite{waldschmidt2021automotive,patole2017automotive,harlow2024new}. In practice, radar perception commonly relies on lossy signal processing which reduces megabyte-scale frames to hundreds of points~\cite{iovescu2017fundamentals,caesar2020nuscenes,kim2023crn,schumann2018semantic}.
This has motivated substantial interest in learning from low-level radar spectra~\cite{wang2021rodnet,decourt2022darod,prabhakara2023high,paek2022k,madani2022radatron,ouaknine2021multi}, with recent work moving to lower-level representations such as complex spectra and even time-domain signals~\cite{rebut2022raw,giroux2023t,yang2023adcnet}.
Yet, while recent work has demonstrated strong data scaling and greatly increased the scope of publicly available data~\cite{huang2025towards}, existing radar models remain heavily data-constrained.

Current works also largely assume that radar is collected in bursts of chirps, or frames, with gaps between them.
These gaps break temporal coherence; fixing the frame length at recording time also fixes the temporal aperture.
This is especially limiting for SSMs~\cite{sen2026ssmradnet} and synthetic-aperture methods~\cite{huang2026millimeter,ritterbusch2024rio,lai2024enabling}, which can potentially exploit coherence over much longer temporal durations than is possible with existing datasets.

\begin{figure*}[t]
\includegraphics[width=\textwidth]{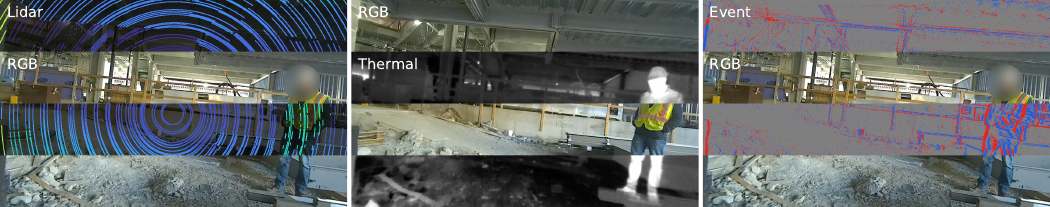}%
\vspace{-6pt}%
\caption{\textbf{Spatiotemporal alignment in \sysname;} all views are warped to the left RGB camera frame. While the camera is in motion, as seen in the dense event stream, the scene structure remains continuous across the modality strips; any spatial (calibration) and temporal misalignment would appear as discontinuities at the strip boundaries.}
\vspace{-1em}
\label{fig:labels}
\end{figure*}

\paragraph{Thermal Cameras} 
enable perception in complete darkness and through dust and smoke, making them particularly valuable under challenging visibility conditions~\cite{ebadi2023present,heatnet,kaist_pedestrian}.
However, in addition to facing unique challenges such as low texture and fixed-pattern noise~\cite{thermal_noise}, learning-based thermal perception has been heavily constrained by data availability, with most approaches relying on task-specific models trained on small paired RGB--thermal datasets~\cite{mfnet,ms2}. This limitation is particularly pronounced for \emph{stereo} thermal imagery, which provides valuable geometric information for depth perception.
Existing methods for stereo thermal depth estimation~\cite{ms2,firestereo} and thermal odometry~\cite{vivid++,li2022odombeyondvision,sthereo,zhao2020tp} thus rely on only a handful of small datasets.

While recent thermal foundation models~\cite{maheshwari2026anythermal,infmae,dugimae} aim to learn generalizable representations by aggregating multiple datasets, the scale and diversity of available thermal data remain limited. Furthermore, such models, when obtained by distilling from RGB foundation models, benefit from dense, pixel-aligned RGB--thermal supervision~\cite{maheshwari2026anythermal}, which is difficult to obtain from datasets lacking precise spatiotemporal alignment~\cite{vivid++,bisulco2026octosense}.

\paragraph{Event Cameras} 
offer microsecond-scale temporal resolution by asynchronously recording per-pixel brightness changes~\cite{lichtsteiner_foundation_event}, enabling perception of high-speed motion and operation in high-dynamic-range scenes~\cite{liu2024seeingmotionnighttimeevent}.
However, learning-based event perception has been heavily constrained by data availability~\cite{wang2023eventstreambasedvisualobject,gallego_event_survey}.
The availability of tightly-synchronized \emph{paired} RGB--event data is also particularly limited, despite its value for cross-modal supervision in tasks such as depth estimation~\cite{sun_event_rgb_depth,gehrig_event_rgb_depth}, semantic segmentation~\cite{kong2024openesseventbasedsemanticscene}, and visual odometry~\cite{chen2023esvio}.
As such, existing methods for these tasks are based on and evaluated on a handful of small datasets which lack substantial scale and 
diversity~\cite{dsec,eraft,mvsec}.

\section{Data Collection Platform}
\label{sec:platform}
To enable data collection indoors, and in other spaces where robots and other vehicles cannot go, \sysname\ is designed as a compact handheld rig, with each sensor carefully placed to minimize width and height. The key sensors are (Tab.~\ref{tab:sensor_parameters}):
\begin{itemize}
    \item A ZED~X global-shutter stereo RGB camera,
    \item An Ouster OSDome-128 lidar,
    \item A TI AWR1843AOPEVM mmWave radar with time-signal recording and a continuous chirp modulation,
    \item $2\times$ FLIR Boson+ 640 longwave infrared cameras,
    \item $2\times$ Prophesee EVK4-HD cameras, and
    \item A MicroStrain GQ7 IMU.
\end{itemize}
All sensors are selected to have a wide field-of-view, including using a dome lidar, which enables high-resolution $180^\circ \times 180^\circ$ depth measurement.

\begin{table}
\setlength{\tabcolsep}{5pt}
\caption{\textbf{Key \sysname\ Sensor Parameters.} For full specifications of our sensors and configurations, see App.~\ref{app:sensors}.}
\vspace{-8pt}
\label{tab:sensor_parameters}
\footnotesize
\centering
\begin{tabular}{lcl}
\toprule
Sensor & Frequency & Resolution \\
\midrule
OSDome-128 Lidar & 10 Hz & 128-beam, 2048 shots/rotation \\
ZED~X Stereo RGB & 30 Hz & 1920$\times$1200, 110$^\circ\times$79$^\circ$ FOV \\
TI AWR1843AOP & 1600 Hz & 3TX$\times$4RX, 512 samples/chirp \\
FLIR Boson & 30 Hz & 640$\times$512, 95$^\circ\times$74$^\circ$ FOV \\
Prophesee EVK4 HD & 24Mev/s & 1280$\times$720, 83$^\circ\times$49$^\circ$ FOV \\
IAM-20680HT IMU & 100 Hz & OSDome built-in \\
ZED~X IMU & 200 Hz & ZED~X built-in \\
MicroStrain GQ7 IMU & 100 Hz & INS, factory calibrated \\
\toprule
\vspace{-2.5em}
\end{tabular}
\end{table}

\begin{figure*}[t]
\centering
\includegraphics[width=\textwidth]{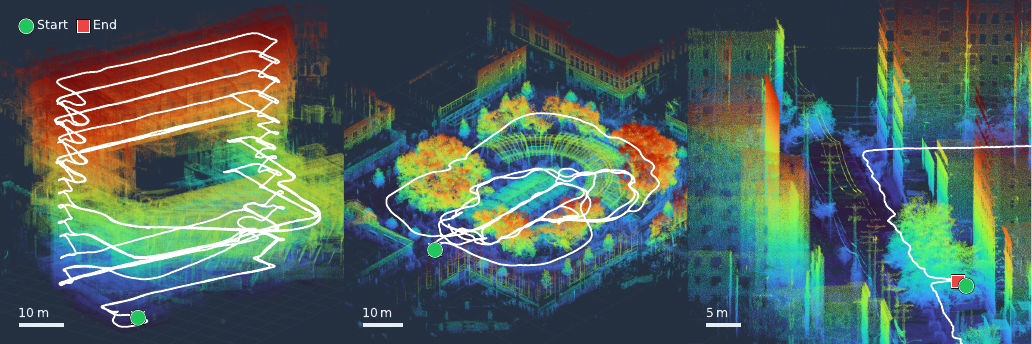}
\vspace{-16pt}%
\caption{\sysname\ provides accurate reference trajectories from a lidar-visual-inertial SLAM system for diverse traces, including challenging multi-floor sequences. The wide field of view of the OSDome lidar covers tall buildings for outdoor traces.}
\vspace{-1em}
\label{fig:map_3x1}
\end{figure*}

\paragraph{Stereo Pairs} To enable both cross-modal comparison and learning, each stereo pair uses a common 12cm baseline, and is vertically aligned. These cameras are also arranged as compactly as possible to minimize the distances between different types of cameras.

\paragraph{Continuous Chirp} Instead of sending chirps in bursts as in typical radar systems, the \sysname\ radar uses custom firmware which allows the radar to chirp continuously. Operating in time-division multiplexed (TDM-MIMO) mode, each transmitter fires in turn, with this three-chirp cycle repeating at a constant 1600\,Hz. This maintains phase-coherence across the entire recording, and enables future research to form frames (i.e., groups of chirps) from any window and stride, rather than being limited to a fixed frame length chosen at capture time.

\paragraph{Size, Weight, and Power} To limit the weight of the handheld unit, \sysname\ is split into a sensor head and a backpack unit (\cref{fig:deathstar}) which carries a data collection computer (Jetson AGX Orin) and high-density V-Mount batteries. Fans in the sensor head and backpack are also to actively cool the rig, allowing \sysname\ to remove bulky and heavy heatsinks from higher-power components such as the lidar.

\paragraph{Architecture and System Details} For additional details on the \sysname\ sensors and system, see App.~\ref{app:system}.

\subsection{Time Synchronization}
\label{sec:timesync}

All \sysname\ sensors are synchronized to the Jetson's clock, which serves as the time reference for the entire platform. We provide an overview here; for details, see App.~\ref{app:timesync}.

\paragraph{Cameras}  Using a custom sync distribution board, RGB and Thermal cameras \emph{synchronously} record frames on a common 30Hz trigger; these hardware triggers are also recorded as \emph{trigger events} by both event cameras. These triggers are also received by the Jetson, which associates hardware timestamps with each pulse.

To align the trigger times recorded by the Jetson with the frames (and events) recorded by each camera, we embed a sync word in the trigger signal by withholding selected pulses.
To make our alignment algorithm robust to random frame drops, we exploit the fact that while cameras may miss triggers, they never capture frames without one. This implies that the mapping from trigger pulses to recorded frames forms a Z-channel~\cite{golomb1980limiting}; we thus design a 13-symbol sync word and corresponding decoder which recovers the sync word from frame timestamps during data processing.

\paragraph{Other Sensors}
Lidar is synchronized to the Jetson using PTP. Next, as signals generated by the Jetson are subject to scheduling jitter, we instead PTP-synchronize a Teensy microcontroller to the Jetson, which in turn emits a precise PPS signal to the GQ7. Finally, each radar chirp is associated with a sequential index by the capture card, which are then timestamped by the linux networking stack as each chirp is received.

\subsection{Calibration}

To support downstream cross-modal perception, we provide comprehensive intrinsic and extrinsic sensor calibration (Fig.~\ref{fig:labels}) using  Kalibr~\cite{furgale2013unified,rehder2016extending} and hardware-synchronized recordings spanning diverse calibration poses. For each sensor pair, we use an appropriate target or procedure: a blinking checkerboard for RGB--event, a heated target for RGB--thermal, FAST-Calib for RGB--lidar, and a checkerboard undergoing full 6-DoF motion for RGB--IMU. All extrinsics are registered to the left RGB camera. For further details, see App.~\ref{app:calibration}.

\begin{figure}
\includegraphics[width=\columnwidth]{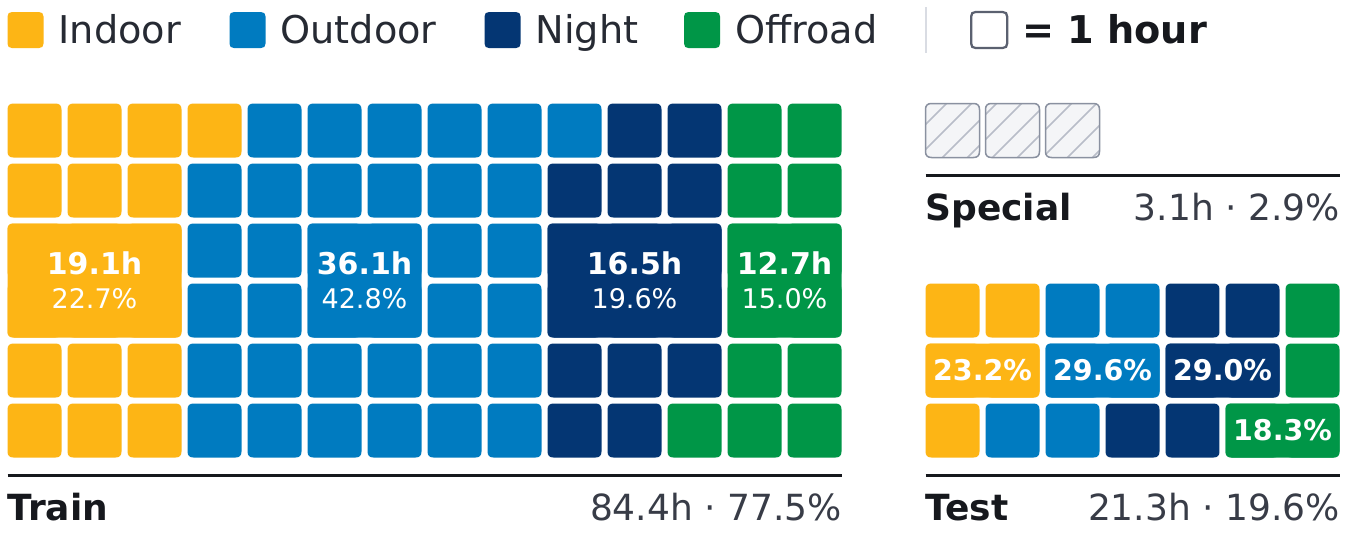}%
\vspace{-6pt}%
\caption{
    The \sysname\ dataset is distributed into four categories, each of which is (geographically) split into train and test sets. An additional \textit{Special} category captures one-off traces which do not fit into other categories.
}
\vspace{-10pt}
\label{fig:data_dist}
\end{figure}
\begin{figure*}[t]
\centering
\includegraphics[width=\textwidth]{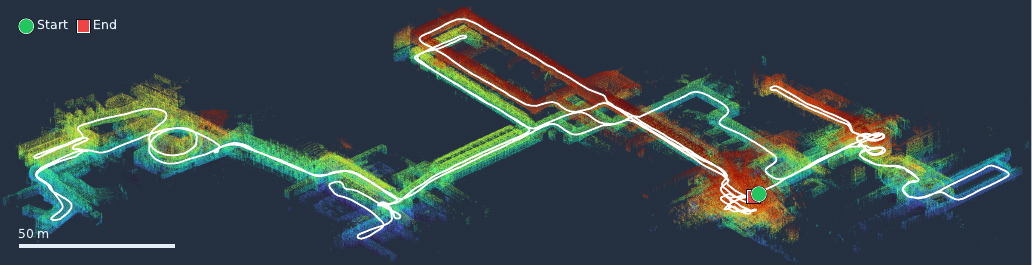}
\vspace{-18pt}%
\caption{\sysname\ includes long, challenging traces with accurate reference trajectories for SLAM benchmarking and pose supervision.}
\label{fig:map_1x2}
\vspace{-1em}
\end{figure*}

\section{Dataset}

With 109 hours of handheld recordings collected by 22 operators over nine months across diverse environments (Sec.~\ref{sec:env}), \sysname\ is the largest dataset in three sensing modalities (Tab.~\ref{tab:dataset_comparison}), exceeding the next largest datasets by 3.8$\times$ for raw radar time signals~\cite{huang2025towards}, 23.1$\times$ for stereo thermal cameras~\cite{maheshwari2026anythermal}, and 1.8$\times$ for stereo event cameras~\cite{bisulco2026octosense}.

Beyond scale, \sysname\ also includes (1) stereo pairs for RGB, thermal, and event cameras, (2) diverse environments and operating conditions, and (3) hardware time synchronization, which are not jointly available in existing datasets. Each recording is further accompanied by geometric and semantic annotations, including reference trajectories, 3D reconstructions, and camera-based pseudo-labels (Sec.~\ref{sec:processing}).

\subsection{Environments}
\label{sec:env}

\sysname\ recordings cover four broad categories of environments 
and conditions, 
split across train-test splits 
(Fig.~\ref{fig:data_dist}):
\begin{itemize}
    \item \textbf{Indoor} \ spaces, including long trajectories across multiple floors or even interconnected buildings,
    \item \textbf{Outdoor} \ data from urban and campus environments,
    \item \textbf{Off-Road} \ natural areas which are largely unpaved, and
    \item \textbf{Night} \ data collected under low-light conditions.
\end{itemize}
An additional \textit{Special} category captures a number of one-off traces which include settings which cannot be easily replicated, such as a marathon, wildlife at night, and an active construction site; for details, see App.~\ref{app:special}.

\subsection{Data Processing and Labeling}
\label{sec:processing}

\sysname\ includes reference trajectories (Fig.~\ref{fig:map_1x2}), high-quality 3D reconstructions (Fig.~\ref{fig:map_3x1}), camera-based pseudo-labels (Fig.~\ref{fig:hero}), and classical radar point clouds (App.~\ref{app:labels}), providing comprehensive geometric and semantic labels.

\paragraph{Reference Trajectories}
for each trace are estimated based on a state-of-the-art SLAM system~\cite{shin2026icra} which combines an odometry frontend which fuses lidar, stereo RGB, and a GQ7 IMU with a backend that performs loop closure and bundle adjustment. 
The resulting poses are recorded at the 100\,Hz IMU rate, with brief sensor dropouts bridged by IMU propagation.
To limit accumulated drift, each trajectory is further optimized using an endpoint loop closure whenever possible.
However, loop closure may be unavailable for traces that do not return to their starting point, have insufficient overlap, fail loop-closure registration, or lose state estimation before completion.

In addition to the trajectories, each sequence includes a point cloud map voxelized at 0.1\,m resolution. All trajectories (and maps) also undergo automatic kinematic screening and manual review, with their quality labeled in the included metadata.
Additional details on the SLAM pipeline and quality control are provided in App.~\ref{app:slam}.

\paragraph{Laser Scans} from a Leica BLK360 terrestrial scanner are also provided for indoor test traces, along with ground truth trajectories recovered by registering each lidar scan to this map. Against this ground truth, our reference trajectories have a median absolute trajectory error of 5.8\,cm and a median rotation error of 0.51$^\circ$ (App.~\ref{app:laserscan}).

\begin{figure}[t]
\centering
\includegraphics[width=\columnwidth]{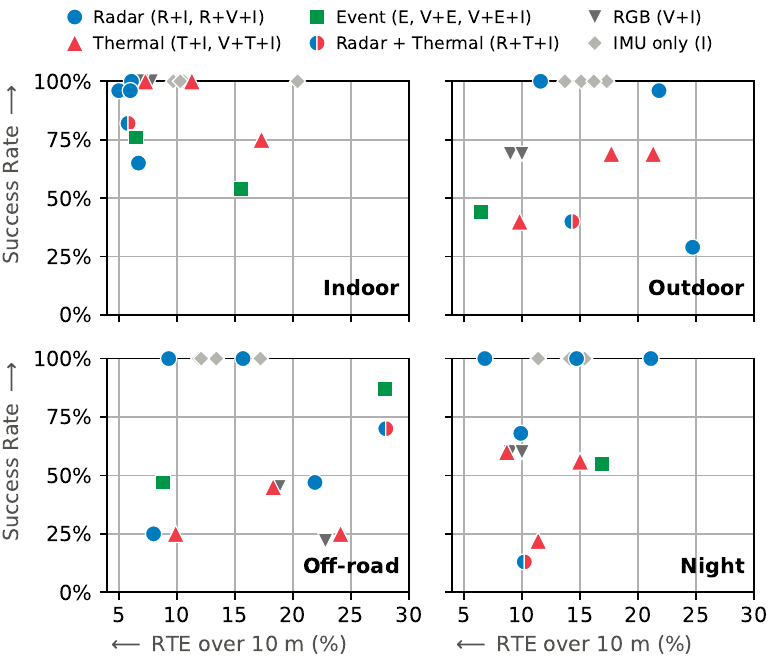}%
\vspace{-6pt}%
\caption{
Odometry accuracy (RTE) and robustness (success rate) by environment; each marker is one method, with the ideal in the top-left corner. For full results, see App.~\ref{app:odometry}.
}
\vspace{-1em}
\label{fig:odometry}
\end{figure}

\begin{figure*}
  \centering
  \includegraphics[width=0.333\textwidth,trim={0 4bp 0 66bp},clip]{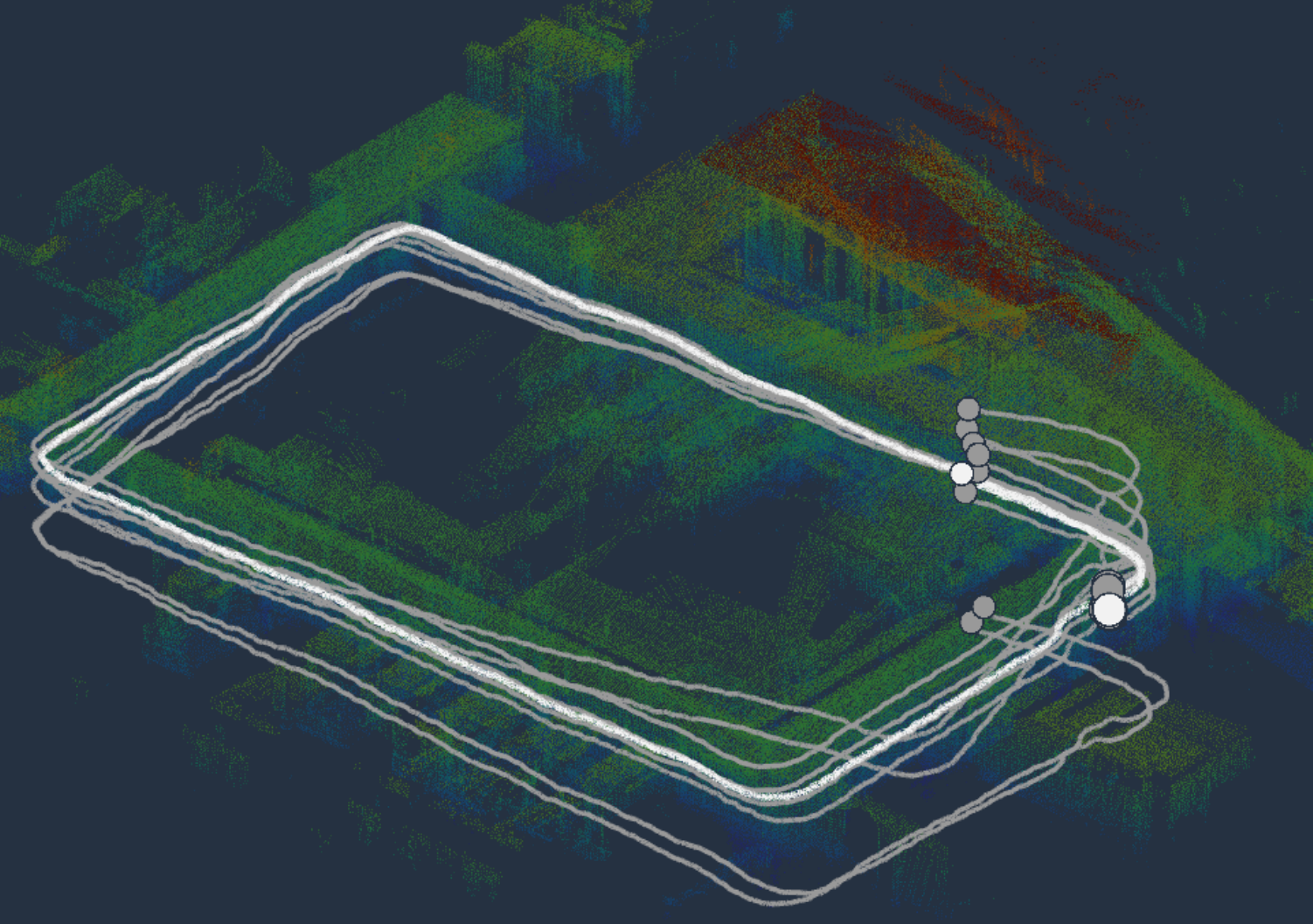}\hfill
  \includegraphics[width=0.333\textwidth,trim={0 68bp 0 2bp},clip]{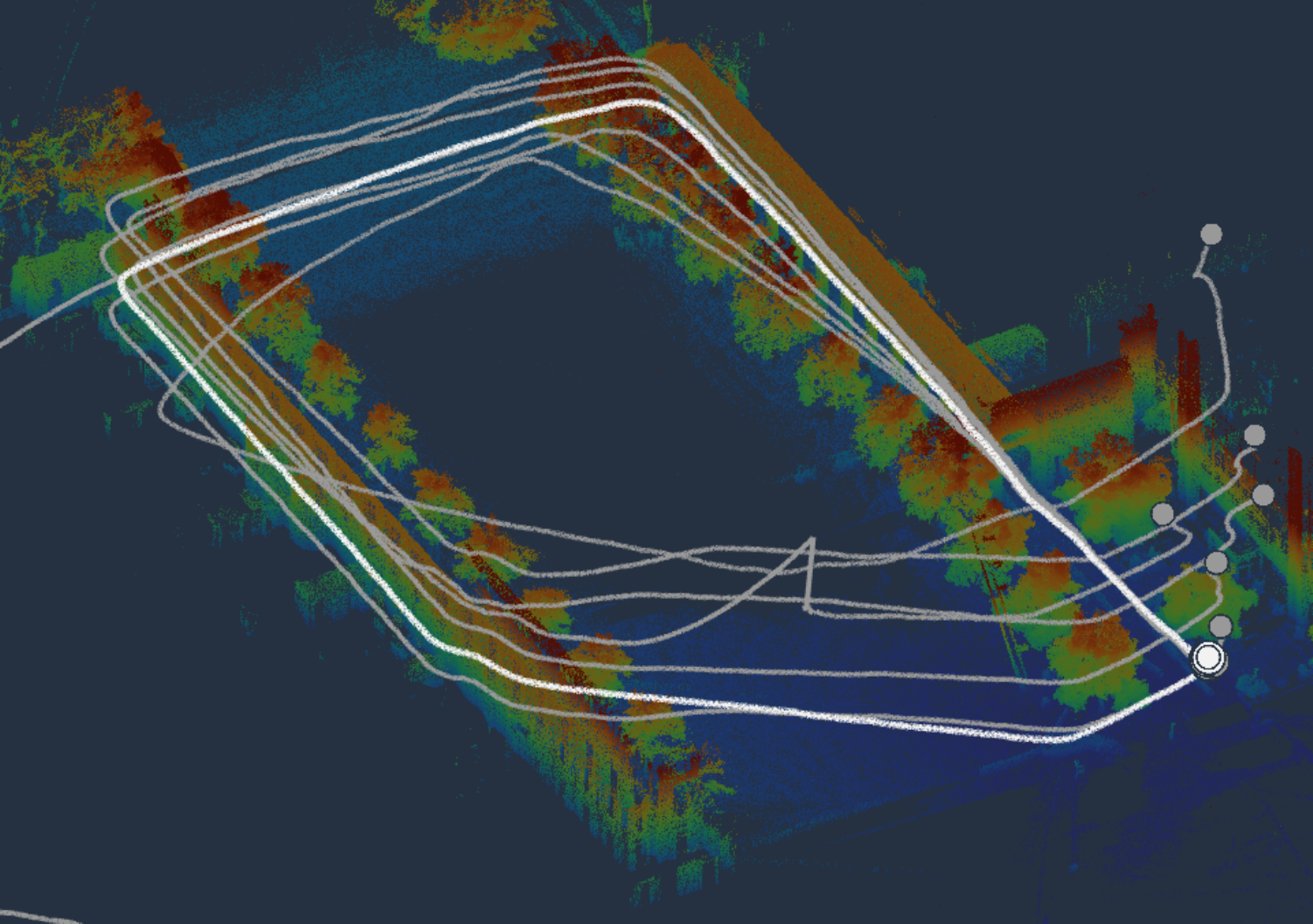}\hfill
  \includegraphics[width=0.333\textwidth,trim={0 35bp 0 35bp},clip]{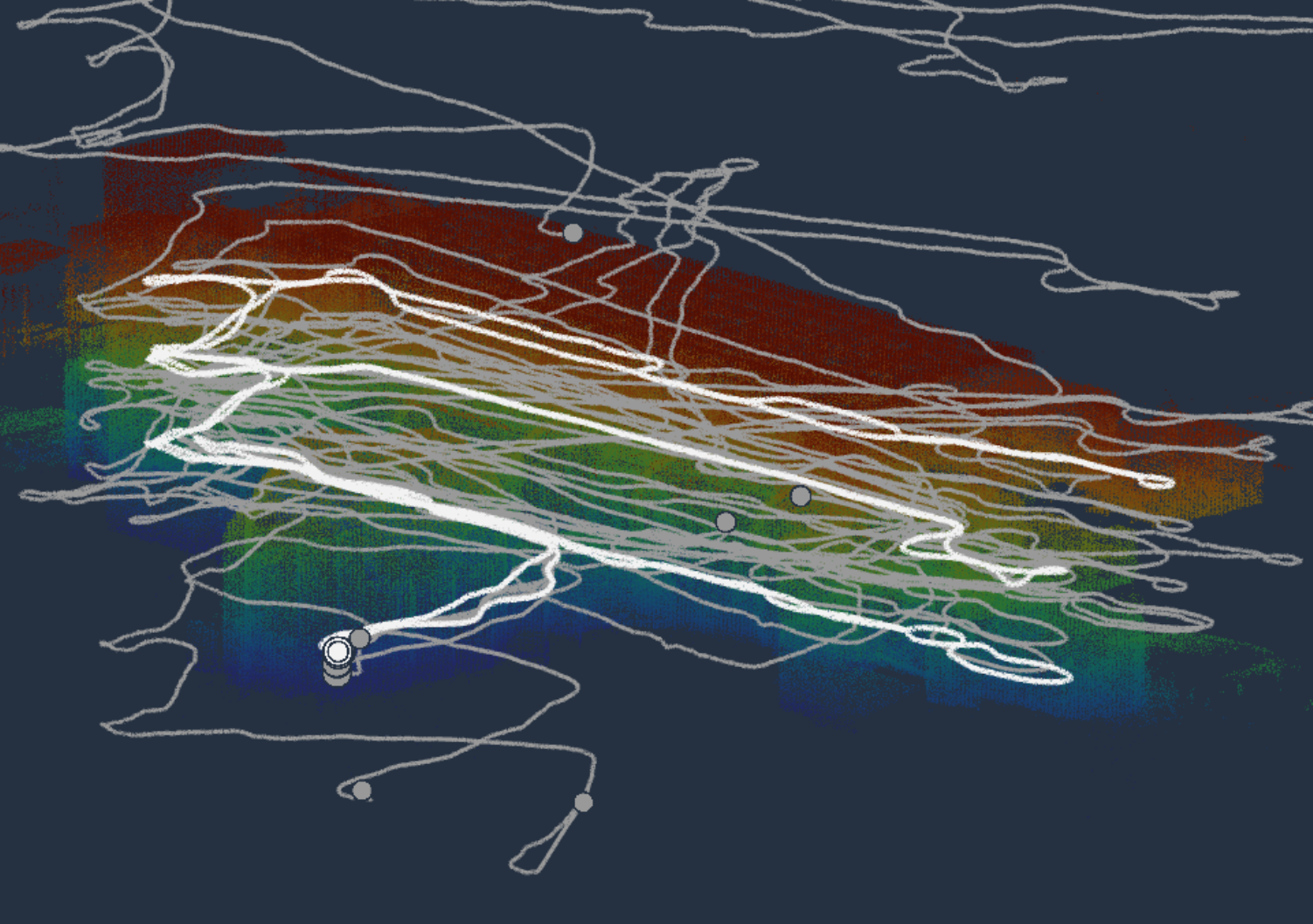}%
  \vspace{-6pt}%
  \caption{\sysname\ includes a large, diverse and challenging test suite. Examples range from a single-floor indoor trace (left), where benchmark methods (gray) track the ground truth (white), to a multi-floor trace (right), where most diverge. See App.~\ref{app:odometry} for results.}
  \label{fig:odom_bench}
\vspace{-1em}
\end{figure*}
\begin{figure*}
\vspace{6pt}
\includegraphics[width=\textwidth]{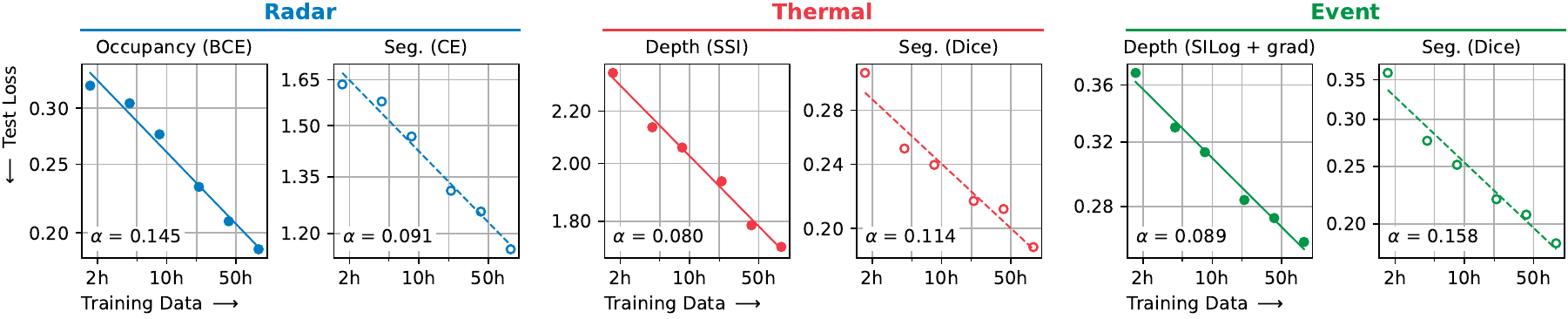}%
\vspace{-6pt}%
\caption{
\textbf{Consistent with trends in language and vision, we observe small-exponent power law data scaling} $\mathcal{L} \propto D^{-\alpha}$ across modalities and tasks, with power-law exponents ranging from $0.08 \leq \alpha < 0.16$. All panels show (log) test loss against (log) training set size on \sysname; each modality and task uses training and test losses as defined by their respective baselines.
}
\label{fig:scaling}
\vspace{-1em}
\end{figure*}

\paragraph{Camera-Based Pseudo-labels} are generated from the rectified left RGB camera using off-the-shelf models:
\begin{enumerate}[(1)]
    \item \textbf{Dense stereo disparity} is computed using Fast-FoundationStereo~\cite{fastfoundationstereo}.
    \item \textbf{Panoptic segmentation} is obtained using the online video panoptic model VidEoMT~\cite{VidEoMT}, trained on VIPSeg~\cite{vipseg}, which provides temporally consistent instance identities.
    We also map the 124 VIPSeg classes to 15 coarse classes, grouping categories by characteristics which can be reasonably distinguished by lidar, radar, and thermal modalities.
    \item \textbf{Human pose} is estimated using YOLO26-Pose~\cite{yolo26}, yielding a bounding box and 17 COCO keypoints for each detected person.
\end{enumerate}
For details on each pipeline, see App.~\ref{app:camera-labels}.

\paragraph{Anonymization}

As only RGB videos present a risk of revealing identifying information, we anonymize them by blurring faces using human pose labels and license plates using a dedicated detector, followed by manual review.

\section{Benchmarks and Evaluations}
\label{sec:benchmarks}

With its large scale, diversity, and extensive ground-truth sensor coverage, \sysname\ serves as a valuable resource for both benchmarking, which we demonstrate through benchmarking multimodal odometry (Sec.~\ref{sec:odometry}) and dense perception (Sec.~\ref{sec:perception}), as well as training, which we demonstrate through measuring data scaling laws for radar, thermal, and event-camera perception (Sec.~\ref{sec:foundation}). While we focus on these representative applications, \sysname\ opens up opportunities for research beyond these baselines, including exploring novel sensor combinations for tasks such as 3D/4D reconstruction and scene understanding.

\subsection{Odometry}
\label{sec:odometry}

While radar, thermal, and event cameras can enable accurate localization where conventional RGB cameras fail, each has its own weaknesses. For example, thermal cameras are noisier indoors due to more uniform ambient temperature, radar has few reflectors in open outdoor areas, and event cameras become noisy in low light.

Using the \sysname\ test set, which includes trajectories with varying difficulty (Fig.~\ref{fig:odom_bench}) and length (from 110\,m to 3.3\,km), we evaluate how existing odometry methods perform under these conditions.
We benchmark on the 41 test traces with drift-bounded (loop-closed) reference trajectories (App.~\ref{app:slam}).
In our benchmarks (Fig.~\ref{fig:odometry}; full results in App.~\ref{app:odometry}), we find that methods are separated less by accuracy, and more by whether they can complete a trace at all, as a single tracking failure is enough to cause an entire trajectory to diverge in many cases.
For example, IMU-only methods~\cite{liu2020tlio,jayanth2025eqnio,qiu2025airio} complete every trace, as they have no external references to track, but are less accurate. 
On the other hand, visual-inertial methods~\cite{rovtio,compslam} never lose track indoors, yet fail on $\approx$1/3 of outdoor and night-time traces and most off-road ones, while radar-inertial methods~\cite{doer2020ekfrio,huang2024mrose,nissov2026rig} are far less sensitive to the environment. 
Event-based methods are less consistent: stereo event odometry~\cite{zhong2025sdevo} rarely loses track but is less accurate, while event-RGB fusion~\cite{pellerito2024rampvo,guan2024plevio,chen2023esvio} loses track far more often.
We hope \sysname\ will help the community close this gap and develop multimodal odometry methods that remain robust across environments.

\begin{figure}
    \centering
    \includegraphics[width=1.0\columnwidth]{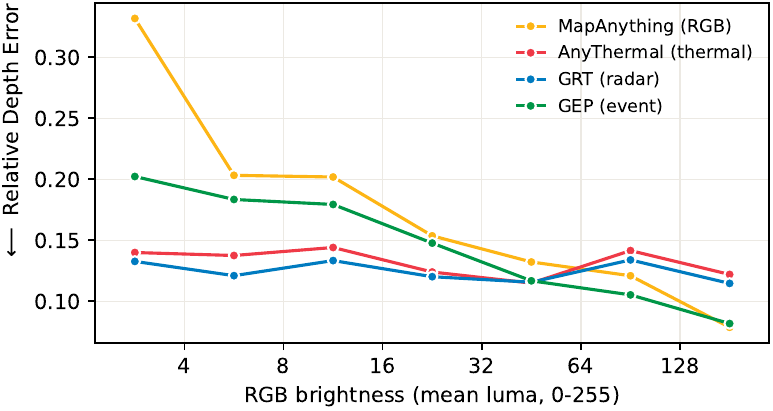}%
    \vspace{-6pt}%
    \caption{\textbf{RGB and event-camera depth estimation degrade in low light, while radar and thermal models remain robust.} Mean relative depth error against lidar ground truth (after metric alignment), binned by scene brightness (mean RGB luma, power-of-two bins). For details, see App.~\ref{app:depth}.}
    \label{fig:lighting}
    \vspace{-1em}
\end{figure}
\begin{figure*}
\centering
\includegraphics[width=\textwidth]{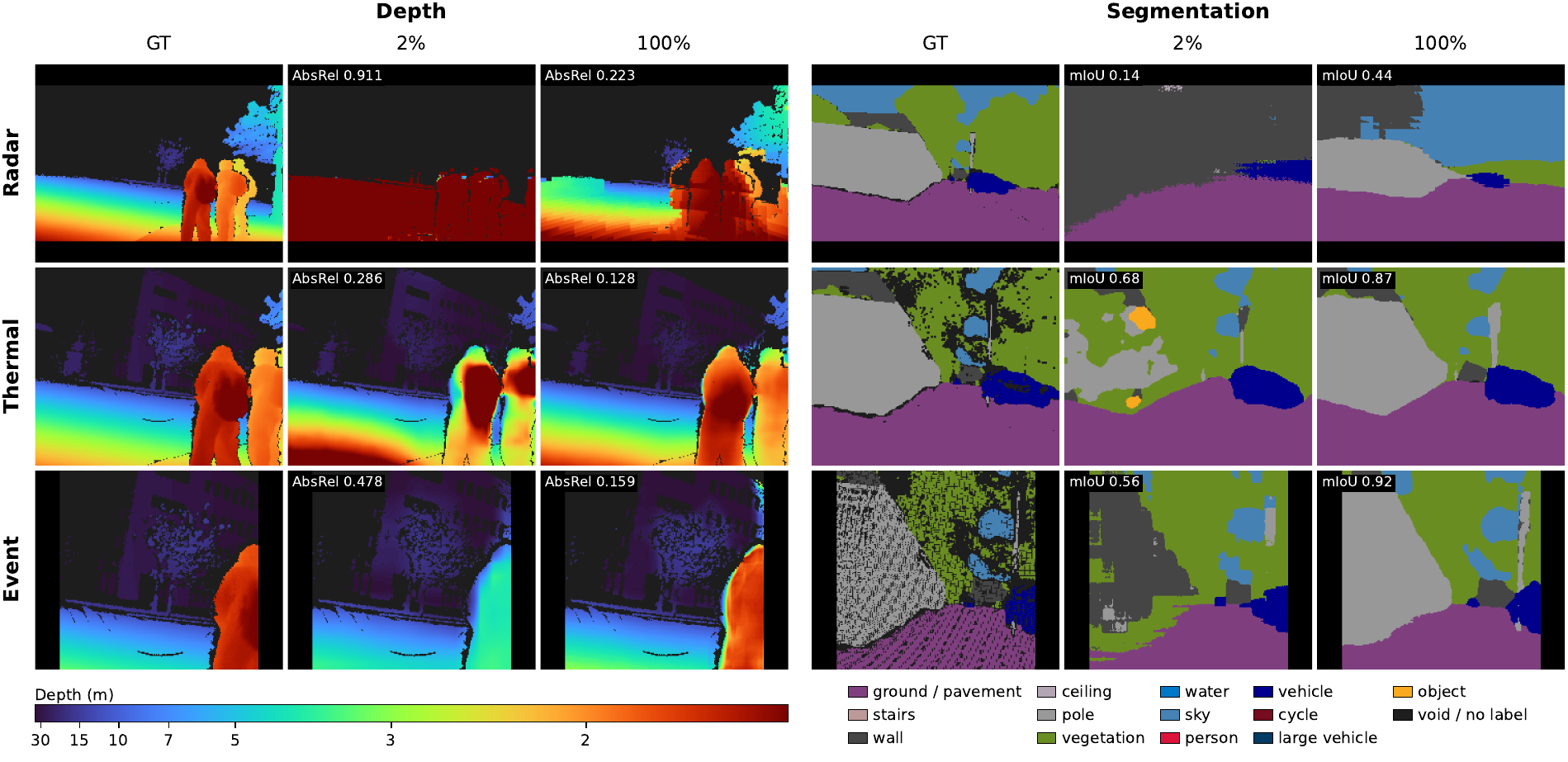}%
\vspace{-6pt}%
\caption{
    \textbf{Dense perception models greatly improve with increased training data} (2\% $\rightarrow$ 100\% of the \sysname\ training set), with sensors that are less able to exploit RGB-pretrained vision models---in particular radar---showing stronger improvements. Aspect ratios reflect the sensor or ground truth field of view, whichever is narrower.
}
  \label{fig:qualitative}
  \vspace{-1em}
\end{figure*}

\subsection{Dense Perception}
\label{sec:perception}

We also benchmark a range of perception models for radar, thermal, and event cameras (Fig.~\ref{fig:qualitative}) on depth estimation using lidar ground truth (App.~\ref{app:depth}) and semantic segmentation using our pseudo-labels as ground truth (App.~\ref{app:semseg}).

Beyond establishing baseline metrics, these benchmarks offer insights into the factors that influence perception performance.
For example, using lidar as a lighting-independent reference for depth, we find that RGB and event-camera-based depth estimation degrade in low light, whereas radar and thermal cameras maintain roughly constant error across different lighting conditions (Fig.~\ref{fig:lighting}).

We also exploit continuous chirping to study how the radar time aperture—and consequently Doppler resolution—affects perception. Increasing the aperture generally improves 3D occupancy accuracy, but performance saturates at approximately 80 ms on our dataset. This suggests a tradeoff between finer Doppler resolution and increased motion blur (i.e., range and Doppler migration) over longer apertures (App.~\ref{app:doppler}).

\subsection{Foundation Models for Novel Sensors}
\label{sec:foundation}

Following advances in vision foundation models, recent work has explored extending this paradigm to other sensing modalities, including mmWave radar (GRT~\cite{huang2025towards}), thermal imaging (AnyThermal~\cite{maheshwari2026anythermal}), and event cameras (GEP~\cite{gep}), with each showing strong data scaling. Crucially, while their exact training recipes differ, all three models aim to learn general-purpose representations which support dense perception, including 3D geometry (via 3D occupancy in GRT and depth in AnyThermal and GEP) and semantic understanding (via perspective-view semantic segmentation).

However, each of these models was developed using comparatively limited data, with the \sysname\ dataset representing $3.8\times$, $4.8\times$, and $5\times$ more data than the original training datasets for GRT, AnyThermal, and GEP, respectively, as measured by total hours. To extend scaling laws for these novel modalities, we thus train each recipe on nested, temporally contiguous subsets of the \sysname\ training split containing 2\%--100\% of the data (Fig.~\ref{fig:qualitative}), where all models are trained until validation loss converges.

From these experiments, we observe small-exponent (i.e., approximately-logarithmic) power-law relationships between validation loss and training data size across models and tasks (Fig. \ref{fig:scaling}). This is consistent with the trends observed in prior work~\cite{huang2025towards}, as well as in vision and language~\cite{kaplan2020scaling,henighan2020scaling}, confirming the possibility of continued scaling with future data collection efforts.

\section{Conclusion}

We introduce \sysname\, a 109-hour handheld dataset that brings together raw mmWave radar time signals, stereo thermal and event cameras, lidar, stereo RGB, hardware time synchronization, and large-scale SLAM reconstructions. Our results show that foundation models for each of the underexplored modalities---thermal, radar and event---benefit consistently from additional training data, with no evident saturation at the scale studied.

Beyond these findings, \sysname\ enables several directions for future research. For example, synchronized stereo pairs across all three camera modalities allow systematic study of cross-modal supervision, while continuous radar chirping preserves phase coherence across entire recordings, enabling investigation of long-horizon coherent radar processing. Through our public release of \sysname, we hope to enable---and inspire---future research across these underexplored modalities and directions.

{
    \small
    \bibliographystyle{ieeenat_fullname}
    \bibliography{main}

\begin{thebibliography}{94}
\providecommand{\natexlab}[1]{#1}
\providecommand{\url}[1]{\texttt{#1}}
\expandafter\ifx\csname urlstyle\endcsname\relax
  \providecommand{\doi}[1]{doi: #1}\else
  \providecommand{\doi}{doi: \begingroup \urlstyle{rm}\Url}\fi

\bibitem[Bisulco et~al.(2026)Bisulco, Wang, Daniilidis, Balestriero, and Chaudhari]{bisulco2026octosense}
Anthony Bisulco, Jeremy Wang, Kostas Daniilidis, Randall Balestriero, and Pratik Chaudhari.
\newblock {OctoSense}: Self-supervised learning for multimodal robot perception.
\newblock \emph{arXiv preprint arXiv:2606.27317}, 2026.

\bibitem[Bloesch et~al.(2017)Bloesch, Burri, Omari, Hutter, and Siegwart]{rovio}
Michael Bloesch, Michael Burri, Sammy Omari, Marco Hutter, and Roland Siegwart.
\newblock Iterated extended kalman filter based visual-inertial odometry using direct photometric feedback.
\newblock \emph{The International Journal of Robotics Research}, 36\penalty0 (10):\penalty0 1053--1072, 2017.

\bibitem[Caesar et~al.(2020)Caesar, Bankiti, Lang, Vora, Liong, Xu, Krishnan, Pan, Baldan, and Beijbom]{caesar2020nuscenes}
Holger Caesar, Varun Bankiti, Alex~H Lang, Sourabh Vora, Venice~Erin Liong, Qiang Xu, Anush Krishnan, Yu Pan, Giancarlo Baldan, and Oscar Beijbom.
\newblock {nuScenes}: A multimodal dataset for autonomous driving.
\newblock In \emph{2020 IEEE/CVF conference on computer vision and pattern recognition (CVPR)}, pages 11618--11628. IEEE, 2020.

\bibitem[Cao et~al.(2026)Cao, Xing, Messikommer, and Scaramuzza]{gep}
Jian Cao, Jiaxu Xing, Nico Messikommer, and Davide Scaramuzza.
\newblock Generative event pretraining with foundation model alignment.
\newblock \emph{2026 IEEE/CVF Conference on Computer Vision and Pattern Recognition- FINDINGS Track (CVPRF)}, pages 3189--3199, 2026.

\bibitem[Chen et~al.(2023)Chen, Guan, and Lu]{chen2023esvio}
Peiyu Chen, Weipeng Guan, and Peng Lu.
\newblock {ESVIO}: Event-based stereo visual inertial odometry.
\newblock \emph{IEEE Robotics and Automation Letters}, 8\penalty0 (6):\penalty0 3661--3668, 2023.

\bibitem[Cho et~al.(2026)Cho, Kang, Jeong, Yang, Lee, Kim, and Yoon]{dsert_roll}
Hoonhee Cho, Jae-Young Kang, Yuhwan Jeong, Yunseo Yang, Wonyoung Lee, Youngho Kim, and Kuk-Jin Yoon.
\newblock {DSERT-RoLL}: Robust multi-modal perception for diverse driving conditions with stereo event-{RGB}-thermal cameras, {4D} radar, and dual-{LiDAR}.
\newblock In \emph{Proceedings of the IEEE/CVF Conference on Computer Vision and Pattern Recognition (CVPR)}, 2026.

\bibitem[Datar et~al.(2025)Datar, Pokhrel, Nazeri, Rao, Rangwala, Pan, Zhang, Harrison, Wigness, Osteen, Ye, and Xiao]{m2p2}
Aniket Datar, Anuj Pokhrel, Mohammad Nazeri, Madhan~B. Rao, Harsh Rangwala, Chenhui Pan, Yufan Zhang, Andr{\'e} Harrison, Maggie Wigness, Philip~R. Osteen, Jinwei Ye, and Xuesu Xiao.
\newblock {M2P2}: A multi-modal passive perception dataset for off-road mobility in extreme low-light conditions.
\newblock In \emph{2025 IEEE/RSJ International Conference on Intelligent Robots and Systems (IROS)}, pages 13690--13696, 2025.

\bibitem[Decourt et~al.(2022)Decourt, VanRullen, Salle, and Oberlin]{decourt2022darod}
Colin Decourt, Rufin VanRullen, Didier Salle, and Thomas Oberlin.
\newblock {DAROD}: A deep automotive radar object detector on range-doppler maps.
\newblock In \emph{2022 IEEE Intelligent Vehicles Symposium (IV)}, pages 112--118. IEEE, 2022.

\bibitem[Dhrafani et~al.(2025)Dhrafani, Liu, Jong, Shin, He, Harp, Hu, Oh, and Scherer]{firestereo}
Devansh Dhrafani, Yifei Liu, Andrew Jong, Ukcheol Shin, Yao He, Tyler Harp, Yaoyu Hu, Jean Oh, and Sebastian Scherer.
\newblock {FIReStereo}: Forest {InfraRed} stereo dataset for {UAS} depth perception in visually degraded environments.
\newblock \emph{IEEE Robotics and Automation Letters}, 10\penalty0 (4):\penalty0 3302--3309, 2025.

\bibitem[Doer and Trommer(2020{\natexlab{a}})]{doer2020ekfrio}
Christopher Doer and Gert~F. Trommer.
\newblock An {EKF} based approach to radar inertial odometry.
\newblock In \emph{IEEE International Conference on Multisensor Fusion and Integration for Intelligent Systems (MFI)}, pages 152--159, 2020{\natexlab{a}}.

\bibitem[Doer and Trommer(2020{\natexlab{b}})]{doer2020rioonline}
Christopher Doer and Gert~F. Trommer.
\newblock Radar inertial odometry with online calibration.
\newblock In \emph{European Navigation Conference (ENC)}, pages 1--10, 2020{\natexlab{b}}.

\bibitem[Doer and Trommer(2021)]{doer2021rrxio}
Christopher Doer and Gert~F. Trommer.
\newblock Radar visual inertial odometry and radar thermal inertial odometry: Robust navigation even in challenging visual conditions.
\newblock In \emph{IEEE/RSJ International Conference on Intelligent Robots and Systems (IROS)}, 2021.

\bibitem[Doer and Trommer(2022)]{doer2022xrio}
Christopher Doer and Gert~F. Trommer.
\newblock x-{RIO}: Radar inertial odometry with multiple radar sensors and yaw aiding.
\newblock \emph{Gyroscopy and Navigation}, 12:\penalty0 329--339, 2022.

\bibitem[Ebadi et~al.(2024)Ebadi, Bernreiter, Biggie, Catt, Chang, Chatterjee, Denniston, Deschênes, Harlow, Khattak, Nogueira, Palieri, Petráček, Petrlík, Reinke, Krátký, Zhao, Agha-mohammadi, Alexis, Heckman, Khosoussi, Kottege, Morrell, Hutter, Pauling, Pomerleau, Saska, Scherer, Siegwart, Williams, and Carlone]{ebadi2023present}
Kamak Ebadi, Lukas Bernreiter, Harel Biggie, Gavin Catt, Yun Chang, Arghya Chatterjee, Christopher~E. Denniston, Simon-Pierre Deschênes, Kyle Harlow, Shehryar Khattak, Lucas Nogueira, Matteo Palieri, Pavel Petráček, Matěj Petrlík, Andrzej Reinke, Vít Krátký, Shibo Zhao, Ali-akbar Agha-mohammadi, Kostas Alexis, Christoffer Heckman, Kasra Khosoussi, Navinda Kottege, Benjamin Morrell, Marco Hutter, Fred Pauling, François Pomerleau, Martin Saska, Sebastian Scherer, Roland Siegwart, Jason~L. Williams, and Luca Carlone.
\newblock Present and future of {SLAM} in extreme environments: The {DARPA} {SubT} challenge.
\newblock \emph{IEEE Transactions on Robotics}, 40:\penalty0 936--959, 2024.

\bibitem[Flemmen(2021)]{rovtio}
Henrik~Dobbe Flemmen.
\newblock {ROVTIO}: Robust visual thermal inertial odometry.
\newblock Master's thesis, Norwegian University of Science and Technology (NTNU), 2021.

\bibitem[Furgale et~al.(2013)Furgale, Rehder, and Siegwart]{furgale2013unified}
Paul Furgale, Joern Rehder, and Roland Siegwart.
\newblock Unified temporal and spatial calibration for multi-sensor systems.
\newblock In \emph{Proceedings of the IEEE/RSJ International Conference on Intelligent Robots and Systems (IROS)}, Tokyo, Japan, 2013.

\bibitem[Gallego et~al.(2022)Gallego, Delbrück, Orchard, Bartolozzi, Taba, Censi, Leutenegger, Davison, Conradt, Daniilidis, and Scaramuzza]{gallego_event_survey}
Guillermo Gallego, Tobi Delbrück, Garrick Orchard, Chiara Bartolozzi, Brian Taba, Andrea Censi, Stefan Leutenegger, Andrew~J. Davison, Jörg Conradt, Kostas Daniilidis, and Davide Scaramuzza.
\newblock Event-based vision: A survey.
\newblock \emph{IEEE Transactions on Pattern Analysis and Machine Intelligence}, 44\penalty0 (1):\penalty0 154--180, 2022.

\bibitem[Gehrig et~al.(2021{\natexlab{a}})Gehrig, Rüegg, Gehrig, Hidalgo-Carrió, and Scaramuzza]{gehrig_event_rgb_depth}
Daniel Gehrig, Michelle Rüegg, Mathias Gehrig, Javier Hidalgo-Carrió, and Davide Scaramuzza.
\newblock Combining events and frames using recurrent asynchronous multimodal networks for monocular depth prediction.
\newblock \emph{IEEE Robotics and Automation Letters}, 6\penalty0 (2):\penalty0 2822--2829, 2021{\natexlab{a}}.

\bibitem[Gehrig et~al.(2021{\natexlab{b}})Gehrig, Aarents, Gehrig, and Scaramuzza]{dsec}
Mathias Gehrig, Willem Aarents, Daniel Gehrig, and Davide Scaramuzza.
\newblock {DSEC}: A stereo event camera dataset for driving scenarios.
\newblock \emph{IEEE Robotics and Automation Letters}, 6\penalty0 (3):\penalty0 4947--4954, 2021{\natexlab{b}}.

\bibitem[Gehrig et~al.(2021{\natexlab{c}})Gehrig, Millh{\"a}usler, Gehrig, and Scaramuzza]{eraft}
Mathias Gehrig, Mario Millh{\"a}usler, Daniel Gehrig, and Davide Scaramuzza.
\newblock {E-RAFT}: Dense optical flow from event cameras.
\newblock In \emph{2021 International Conference on 3D Vision (3DV)}, pages 197--206. IEEE, 2021{\natexlab{c}}.

\bibitem[Giroux et~al.(2023)Giroux, Bouchard, and Laganière]{giroux2023t}
James Giroux, Martin Bouchard, and Robert Laganière.
\newblock {T-FFTRadNet:} object detection with {Swin} vision transformers from raw {ADC} radar signals.
\newblock In \emph{2023 IEEE/CVF International Conference on Computer Vision Workshops (ICCVW)}, pages 4032--4041. IEEE, 2023.

\bibitem[Golomb(1980)]{golomb1980limiting}
S Golomb.
\newblock The limiting behavior of the {Z}-channel (corresp.).
\newblock \emph{IEEE Transactions on Information Theory}, 26\penalty0 (3):\penalty0 372--372, 1980.

\bibitem[Grupp(2017)]{grupp2017evo}
Michael Grupp.
\newblock evo: Python package for the evaluation of odometry and {SLAM}.
\newblock \url{https://github.com/MichaelGrupp/evo}, 2017.

\bibitem[Guan et~al.(2024)Guan, Chen, Xie, and Lu]{guan2024plevio}
Weipeng Guan, Peiyu Chen, Yuhan Xie, and Peng Lu.
\newblock {PL-EVIO}: Robust monocular event-based visual inertial odometry with point and line features.
\newblock \emph{IEEE Transactions on Automation Science and Engineering}, 21\penalty0 (4):\penalty0 6277--6293, 2024.

\bibitem[Ha et~al.(2017)Ha, Watanabe, Karasawa, Ushiku, and Harada]{mfnet}
Qishen Ha, Kohei Watanabe, Takumi Karasawa, Y. Ushiku, and Tatsuya Harada.
\newblock {MFNet}: Towards real-time semantic segmentation for autonomous vehicles with multi-spectral scenes.
\newblock \emph{2017 IEEE/RSJ International Conference on Intelligent Robots and Systems (IROS)}, pages 5108--5115, 2017.

\bibitem[Halevy et~al.(2009)Halevy, Norvig, and Pereira]{halevy2009unreasonable}
Alon Halevy, Peter Norvig, and Fernando Pereira.
\newblock The unreasonable effectiveness of data.
\newblock \emph{IEEE intelligent systems}, 24\penalty0 (2):\penalty0 8--12, 2009.

\bibitem[Harlow et~al.(2024)Harlow, Jang, Barfoot, Kim, and Heckman]{harlow2024new}
Kyle Harlow, Hyesu Jang, Timothy~D Barfoot, Ayoung Kim, and Christoffer Heckman.
\newblock A new wave in robotics: Survey on recent {mmWave} radar applications in robotics.
\newblock \emph{IEEE Transactions on Robotics}, 40:\penalty0 4544--4560, 2024.

\bibitem[Henighan et~al.(2020)Henighan, Kaplan, Katz, Chen, Hesse, Jackson, Jun, Brown, Dhariwal, Gray, Hallacy, Mann, Radford, Ramesh, Ryder, Ziegler, Schulman, Amodei, and McCandlish]{henighan2020scaling}
Tom Henighan, Jared Kaplan, Mor Katz, Mark Chen, Christopher Hesse, Jacob Jackson, Heewoo Jun, Tom~B Brown, Prafulla Dhariwal, Scott Gray, Chris Hallacy, Benjamin Mann, Alec Radford, Aditya Ramesh, Nick Ryder, Daniel~M. Ziegler, John Schulman, Dario Amodei, and Sam McCandlish.
\newblock Scaling laws for autoregressive generative modeling.
\newblock \emph{arXiv preprint arXiv:2010.14701}, 2020.

\bibitem[Hessenthaler et~al.(2026)Hessenthaler, Müller, and Stache]{rgb_event_target}
Nico Hessenthaler, Adam~T. Müller, and Nicolaj~C. Stache.
\newblock Simplified cross-modal calibration for heterogeneous event-rgb stereo systems, 2026.

\bibitem[Huang et~al.(2024)Huang, Xu, Hinduja, and Kaess]{huang2024mrose}
Jui-Te Huang, Ruoyang Xu, Akshay Hinduja, and Michael Kaess.
\newblock Multi-radar inertial odometry for {3D} state estimation using {mmWave} imaging radar.
\newblock In \emph{IEEE International Conference on Robotics and Automation (ICRA)}, pages 12006--12012, 2024.

\bibitem[Huang et~al.(2026)Huang, Xu, and Kaess]{huang2026millimeter}
Jui-Te Huang, Ruoyang Xu, and Michael Kaess.
\newblock Millimeter wave radar: From synthetic aperture to probabilistic mapping.
\newblock \emph{arXiv preprint arXiv:2607.10161}, 2026.

\bibitem[Huang et~al.(2025)Huang, Prabhakara, Chen, Karhade, Ramanan, O'Toole, and Rowe]{huang2025towards}
Tianshu Huang, Akarsh Prabhakara, Chuhan Chen, Jay Karhade, Deva Ramanan, Matthew O'Toole, and Anthony Rowe.
\newblock Towards foundational models for single-chip radar.
\newblock In \emph{2025 IEEE/CVF International Conference on Computer Vision (ICCV)}, pages 24655--24665. IEEE, 2025.

\bibitem[Hwang et~al.(2015)Hwang, Park, Kim, Choi, and Kweon]{kaist_pedestrian}
Soonmin Hwang, Jaesik Park, Namil Kim, Yukyung Choi, and In-So Kweon.
\newblock Multispectral pedestrian detection: Benchmark dataset and baseline.
\newblock \emph{2015 IEEE Conference on Computer Vision and Pattern Recognition (CVPR)}, pages 1037--1045, 2015.

\bibitem[Iovescu and Rao(2017)]{iovescu2017fundamentals}
Cesar Iovescu and Sandeep Rao.
\newblock The fundamentals of millimeter wave sensors.
\newblock \emph{Texas Instruments}, pages 1--8, 2017.

\bibitem[Jayanth* et~al.(2025)Jayanth*, Xu*, Wang, Chatzipantazis, Daniilidis, and Gehrig]{jayanth2025eqnio}
Royina~Karegoudra Jayanth*, Yinshuang Xu*, Ziyun Wang, Evangelos Chatzipantazis, Kostas Daniilidis, and Daniel Gehrig.
\newblock Eq{NIO}: Subequivariant neural inertial odometry.
\newblock In \emph{The Thirteenth International Conference on Learning Representations}, 2025.

\bibitem[Kaplan et~al.(2020)Kaplan, McCandlish, Henighan, Brown, Chess, Child, Gray, Radford, Wu, and Amodei]{kaplan2020scaling}
Jared Kaplan, Sam McCandlish, Tom Henighan, Tom~B Brown, Benjamin Chess, Rewon Child, Scott Gray, Alec Radford, Jeffrey Wu, and Dario Amodei.
\newblock Scaling laws for neural language models.
\newblock \emph{arXiv preprint arXiv:2001.08361}, 2020.

\bibitem[Keetha et~al.(2025)Keetha, M{\"u}ller, Sch{\"o}nberger, Porzi, Zhang, Fischer, Knapitsch, Zauss, Weber, Antunes, Luiten, L{\'o}pez-Antequera, Bul{\'o}, Richardt, Ramanan, Scherer, and Kontschieder]{mapanything}
Nikhil Keetha, Norman M{\"u}ller, Johannes~L. Sch{\"o}nberger, Lorenzo Porzi, Yu-Chen Zhang, Tobias Fischer, Arno Knapitsch, Duncan Zauss, Ethan Weber, Nelson Antunes, Jonathon Luiten, Manuel L{\'o}pez-Antequera, Samuel~Rota Bul{\'o}, Christian Richardt, Deva~Kannan Ramanan, Sebastian~A. Scherer, and Peter Kontschieder.
\newblock Mapanything: Universal feed-forward metric 3d reconstruction.
\newblock \emph{ArXiv}, abs/2509.13414, 2025.

\bibitem[Khattak et~al.(2025)Khattak, Homberger, Bernreiter, Nubert, Andersson, Siegwart, Alexis, and Hutter]{compslam}
Shehryar Khattak, Timon Homberger, Lukas Bernreiter, Julian Nubert, Olov Andersson, Roland Siegwart, Kostas Alexis, and Marco Hutter.
\newblock {CompSLAM}: Complementary hierarchical multi-modal localization and mapping for robot autonomy in underground environments.
\newblock \emph{arXiv preprint arXiv:2505.06483}, 2025.

\bibitem[Kim et~al.(2024)Kim, Choi, Sim, Kim, and Cho]{kim2024narrowing}
Hogyun Kim, Jiwon Choi, Taehu Sim, Giseop Kim, and Younggun Cho.
\newblock Narrowing your {FOV} with {SOLiD}: Spatially organized and lightweight global descriptor for {FOV}-constrained {LiDAR} place recognition.
\newblock \emph{IEEE Robotics and Automation Letters}, 9\penalty0 (11):\penalty0 9645--9652, 2024.

\bibitem[Kim et~al.(2023)Kim, Shin, Kim, Lee, Choi, and Kum]{kim2023crn}
Youngseok Kim, Juyeb Shin, Sanmin Kim, In-Jae Lee, Jun~Won Choi, and Dongsuk Kum.
\newblock {CRN}: Camera radar net for accurate, robust, efficient {3D} perception.
\newblock In \emph{2023 IEEE/CVF International Conference on Computer Vision (ICCV)}, pages 17569--17580. IEEE, 2023.

\bibitem[Klenk et~al.(2024)Klenk, Motzet, Koestler, and Cremers]{klenk2024devo}
Simon Klenk, Marvin Motzet, Lukas Koestler, and Daniel Cremers.
\newblock Deep event visual odometry.
\newblock In \emph{2024 International Conference on 3D Vision (3DV)}, pages 739--749. IEEE, 2024.

\bibitem[Kong et~al.(2024)Kong, Liu, Ng, Cottereau, and Ooi]{kong2024openesseventbasedsemanticscene}
Lingdong Kong, Youquan Liu, Lai~Xing Ng, Benoit~R. Cottereau, and Wei~Tsang Ooi.
\newblock {OpenESS}: Event-based semantic scene understanding with open vocabularies.
\newblock In \emph{2024 IEEE/CVF Conference on Computer Vision and Pattern Recognition (CVPR)}, pages 15686--15698. IEEE, 2024.

\bibitem[Laconte et~al.(2019)Laconte, Desch{\^e}nes, Labussi{\`e}re, and Pomerleau]{laconte2019LiDAR}
Johann Laconte, Simon-Pierre Desch{\^e}nes, Mathieu Labussi{\`e}re, and Fran{\c{c}}ois Pomerleau.
\newblock Lidar measurement bias estimation via return waveform modelling in a context of {3D} mapping.
\newblock In \emph{2019 International Conference on Robotics and Automation (ICRA)}, pages 8100--8106. IEEE, 2019.

\bibitem[Lai et~al.(2024)Lai, Luo, Liu, and Zhao]{lai2024enabling}
Haowen Lai, Gaoxiang Luo, Yifei Liu, and Mingmin Zhao.
\newblock Enabling visual recognition at radio frequency.
\newblock In \emph{Proceedings of the 30th Annual International Conference on Mobile Computing and Networking}, pages 388--403, 2024.

\bibitem[Lee et~al.(2022)Lee, Cho, Shin, Kim, and Myung]{vivid++}
Alex~Junho Lee, Younggun Cho, Young-sik Shin, Ayoung Kim, and Hyun Myung.
\newblock {ViViD++}: Vision for visibility dataset.
\newblock \emph{IEEE Robotics and Automation Letters}, 7\penalty0 (3):\penalty0 6282--6289, 2022.

\bibitem[Li et~al.(2022)Li, Cai, Saputra, Dai, and Lu]{li2022odombeyondvision}
Peize Li, Kaiwen Cai, Muhamad Risqi~U Saputra, Zhuangzhuang Dai, and Chris~Xiaoxuan Lu.
\newblock {OdomBeyondVision}: An indoor multi-modal multi-platform odometry dataset beyond the visible spectrum.
\newblock In \emph{2022 IEEE/RSJ International Conference on Intelligent Robots and Systems (IROS)}, pages 3845--3850. IEEE, 2022.

\bibitem[Li et~al.(2026)Li, Huang, Liu, Fu, Zhu, Song, Yao, Subramanian, Xiang, Shi, Zou, Hoddes, Leng, Thattai, Anguelov, and Tan]{li2026stellar}
Yingwei Li, Xin Huang, Yang Liu, Yang Fu, Alex~Zihao Zhu, Chen Song, Junwen Yao, Anant Subramanian, Hao Xiang, Weijing Shi, Yuliang Zou, Tom Hoddes, Zhaoqi Leng, Govind Thattai, Dragomir Anguelov, and Mingxing Tan.
\newblock {STELLAR}: Scaling {3D} perception large models for autonomous driving.
\newblock \emph{arXiv preprint arXiv:2605.20390}, 2026.

\bibitem[Lichtsteiner et~al.(2008)Lichtsteiner, Posch, and Delbruck]{lichtsteiner_foundation_event}
Patrick Lichtsteiner, Christoph Posch, and Tobi Delbruck.
\newblock A 128$\times$ 128 120 {dB} 15 $\mu$s latency asynchronous temporal contrast vision sensor.
\newblock \emph{IEEE Journal of Solid-State Circuits}, 43\penalty0 (2):\penalty0 566--576, 2008.

\bibitem[Lim et~al.(2025)Lim, Kim, Shin, Shi, Vizzo, Myung, Park, and Carlone]{lim2025kissmatcher}
Hyungtae Lim, Daebeom Kim, Gunhee Shin, Jingnan Shi, Ignacio Vizzo, Hyun Myung, Jaesik Park, and Luca Carlone.
\newblock {KISS-Matcher}: Fast and robust point cloud registration revisited.
\newblock In \emph{2025 IEEE International Conference on Robotics and Automation (ICRA)}, pages 11104--11111, 2025.

\bibitem[Liu et~al.(2024{\natexlab{a}})Liu, Gao, Zhang, Guo, Wang, and Meng]{infmae}
Fangcen Liu, Chenqiang Gao, Yaming Zhang, Junjie Guo, Jinghao Wang, and Deyu Meng.
\newblock \emph{{InfMAE:} A Foundation Model in the Infrared Modality}, pages 420--437.
\newblock Springer Nature Switzerland, 2024{\natexlab{a}}.

\bibitem[Liu et~al.(2024{\natexlab{b}})Liu, Peng, Zhu, Chang, Zhou, and Yan]{liu2024seeingmotionnighttimeevent}
Haoyue Liu, Shihan Peng, Lin Zhu, Yi Chang, Hanyu Zhou, and Luxin Yan.
\newblock Seeing motion at nighttime with an event camera.
\newblock In \emph{2024 IEEE/CVF Conference on Computer Vision and Pattern Recognition (CVPR)}, pages 25648--25658. IEEE, 2024{\natexlab{b}}.

\bibitem[Liu et~al.(2020)Liu, Caruso, Ilg, Dong, Mourikis, Daniilidis, Kumar, and Engel]{liu2020tlio}
Wenxin Liu, David Caruso, Eddy Ilg, Jing Dong, Anastasios~I. Mourikis, Kostas Daniilidis, Vijay Kumar, and Jakob Engel.
\newblock {TLIO: Tight Learned Inertial Odometry}.
\newblock \emph{IEEE Robotics and Automation Letters}, 5\penalty0 (4):\penalty0 5653--5660, 2020.

\bibitem[Madani et~al.(2022)Madani, Guan, Ahmed, Gupta, and Hassanieh]{madani2022radatron}
Sohrab Madani, Jayden Guan, Waleed Ahmed, Saurabh Gupta, and Haitham Hassanieh.
\newblock Radatron: Accurate detection using multi-resolution cascaded {MIMO} radar.
\newblock In \emph{European conference on computer vision}, pages 160--178. Springer, 2022.

\bibitem[Maheshwari et~al.(2026)Maheshwari, Karhade, Chawla, Adu, Heisen, Porco, Jong, Liu, Pitla, Scherer, and Wang]{maheshwari2026anythermal}
Parv Maheshwari, Jay Karhade, Yogesh Chawla, Isaiah Adu, Florian Heisen, Andrew Porco, Andrew Jong, Yifei Liu, Santosh Pitla, Sebastian Scherer, and Wenshan Wang.
\newblock {AnyThermal}: Towards learning universal representations for thermal perception.
\newblock In \emph{2026 IEEE International Conference on Robotics and Automation (ICRA)}, pages 5038--5045. IEEE, 2026.

\bibitem[Miao et~al.(2022)Miao, Wang, Wu, Li, Zhang, Wei, and Yang]{vipseg}
Jia-Xu Miao, Xiaohan Wang, Yu Wu, Wei Li, Xu Zhang, Yun-Chao Wei, and Yi Yang.
\newblock Large-scale video panoptic segmentation in the wild: A benchmark.
\newblock \emph{2022 IEEE/CVF Conference on Computer Vision and Pattern Recognition (CVPR)}, pages 21001--21011, 2022.

\bibitem[Michalczyk et~al.(2024)Michalczyk, Quell, Steidle, M{\"u}ller, and Weiss]{michalczyk2024fgrio}
Jan Michalczyk, Julius Quell, Florian Steidle, Marcus~G. M{\"u}ller, and Stephan Weiss.
\newblock Tightly-coupled factor graph formulation for radar-inertial odometry.
\newblock In \emph{IEEE/RSJ International Conference on Intelligent Robots and Systems (IROS)}, pages 3364--3370, 2024.

\bibitem[Muglikar et~al.(2021)Muglikar, Gehrig, Gehrig, and Scaramuzza]{e2calib}
Manasi Muglikar, Mathias Gehrig, Daniel Gehrig, and Davide Scaramuzza.
\newblock How to calibrate your event camera.
\newblock In \emph{{IEEE} Conf. Comput. Vis. Pattern Recog. Workshops (CVPRW)}, 2021.

\bibitem[Nissov and Alexis(2026)]{nissov2026rig}
Morten Nissov and Kostas Alexis.
\newblock On the characterization and limits of {4-D} radar for aided inertial navigation.
\newblock \emph{IEEE Transactions on Field Robotics}, 3:\penalty0 694--723, 2026.

\bibitem[Nissov et~al.(2026)Nissov, Singh, and Alexis]{nissov2026radvio}
Morten Nissov, Mohit Singh, and Kostas Alexis.
\newblock Tightly-coupled radar-visual-inertial odometry.
\newblock \emph{European Journal of Control}, page 101601, 2026.

\bibitem[Norouzi et~al.(2026)Norouzi, Zulfikar, Cavagnero, Kerssies, Leibe, Dubbelman, and de~Geus]{VidEoMT}
Narges Norouzi, Idil~Esen Zulfikar, Niccol{\`o} Cavagnero, Tommie Kerssies, Bastian Leibe, Gijs Dubbelman, and Daan de Geus.
\newblock {VidEoMT}: Your {ViT} is secretly also a video segmentation model.
\newblock In \emph{Computer Vision and Pattern Recognition}, 2026.

\bibitem[{NVIDIA Corporation}(2025)]{nvidia_phy_ai}
{NVIDIA Corporation}.
\newblock {PhysicalAI-Autonomous-Vehicles}.
\newblock \url{https://huggingface.co/datasets/nvidia/PhysicalAI-Autonomous-Vehicles}, 2025.
\newblock Accessed: 2026-11-09.

\bibitem[Ouaknine et~al.(2021)Ouaknine, Newson, P{\'e}rez, Tupin, and Rebut]{ouaknine2021multi}
Arthur Ouaknine, Alasdair Newson, Patrick P{\'e}rez, Florence Tupin, and Julien Rebut.
\newblock Multi-view radar semantic segmentation.
\newblock In \emph{2021 IEEE/CVF International Conference on Computer Vision (ICCV)}, pages 15651--15660. IEEE, 2021.

\bibitem[Paek et~al.(2022)Paek, Kong, and Wijaya]{paek2022k}
Dong-Hee Paek, Seung-Hyun Kong, and Kevin~Tirta Wijaya.
\newblock {K-Radar}: {4D} radar object detection for autonomous driving in various weather conditions.
\newblock \emph{Advances in Neural Information Processing Systems}, 35:\penalty0 3819--3829, 2022.

\bibitem[Patole et~al.(2017)Patole, Torlak, Wang, and Ali]{patole2017automotive}
Sujeet~Milind Patole, Murat Torlak, Dan Wang, and Murtaza Ali.
\newblock Automotive radars: A review of signal processing techniques.
\newblock \emph{IEEE Signal Processing Magazine}, 34\penalty0 (2):\penalty0 22--35, 2017.

\bibitem[Pellerito et~al.(2024)Pellerito, Cannici, Gehrig, Belhadj, Dubois-Matra, Casasco, and Scaramuzza]{pellerito2024rampvo}
Roberto Pellerito, Marco Cannici, Daniel Gehrig, Joris Belhadj, Olivier Dubois-Matra, Massimo Casasco, and Davide Scaramuzza.
\newblock Deep visual odometry with events and frames.
\newblock In \emph{2024 IEEE/RSJ International Conference on Intelligent Robots and Systems (IROS)}, pages 8966--8973. IEEE, 2024.

\bibitem[Prabhakara et~al.(2023)Prabhakara, Jin, Das, Bhatt, Kumari, Soltanaghai, Bilmes, Kumar, and Rowe]{prabhakara2023high}
Akarsh Prabhakara, Tao Jin, Arnav Das, Gantavya Bhatt, Lilly Kumari, Elahe Soltanaghai, Jeff Bilmes, Swarun Kumar, and Anthony Rowe.
\newblock High resolution point clouds from {mmWave} radar.
\newblock In \emph{2023 IEEE International Conference on Robotics and Automation (ICRA)}, pages 4135--4142. IEEE, 2023.

\bibitem[Qiu et~al.(2025)Qiu, Xu, Chen, Zhao, Geng, and Scherer]{qiu2025airio}
Yuheng Qiu, Can Xu, Yutian Chen, Shibo Zhao, Junyi Geng, and Sebastian Scherer.
\newblock {AirIO}: Learning inertial odometry with enhanced {IMU} feature observability.
\newblock \emph{IEEE Robotics and Automation Letters}, 10\penalty0 (9):\penalty0 9368--9375, 2025.

\bibitem[Ranftl et~al.(2019)Ranftl, Lasinger, Hafner, Schindler, and Koltun]{midas}
Ren{\'e} Ranftl, Katrin Lasinger, David Hafner, Konrad Schindler, and Vladlen Koltun.
\newblock Towards robust monocular depth estimation: Mixing datasets for zero-shot cross-dataset transfer.
\newblock \emph{IEEE Transactions on Pattern Analysis and Machine Intelligence}, 44:\penalty0 1623--1637, 2019.

\bibitem[Rebecq et~al.(2019)Rebecq, Ranftl, Koltun, and Scaramuzza]{e2vid}
Henri Rebecq, Ren{\'e} Ranftl, Vladlen Koltun, and Davide Scaramuzza.
\newblock High speed and high dynamic range video with an event camera.
\newblock \emph{IEEE Transactions on Pattern Analysis and Machine Intelligence}, 43:\penalty0 1964--1980, 2019.

\bibitem[Rebut et~al.(2022)Rebut, Ouaknine, Malik, and Pérez]{rebut2022raw}
Julien Rebut, Arthur Ouaknine, Waqas Malik, and Patrick Pérez.
\newblock Raw high-definition radar for multi-task learning.
\newblock In \emph{2022 IEEE/CVF Conference on Computer Vision and Pattern Recognition (CVPR)}, pages 17000--17009. IEEE, 2022.

\bibitem[Rehder et~al.(2016)Rehder, Nikolic, Schneider, Hinzmann, and Siegwart]{rehder2016extending}
Joern Rehder, Janosch Nikolic, Thomas Schneider, Timo Hinzmann, and Roland Siegwart.
\newblock Extending {K}alibr: Calibrating the extrinsics of multiple {IMUs} and of individual axes.
\newblock In \emph{Proceedings of the IEEE International Conference on Robotics and Automation (ICRA)}, pages 4304--4311, Stockholm, Sweden, 2016.

\bibitem[Rhee et~al.(2026)Rhee, Lee, and Kim]{thermal_noise}
Tai~Hyoung Rhee, Dong-Guw Lee, and Ayoung Kim.
\newblock {TIDY}: Thermal infrared image denoising via wavelet domain entropy and directional stripe index.
\newblock In \emph{IEEE/RSJ International Conference on Intelligent Robots and Systems (IROS)}. IEEE, 2026.

\bibitem[Ritterbusch et~al.(2024)Ritterbusch, Fink, and Waldschmidt]{ritterbusch2024rio}
Yuma~Elia Ritterbusch, Johannes Fink, and Christian Waldschmidt.
\newblock {RIO-SAR}: Synthetic aperture radar imaging of indoor scenes based on radar-inertial odometry using a mobile robot.
\newblock \emph{IEEE Transactions on Radar Systems}, 2:\penalty0 1200--1213, 2024.

\bibitem[Sapkota et~al.(2025)Sapkota, Cheppally, Sharda, and Karkee]{yolo26}
Ranjan Sapkota, Rahul~Harsha Cheppally, Ajay Sharda, and Manoj Karkee.
\newblock {YOLO26}: Key architectural enhancements and performance benchmarking for real-time object detection.
\newblock \emph{ArXiv}, abs/2509.25164, 2025.

\bibitem[Schumann et~al.(2018)Schumann, Hahn, Dickmann, and W{\"o}hler]{schumann2018semantic}
Ole Schumann, Markus Hahn, J{\"u}rgen Dickmann, and Christian W{\"o}hler.
\newblock Semantic segmentation on radar point clouds.
\newblock In \emph{2018 21st International Conference on Information Fusion (FUSION)}, pages 2179--2186. IEEE, 2018.

\bibitem[Sen et~al.(2026)Sen, Mohammad, and Mukhopadhyay]{sen2026ssmradnet}
Anuvab Sen, Mir~Sayeed Mohammad, and Saibal Mukhopadhyay.
\newblock {SSMRadNet}: A sample-wise state-space framework for efficient and ultra-light radar segmentation and object detection.
\newblock In \emph{Proceedings of the IEEE/CVF Winter Conference on Applications of Computer Vision (WACV)}, pages 4365--4374, 2026.

\bibitem[Shin et~al.(2026)Shin, Lee, Kong, Seo, and Myung]{shin2026icra}
Gunhee Shin, Seungjae Lee, Jei Kong, Youngwoo Seo, and Hyun Myung.
\newblock {SE(3)-LIO}: Smooth {IMU} propagation with jointly distributed poses on {SE(3)} manifold for accurate and robust {LiDAR}-inertial odometry.
\newblock In \emph{Proc. of the IEEE Int. Conf. on Robotics and Automation (ICRA)}, 2026.

\bibitem[Shin et~al.(2023)Shin, Park, and Kweon]{ms2}
Ukcheol Shin, Jinsun Park, and In-So Kweon.
\newblock Deep depth estimation from thermal image.
\newblock \emph{2023 IEEE/CVF Conference on Computer Vision and Pattern Recognition (CVPR)}, pages 1043--1053, 2023.

\bibitem[Sun et~al.(2025)Sun, Jiang, Yao, Chen, Zhao, Jiang, and Liu]{sun_event_rgb_depth}
Pihai Sun, Junjun Jiang, Yuanqi Yao, Youyu Chen, Wenbo Zhao, Kui Jiang, and Xianming Liu.
\newblock {FUSE}: Label-free image-event joint monocular depth estimation via frequency-decoupled alignment and degradation-robust fusion.
\newblock In \emph{2025 IEEE/RSJ International Conference on Intelligent Robots and Systems (IROS)}, pages 17231--17238, 2025.

\bibitem[Vertens et~al.(2020)Vertens, Z{\"u}rn, and Burgard]{heatnet}
Johan Vertens, Jannik Z{\"u}rn, and Wolfram Burgard.
\newblock {HeatNet}: Bridging the day-night domain gap in semantic segmentation with thermal images.
\newblock \emph{2020 IEEE/RSJ International Conference on Intelligent Robots and Systems (IROS)}, pages 8461--8468, 2020.

\bibitem[Waldschmidt et~al.(2021)Waldschmidt, Hasch, and Menzel]{waldschmidt2021automotive}
Christian Waldschmidt, Juergen Hasch, and Wolfgang Menzel.
\newblock Automotive radar — from first efforts to future systems.
\newblock \emph{IEEE Journal of Microwaves}, 1\penalty0 (1):\penalty0 135--148, 2021.

\bibitem[Wang et~al.(2024)Wang, Wang, Tang, Zhu, Jiang, Tian, and Tang]{wang2023eventstreambasedvisualobject}
Xiao Wang, Shiao Wang, Chuanming Tang, Lin Zhu, Bo Jiang, Yonghong Tian, and Jin Tang.
\newblock Event stream-based visual object tracking: A high-resolution benchmark dataset and a novel baseline.
\newblock In \emph{2024 IEEE/CVF Conference on Computer Vision and Pattern Recognition (CVPR)}, pages 19248--19257. IEEE, 2024.

\bibitem[Wang et~al.(2021)Wang, Jiang, Gao, Hwang, Xing, and Liu]{wang2021rodnet}
Yizhou Wang, Zhongyu Jiang, Xiangyu Gao, Jenq-Neng Hwang, Guanbin Xing, and Hui Liu.
\newblock {RODNet}: Radar object detection using cross-modal supervision.
\newblock In \emph{Proceedings of the IEEE/CVF Winter Conference on Applications of Computer Vision (WACV)}, pages 504--513, Waikoloa, {USA}, 2021.

\bibitem[Wen et~al.(2026)Wen, Dewan, and Birchfield]{fastfoundationstereo}
Bowen Wen, Shaurya Dewan, and Stan Birchfield.
\newblock {Fast-FoundationStereo}: Real-time zero-shot stereo matching.
\newblock In \emph{Proceedings of the IEEE/CVF Conference on Computer Vision and Pattern Recognition (CVPR)}, 2026.

\bibitem[Xing et~al.(2026)Xing, Su, Zhang, Chu, and Xu]{dugimae}
Yinghui Xing, Xiaoting Su, Shizhou Zhang, Donghao Chu, and Di Xu.
\newblock {DuGI-MAE}: Improving infrared mask autoencoders via dual-domain guidance.
\newblock In \emph{Proceedings of the AAAI Conference on Artificial Intelligence}, 2026.

\bibitem[Yang et~al.(2023)Yang, Khatri, Happold, and Chen]{yang2023adcnet}
Bo Yang, Ishan Khatri, Michael Happold, and Chulong Chen.
\newblock {ADCNet:} learning from raw radar data via distillation.
\newblock \emph{arXiv preprint arXiv:2303.11420}, 2023.

\bibitem[Yang et~al.(2025)Yang, Pan, Li, and Liu]{event_scaling}
Yan Yang, Liyuan Pan, Dongxu Li, and Liu Liu.
\newblock {EZSR}: Event-based zero-shot recognition.
\newblock In \emph{2025 IEEE/CVF Conference on Computer Vision and Pattern Recognition (CVPR)}, pages 4628--4638, 2025.

\bibitem[Yun et~al.(2022)Yun, Jung, Kim, Jung, Cho, Jeon, Kim, and Kim]{sthereo}
Seungsang Yun, Min~Joo Jung, Jeong-Man Kim, Sangwoo Jung, Younghun Cho, Myung-Hwan Jeon, Giseop Kim, and Ayoung Kim.
\newblock {STheReO}: Stereo thermal dataset for research in odometry and mapping.
\newblock \emph{2022 IEEE/RSJ International Conference on Intelligent Robots and Systems (IROS)}, pages 3857--3864, 2022.

\bibitem[Zhao et~al.(2020)Zhao, Wang, Zhang, Fang, and Scherer]{zhao2020tp}
Shibo Zhao, Peng Wang, Hengrui Zhang, Zheng Fang, and Sebastian Scherer.
\newblock {TP-TIO}: A robust thermal-inertial odometry with deep {ThermalPoint}.
\newblock In \emph{2020 IEEE/RSJ International Conference on Intelligent Robots and Systems (IROS)}, pages 4505--4512. IEEE, 2020.

\bibitem[Zhao et~al.(2025)Zhao, Zhu, Gao, Kim, Qiu, Johnson, and Scherer]{zhao2025superloc}
Shibo Zhao, Honghao Zhu, Yuanjun Gao, Beomsoo Kim, Yuheng Qiu, Aaron~M Johnson, and Sebastian Scherer.
\newblock {SuperLoc}: The key to robust {LiDAR}-inertial localization lies in predicting alignment risks.
\newblock In \emph{2025 IEEE International Conference on Robotics and Automation (ICRA)}, pages 14080--14086. IEEE, 2025.

\bibitem[Zheng et~al.(2025)Zheng, Xu, Zou, Hua, Yuan, He, Zhou, Liu, Lin, Zhu, Ren, Wang, Meng, and Zhang]{zheng2024fast}
Chunran Zheng, Wei Xu, Zuhao Zou, Tong Hua, Chongjian Yuan, Dongjiao He, Bingyang Zhou, Zheng Liu, Jiarong Lin, Fangcheng Zhu, Yunfan Ren, Rong Wang, Fanle Meng, and Fu Zhang.
\newblock {FAST-LIVO2}: Fast, direct {LiDAR}--inertial--visual odometry.
\newblock \emph{IEEE Transactions on Robotics}, 41:\penalty0 326--346, 2025.

\bibitem[Zheng and Zhang(2025)]{fast-calib}
Chun-Ran Zheng and Fu Zhang.
\newblock Fast-calib: Lidar-camera extrinsic calibration in one second.
\newblock \emph{IEEE Robotics and Automation Practice}, 1:\penalty0 108--112, 2025.

\bibitem[Zhong et~al.(2025)Zhong, Niu, and Zhou]{zhong2025sdevo}
Sheng Zhong, Junkai Niu, and Yi Zhou.
\newblock Deep visual odometry for stereo event cameras.
\newblock \emph{IEEE Robotics and Automation Letters}, 10\penalty0 (11):\penalty0 11078--11085, 2025.

\bibitem[Zhu et~al.(2018)Zhu, Thakur, Ozaslan, Pfrommer, Kumar, and Daniilidis]{mvsec}
Alex~Zihao Zhu, Dinesh Thakur, Tolga Ozaslan, Bernd Pfrommer, Vijay Kumar, and Kostas Daniilidis.
\newblock The multivehicle stereo event camera dataset: An event camera dataset for {3D} perception.
\newblock \emph{IEEE Robotics and Automation Letters}, 3\penalty0 (3):\penalty0 2032–2039, 2018.

\end{thebibliography}
}

\clearpage
\renewcommand{\thepage}{S\arabic{page}}
\setcounter{page}{1}
\maketitlesupplementary
\appendix

\section{Data Collection}
\label{app:system}

\sysname\ integrates a carefully selected suite of sensors (App.~\ref{app:sensors}) into a compact handheld system with backpack-carried compute and power (App.~\ref{sec:architecture}).
Using our recording architecture, each sensor is also meticulously synchronized to a common clock (App.~\ref{app:timesync}).
To scale up data collection, we also created a standardized collection protocol and supporting infrastructure for data ingestion, monitoring, and quality assurance (App.~\ref{sec:procedure}).

\subsection{Sensors}
\label{app:sensors}
\sysname\ pairs three underexplored modalities---mmWave radar, thermal cameras, and event cameras---with lidar, IMU and stereo RGB cameras, which can be used to generate labels through our data processing pipelines, as well as to enable future forms of supervision. All sensors face forward (Fig.~\ref{fig:deathstar}) and are recorded in lossless formats which faithfully preserve all sensor readings such as radar time signals, 16-bit thermal images, and raw event streams.

In this section, we describe the design choices behind each sensor in \sysname; for detailed configuration parameters for each sensor, see Table~\ref{tab:sensor_config}.

\paragraph{Stereo RGB} The ZED~X is a global-shutter stereo camera, which provides stereo images that can be used to estimate high-resolution geometry, visual labels, and facilitate camera-sensor fusion. To align with our other short-range, wide-angle sensors, it is configured with wide-angle lenses.

\paragraph{Lidar} We want the lidar to supervise every other modality with dense depth, so its field of view must cover theirs. Since the turret lidars common in robotics cover only a narrow vertical band, we instead use the OSDome-128, a \textbf{dome} lidar which spins about an axis aligned with the field of view and covers a full 180$^\circ$, including the ground (and ceiling, when indoors). This coverage also constrains vertical motion, where turret lidars drift vertically in SLAM~\cite{laconte2019LiDAR,zhao2025superloc}.

\paragraph{IMUs} \sysname\ includes three IMUs, each recording linear acceleration and angular velocity. The GQ7 is factory calibrated for bias, scale factor, and misalignment over temperature, and has the lowest noise, with about 2$\times$ lower gyroscope and 7$\times$ lower accelerometer noise density than the lidar IMU.

\begin{figure}
    \centering
    \includegraphics[width=\columnwidth]{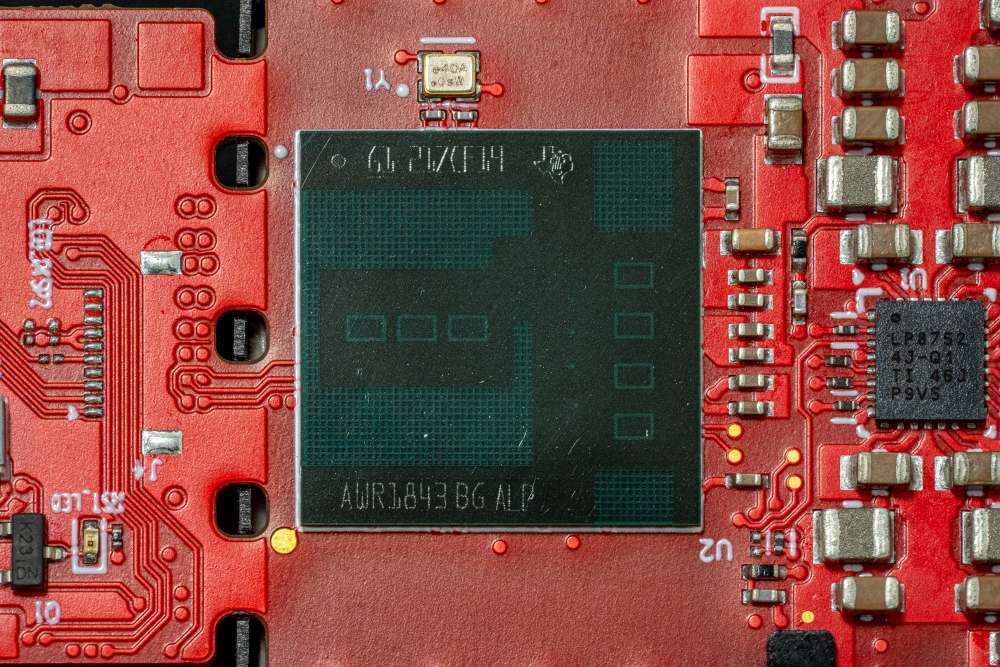}%
    \vspace{-6pt}%
    \caption{\sysname\ uses a TI AWR1843AOP radar: a compact and inexpensive \emph{antenna-on-package} radar with a roughly hemispherical gain pattern, making it ideal for close-range, wide-angle, and indoor sensing.}
    \label{fig:aop-package}
\end{figure}

\begin{table}
\setlength{\tabcolsep}{5pt}
\caption{\textbf{Radar configuration.} Taking advantage of \sysname's continuous chirp modulation, many parameters are configurable post-capture; default values used to compute the included point clouds are listed here.}
\label{tab:radar_chirp}
\vspace{-6pt}
\footnotesize
\centering
\begin{tabular}{l l}
\toprule
Parameter & Value \\
\midrule
\multicolumn{2}{l}{\textbf{Fixed at capture}} \vspace{2pt}\\
Modulation & continuous chirp, no idle gap \\
Start frequency & 77\,GHz \\
Chirp slope & 29.35\,MHz/$\mu$s \\
Samples per chirp & 512 complex, at 4\,Msps \\
Chirp cycle & 3 TX in turn, every 625\,$\mu$s (1600\,Hz) \\
Range resolution & 4\,cm \\
Maximum range & 20\,m \\
Max.\ unambiguous velocity & $\pm$1.5\,m/s \\
\midrule
\multicolumn{2}{l}{\textbf{Configurable post-capture (default values)}} \vspace{2pt}\\
Frame window & 128 cycles (80\,ms) \\
Frame stride & 64 cycles (25\,Hz frames; 50\% overlap) \\
Velocity resolution & 0.024\,m/s \\
Angle FFT & 64 bins padding for (azi, ele). \\
Detector & Cell-Averaging Smallest-Of CFAR \\
Cut field of view & $\pm60^\circ$ azimuth and elevation \\
\bottomrule
\end{tabular}
\end{table}

\begin{table*}
\setlength{\tabcolsep}{4pt}
\caption{\textbf{\sysname\ sensor configuration.} FOV is horizontal$\times$vertical; all compression algorithms with the exception of RGB are lossless.}
\vspace{-6pt}%
\label{tab:sensor_config}
\footnotesize
\centering
\begin{tabular}{l l l l >{\raggedright\arraybackslash}p{3.6cm} l}
\toprule
Sensor & Model & Rate & Resolution and FOV & Configuration & Stored as \\
\midrule
Stereo RGB & Stereolabs ZED~X & 30\,Hz & 1920$\times$1200, 110$^\circ\times$79$^\circ$ & global shutter; 2.2\,mm lenses & H.265 video \\
Lidar & OSDome-128 & 10\,Hz & 128 beams, 2048 shots/rotation, 180$^\circ$ & dome lidar & 16-bit LZMA \\
mmWave radar & TI AWR1843AOPEVM & 1600\,Hz & 3TX$\times$4RX, $\approx$60$^\circ$ ($-6$\,dB) & continuous chirp (Tab.~\ref{tab:radar_chirp}) & 16-bit I/Q, iqz \\
Stereo thermal & 2$\times$ FLIR Boson 640 & 30\,Hz & 640$\times$512, 95$^\circ\times$74$^\circ$ & FFC every 60\,s for 25 frames & 16-bit JPEG-LS \\
Stereo event & 2$\times$ Prophesee EVK4 HD & 24\,Mev/s & 1280$\times$720, 83$^\circ\times$49$^\circ$ & 4\,mm C-mount lens at f/4; IR-cut filter; contrast bias $+25$ & HDF5, LZ4 \\
\midrule
IMU (GNSS/INS) & MicroStrain GQ7 & 100\,Hz & -- & Factory calibrated & npz (deflate) \\
IMU (lidar) & TDK IAM-20680HT & 100\,Hz & -- & OSDome built-in & npz (deflate) \\
IMU (camera) & Bosch BMI088 & 200\,Hz & -- & ZED~X built-in & npz (deflate) \\
\bottomrule
\end{tabular}
\end{table*}

\paragraph{mmWave Radar} We record raw ADC samples from a TI AWR1843AOPEVM 77\,GHz radar and the DCA1000EVM capture card. The radar has similar angular resolution and gain across azimuth and elevation, with 3 transmit and 4 receive antennas in a near square and roughly hemispherical gain (with $-6$\,dB beamwidths of $\approx60^\circ$).

Instead of a short burst of chirps followed by a long idle gap, we modified the stock TI firmware so that the radar chirps continuously (Table~\ref{tab:radar_chirp}). Frames can thus be formed from any window of past chirps with any stride, rather than being fixed at capture time.

\paragraph{Stereo Thermal} As in typical uncooled microbolometers, temperature drift causes fixed-pattern noise, which the camera removes with flat-field correction (FFC). During this procedure, an internal shutter closes over the sensor while each pixel is recalibrated, freezing the image. We set FFC to run on both cameras at the same time, resulting in occasional stale stereo pairs; this is indicated by a \texttt{ffc\_status} metadata field.

\paragraph{Stereo Event} Each camera is equipped with an IR-cut filter which blocks the lidar's IR pulses to prevent spurious events. To reduce noise events, the contrast thresholds are also set slightly above their default values.

\subsection{System Architecture}
\label{sec:architecture}

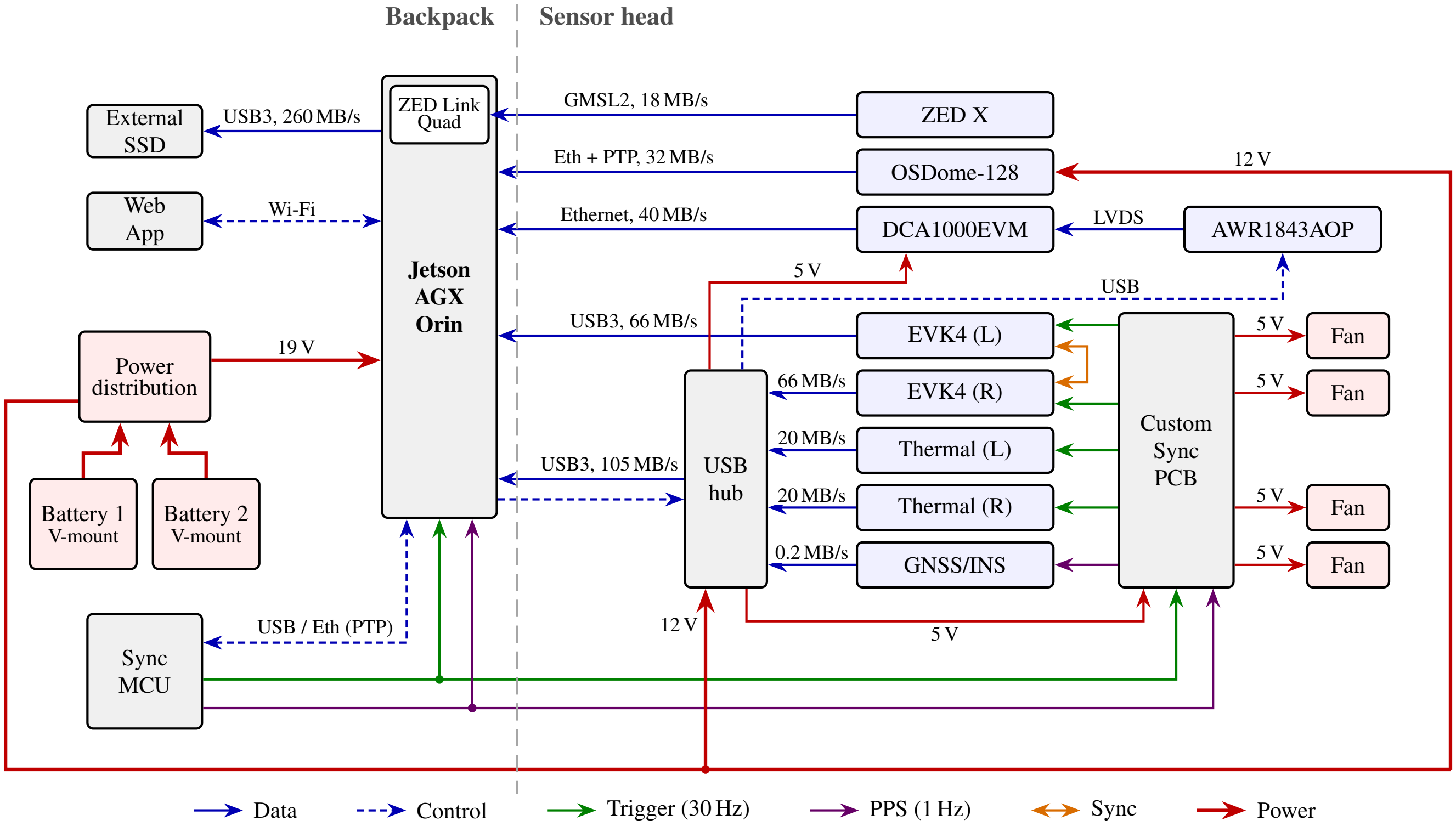
\begin{figure*}
\centering
\resizebox{\textwidth}{!}{%
\begin{tikzpicture}[
    font=\footnotesize,
    >=Stealth,
    box/.style={draw, rounded corners=2pt, thick, align=center, minimum height=5.5mm, inner sep=1.5pt},
    sensor/.style={box, fill=blue!6, minimum width=24mm},
    compute/.style={box, fill=gray!12},
    dat/.style={draw=blue!70!black, thick, ->},
    ctl/.style={draw=blue!70!black, thick, dash pattern=on 2.5pt off 1.5pt, ->},
    trg/.style={draw=green!50!black, thick, ->},
    pps/.style={draw=violet!80!black, thick, ->},
    evs/.style={draw=orange!85!black, thick, <->},
    pwr/.style={draw=red!75!black, very thick, ->},
    pwr5/.style={draw=red!75!black, thick, ->},
    power/.style={box, fill=red!8},
    lbl/.style={font=\scriptsize, inner sep=1pt, fill=white},
]
\def\xorin{0}      %
\def\xhub{3.5}     %
\def\xsens{6.3}    %
\def\xpcb{9.0}     %
\def\xfan{11.1}    %
\def\xbp{-3.6}     %
\def\xcut{0.95}    %

\node[sensor] (zed) at (\xsens, -0.00) {ZED~X};
\node[sensor] (lidar) at (\xsens, -0.70) {OSDome-128};
\node[sensor] (radar) at (\xsens, -1.40) {DCA1000EVM};
\node[sensor] (rsens) at (10.3, -1.40) {AWR1843AOP};
\node[sensor] (evl) at (\xsens, -2.70) {EVK4 (L)};
\node[sensor] (evr) at (\xsens, -3.40) {EVK4 (R)};
\node[sensor] (thl) at (\xsens, -4.10) {Thermal (L)};
\node[sensor] (thr) at (\xsens, -4.80) {Thermal (R)};
\node[sensor] (ins) at (\xsens, -5.50) {GNSS/INS};

\node[compute, minimum width=14mm, minimum height=54mm] (orin) at (\xorin, -2.225)
    {\textbf{Jetson}\\\textbf{AGX}\\\textbf{Orin}};
\node[compute, minimum width=10mm, minimum height=26.5mm] (hub) at (\xhub, -4.45) {USB\\hub};
\node[compute, minimum width=14mm, minimum height=33.5mm] (pcb) at (\xpcb, -4.1) {Custom\\Sync\\PCB};
\node[compute, minimum width=14mm, minimum height=14mm] (teensy) at (\xbp, -6.8) {Sync\\MCU};
\node[compute, minimum width=14mm] (ssd) at (\xbp, -0.2) {External\\SSD};
\node[compute, minimum width=14mm] (ui)  at (\xbp, -1.3) {Web\\App};

\node[box, fill=white, minimum width=12mm, minimum height=7mm, font=\scriptsize, inner sep=1.5pt] (zcap) at (\xorin, 0 |- zed.west) {ZED Link\\[-2pt]Quad};

\draw[dat, <-] (zcap.east) -- node[lbl, pos=0.4, above=0.5pt] {GMSL2, 18\,MB/s} (zed.west);
\foreach \s/\l in {lidar/{Eth + PTP, 32\,MB/s}, radar/{Ethernet, 40\,MB/s}, evl/{USB3, 66\,MB/s}} {
    \draw[dat, <-] (orin.east |- \s.west) -- node[lbl, pos=0.38, above=0.5pt] {\l} (\s.west);
}
\draw[dat, <-] (orin.east |- hub.west) -- node[lbl, pos=0.6, above=0.5pt] {USB3, 105\,MB/s} (hub.west);
\draw[ctl] ([yshift=-2.5mm]orin.east |- hub.west) -- ([yshift=-2.5mm]hub.west);
\draw[dat, <-] (ssd.east) -- node[lbl, above=0.5pt] {USB3, 260\,MB/s} (orin.west |- ssd.east);
\draw[ctl, <->] (ui.east) -- node[lbl, above=0.5pt] {Wi-Fi} (orin.west |- ui.east);

\foreach \s/\l in {evr/{66\,MB/s}, thl/{20\,MB/s}, thr/{20\,MB/s}, ins/{0.2\,MB/s}} {
    \draw[dat, <-] (hub.east |- \s.west) -- node[lbl, above=0.5pt] {\l} (\s.west);
}

\coordinate (t-trg) at ([yshift=-1mm]teensy.east);
\coordinate (t-pps) at ([yshift=-4.5mm]teensy.east);
\draw[trg] (t-trg) -| (\xpcb, 0 |- pcb.south);
\draw[pps] (t-pps) -| ([xshift=4.5mm]pcb.south);
\draw[trg] (orin.south |- t-trg) -- (orin.south);
\draw[pps] ([xshift=4mm]orin.south |- t-pps) -- ([xshift=4mm]orin.south);
\fill[green!50!black] (orin.south |- t-trg) circle (1.5pt);
\fill[violet!80!black] ([xshift=4mm]orin.south |- t-pps) circle (1.5pt);
\foreach \s in {thl, thr} {
    \draw[trg] (pcb.west |- \s.east) -- (\s.east);
}
\draw[pps] (pcb.west |- ins.east) -- (ins.east);
\coordinate (evl-t) at ([yshift=1.3mm]evl.east);
\coordinate (evr-t) at ([yshift=-1.3mm]evr.east);
\draw[trg] (pcb.west |- evl-t) -- (evl-t);
\draw[trg] (pcb.west |- evr-t) -- (evr-t);
\draw[evs] ([yshift=-1.3mm]evl.east) -- ++(0.4,0) |- ([yshift=1.3mm]evr.east);

\draw[ctl, <->] ([yshift=3.5mm]teensy.east) -| node[lbl, pos=0.3, above=0.5pt] {USB / Eth (PTP)} ([xshift=-4mm]orin.south);

\node[power, minimum width=16mm, minimum height=11mm] (pdb) at (\xbp, -3.2) {Power\\[-2pt]distribution};
\node[power, minimum width=13mm, minimum height=11mm] (bat1) at (\xbp-0.75, -5.0) {Battery 1\\[-2pt]{\scriptsize V-mount}};
\node[power, minimum width=13mm, minimum height=11mm] (bat2) at (\xbp+0.75, -5.0) {Battery 2\\[-2pt]{\scriptsize V-mount}};
\draw[pwr] (bat1.north) -- ++(0,0.3) -| ([xshift=-3mm]pdb.south);
\draw[pwr] (bat2.north) -- ++(0,0.3) -| ([xshift=3mm]pdb.south);
\coordinate (p12) at ([yshift=2mm]pdb.east);
\draw[pwr] (p12) -- node[lbl, above=0.5pt] {19\,V} (orin.west |- p12);
\coordinate (pbus) at (0, -8.0);
\draw[very thick, draw=red!75!black] ([yshift=-3mm]pdb.west) -| (\xbp-1.7, 0 |- pbus) -- (12.35, 0 |- pbus);
\draw[pwr] (12.35, 0 |- pbus) |- node[lbl, pos=0.75, above=0.5pt] {12\,V} (lidar.east);
\draw[pwr] ([xshift=-2.5mm]hub.south |- pbus) -- node[lbl, pos=0.8, left=1pt] {12\,V} ([xshift=-2.5mm]hub.south);
\fill[red!75!black] ([xshift=-2.5mm]hub.south |- pbus) circle (1.5pt);
\foreach \i/\y in {1/-2.70, 2/-3.40, 3/-4.80, 4/-5.50} {
    \node[power, minimum width=10mm] (fan\i) at (\xfan, \y) {Fan};
    \draw[pwr5] (pcb.east |- fan\i.west) -- node[lbl, above=0.5pt] {5\,V} (fan\i.west);
}
\draw[pwr5] ([xshift=-2mm]hub.north) |- node[lbl, pos=0.75, above=0.5pt] {5\,V} ([xshift=-6mm]radar.south |- 0,-2.05) -- ([xshift=-6mm]radar.south);
\draw[ctl] ([xshift=2mm]hub.north) |- node[lbl, pos=0.85, above=0.5pt] {USB} (rsens.south |- 0,-2.25) -- (rsens.south);
\draw[dat, <-] (radar.east) -- node[lbl, above=0.5pt] {LVDS} (rsens.west);
\coordinate (pcb-pin) at ([xshift=-4mm]pcb.south);
\draw[pwr5] ([xshift=2.5mm]hub.south) -- ++(0,-0.4) -| node[lbl, pos=0.25, below=0.5pt] {5\,V} (pcb-pin);

\draw[gray!70, thick, dash pattern=on 6pt off 3pt] (\xcut, 1.35) -- (\xcut, -8.3);
\node[anchor=base east, font=\small\bfseries, text=gray!60!black] at (\xcut-0.15, 1.1) {Backpack};
\node[anchor=base west, font=\small\bfseries, text=gray!60!black] at (\xcut+0.15, 1.1) {Sensor head};

\begin{scope}[shift={(-3.6, -8.5)}]
    \coordinate (leg0) at (0, 0);
    \foreach \st/\name [count=\i, remember=\i as \j (initially 0)] in {dat/Data, ctl/Control, trg/Trigger (30\,Hz), pps/PPS (1\,Hz), evs/Sync, pwr/Power} {
        \draw[\st] ([xshift=6mm]leg\j.east) -- ++(0.6,0) node[right, text=black] (leg\i) {\name};
    }
\end{scope}
\end{tikzpicture}%
}%
\vspace{-6pt}%
\caption{Hardware diagram of the \sysname\ data collection platform, showing each major component, as well as communication and control signals. All data rates reflect average recorded rates; peak rates can be substantially higher.}
\label{fig:hardware}
\end{figure*}

\paragraph{Hardware}

\sysname\ consists of a handheld sensor head and backpack unit which carries compute and power for the system, all connected by a carefully designed power and data architecture (Fig.~\ref{fig:hardware}).

\paragraph{Compute and Storage} In total, \sysname\ records about 260\,MB/s on average (roughly 0.9\,TB per hour) to a hot-swappable external NVMe SSD over USB3. All sensors connect to a Jetson Orin, with connections arranged so that high-bandwidth streams do not compete for the same link; for example, the left and right event cameras use separate USB3 ports, which reduces dropped packets when event rates are high. 

\paragraph{Networking} To enable time synchronization (\cref{sec:timesync}, App.~\ref{app:timesync}), the lidar and Teensy microcontroller which generates synchronization signals are connected to the orin via an additional PTP-capable network card (Intel X550-T2). As the DCA1000EVM capture card does not support PTP, we connect this directly to the Orin's network port.

\paragraph{Hot-Swap Capability} A key enabler of data collection at scale is the ability to collect data for extending sessions, for example, when on-location. Similar to the film industry, this requires addressing two consumable resources: storage, which we handle via hot-swappable external SSDs, and V-Mount batteries, which we use with dual-battery hot-swap plates which allow swapping batteries without powering down the system.

In total, using pairs of 99Wh batteries, the \sysname\ system can collect around 2.5 hours of data, while a 4TB external SSD lasts around 4 hours.

\paragraph{Software} We run the sensor drivers in a single Docker container with host networking. Each driver publishes over ROS~2 interface, and each sensor is recorded to its own MCAP log, split into files of about 10\,GB. Note that separating the logs prevents high-rate streams such as event cameras from delaying the others. The operator controls \sysname\ from a phone through a web app served by the Orin over Wi-Fi, which starts and stops recordings and displays the health of each sensor. After collection, the MCAP logs are extracted and compressed into the published data formats (Table~\ref{tab:sensor_config}).

\subsection{Time Synchronization}
\label{app:timesync}

The Jetson Orin provides a common time reference for the platform. Before recording, the Orin’s clock is initialized using NTP; NTP is then disabled to prevent clock adjustments from introducing timestamp discontinuities during data collection. Each device is then synchronized as follows:
\begin{itemize}
    \item \textbf{Lidar} (PTP): synchronized directly to the Orin.
    \item \textbf{Teensy} (PTP): synchronized directly to the Orin.
    \item \textbf{GQ7} (1\,Hz rising-edge PPS): takes the pulse from the Teensy and the time of each pulse from the Orin.
    \item \textbf{RGB and thermal} (30\,Hz trigger): capturing one frame per trigger; the trigger edges are timestamped by the Orin's GPIO hardware timestamping engine.
    \item \textbf{Event} (30\,Hz trigger): each trigger inserts a trigger packet among the events, which is used to map event timestamps onto the Orin's clock.
    \item \textbf{Radar} (arrival time): each chirp is stamped with the Orin's system time when its first Ethernet packet arrives.
\end{itemize}

\paragraph{Synchronization Signals} Since code execution on the Jetson Orin, which runs linux, is subject to scheduling jitter, we use a Teensy microcontroller to generate synchronization signals for both the 30\,Hz camera trigger and the GQ7 pulse-per-second (PPS) signal. Both signals are also sent to the Orin via GPIO. The camera trigger signals are timestamped by the Orin's hardware timestamp engine and recorded, while the PPS time is forwarded to the GQ7 via its driver.

\paragraph{Trigger Matching}
Each camera timestamps its frames on its own clock or on arrival at the Orin, so every frame must be matched to the trigger that caused it, even when frames are dropped. We treat the trigger line as a Z-channel~\cite{golomb1980limiting}: a camera may miss a trigger, but never captures a frame without one. At the start and end of each recording, the Teensy encodes a 13-symbol sync code on the 30\,Hz trigger clock by withholding selected pulses. Under the Z-channel, a frame where a pulse was withheld rules a candidate code out, while a few missing frames where pulses were sent are tolerated. Each code detected in a camera stream is paired with the nearest code in the trigger stream, and each frame takes the timestamp of the trigger at that clock position.

This Z-code-based system is highly robust to random frame drops. Across the dataset, only 24 streams (1.2\%) across 16 recordings (3.9\%) were not successfully synchronized at both ends using this code. Of these recordings, 17 streams over 12 recordings failed due to early cutoff, e.g., abrupt power cut or sensor disconnect. The remaining 7 streams cover 1 RGB stream and 6 event camera streams where a burst of frames or trigger signals were lost just as the synchronization signal was being sent.

\subsection{Protocol and Logistics}
\label{sec:procedure}

Over approximately nine months, 22 operators collected multimodal sensor data across a variety of indoor and outdoor environments.
To support consistent data acquisition at this scale, we established a standardized collection protocol and developed infrastructure\footnote{
While our campaign and data management toolkit is highly specific to our computing infrastructure and campaign workflow, we will also make these tools open source to serve as a reference for future efforts with similar scale and challenges.
} for continuous data collection, ingestion, monitoring, and quality assurance.

\paragraph{Collection Protocol}
To support the estimation of IMU biases and gravity direction before motion begins, each trace nominally begins with the sensor rig held stationary for $\approx$5s on a roughly level surface.
Each trace also nominally ends at its starting point to form a loop that can be used to correct and evaluate drift in the estimated trajectory.

\begin{figure*}
  \centering
  \includegraphics[width=\textwidth]{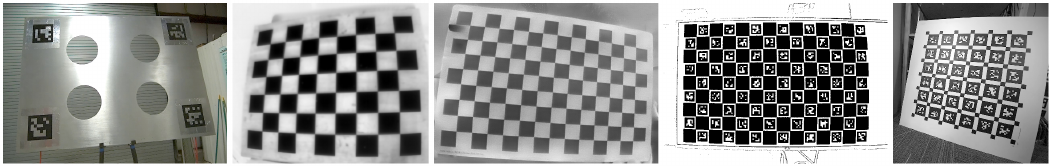}%
  \vspace{-6pt}%
  \caption{Calibration targets. From left to right: AruCo plate with circular cutouts (RGB image), heated checkerboard (thermal image), rapidly moving checkerboard (event camera), ChArUco board blinking on a monitor (event camera), and Aprilgrid (RGB image).
}
  \label{fig:all-targets}
\end{figure*}

\paragraph{Continuous Collection and Data Ingestion}
To minimize downtime between collection sessions, we designed the system with hot-swappable V-mount batteries and external SSD storage to allow operators to begin new sessions without waiting for battery recharging or data transfer. After each collection session, the collected data was uploaded to a primary staging server for extraction, processing, and quality checks by manual processes and a suite of automated systems. From the staging server, the data was then replicated to a secondary site, with additional regular tape backups taken from this secondary site.

\paragraph{Logging and Quality Assurance}
Operators recorded the location, operator identity, and other metadata using the controller app, as well as an external cloud-based spreadsheet. This metadata was then visualized by a web dashboard to track the progress of data collection and processing, including both errors reported during collection and discovered during automated and manual post-collection quality checks. As reliability is a critical concern for large campaigns with complex systems, we also meticulously tracked errors, anomalies, and other reliability issues, which we used to improve the system during course of the campaign.

\section{Calibration}
\label{app:calibration}

Using dedicated calibration sequences (App.~\ref{app:calib-data}), we provide calibrated intrinsics for all six cameras and stereo extrinsics for each pair (App.~\ref{app:calib-intrinsics}), cross-modal extrinsics of all cameras and the lidar (App.~\ref{app:calib-crossmodal}), and the extrinsics and time offsets of all three IMUs (App.~\ref{app:calib-imu}). All calibrations are also verified with held-out views, cycle consistency of independently estimated transforms, and alignment on real scenes (App.~\ref{app:calib-verify}).

\subsection{Calibration Data}
\label{app:calib-data}

Using the \sysname\ rig, we collected a number of sequences for intrinsic and extrinsic calibration.

\paragraph{Targets} As no single pattern yields reliable correspondences across all modalities, each calibration stage uses a modality-specific target (Fig.~\ref{fig:all-targets}):
\begin{enumerate}[(1)]
    \item \textbf{RGB}: An ordinary printed checkerboard;
    \item \textbf{Thermal}: A heated checkerboard using materials with different emissivity;
    \item \textbf{Event}: A rapidly moving checkerboard (intrinsics) and a flashing ChArUco pattern shown via a standard computer monitor (extrinsics);
    \item \textbf{Lidar}: a custom board with ArUco tags and circular cutouts; and
    \item \textbf{RGB--IMU}: an AprilGrid.
\end{enumerate}

\paragraph{Frame Selection} Trigger-aligned calibration views are retained only if every required sensor meets the corresponding criteria:
\begin{enumerate}[(1)]
    \item Thermal cameras must not have a flat-field correction in progress (App.~\ref{app:sensors}).
    \item Event windows must be bounded by consecutive matched trigger pulses from the hardware time synchronization system.
    \item Lidar scans must occur when both the rig and target are stationary for a complete sweep of the rotating lidar.
\end{enumerate}

\paragraph{View Diversity} To avoid over-representing any one viewpoint, we bin candidate views by where the target appears in the image (on an $8 \times 8$ grid), its distance (estimated from its apparent size), and its tilt relative to the camera. Each bin keeps at most 4 views, so that no image region, distance, or tilt dominates the fit, while also keeping solve times manageable.

\subsection{Intrinsics and Stereo Extrinsics}
\label{app:calib-intrinsics}

We calibrate all six cameras with Kalibr~\cite{furgale2013unified}, using a pinhole model with equidistant distortion for the RGB and thermal cameras and radial--tangential distortion for the event cameras. For RGB and thermal, we detect checkerboard corners directly in the images; thermal frames are first normalized from 16-bit radiometric values to 8 bits. Since event cameras do not produce intensity frames, we instead sweep a checkerboard across each event camera's field of view, reconstruct frames with E2VID~\cite{e2vid} following E2Calib~\cite{e2calib}, and detect corners in the reconstructions.

Each stereo pair is calibrated from synchronized views in which both cameras see the target, rejecting outlier views and re-solving. For intrinsic and stereo accuracy, see Table~\ref{tab:calib-intrinsics}.

\begin{table}
\centering
\caption{\textbf{Intrinsic and stereo calibration accuracy}. Intrinsic RMSE is the Kalibr reprojection error on the calibration views. Stereo epipolar error is the RMS symmetric point-to-epipolar-line distance over board corners seen by both cameras at the same instant, in undistorted pixels. Camera models: equidistant (Eq) or radial--tangential (RT).}
\vspace{-6pt}
\small
\label{tab:calib-intrinsics}
\setlength{\tabcolsep}{4pt}
\begin{tabular}{l cc cc cc}
\toprule
 & \multicolumn{2}{c}{RGB} & \multicolumn{2}{c}{Thermal} & \multicolumn{2}{c}{Event} \\
\cmidrule(lr){2-3} \cmidrule(lr){4-5} \cmidrule(l){6-7}
 & L & R & L & R & L & R \\
\midrule
Model                      & Eq & Eq & Eq & Eq & RT & RT \\
Intrinsic RMSE (px)        & 0.19 & 0.22 & 0.24 & 0.23 & 0.55   & 0.32 \\
Stereo epipolar (px)       & \multicolumn{2}{c}{0.10} & \multicolumn{2}{c}{0.55} & \multicolumn{2}{c}{0.56} \\
\bottomrule
\end{tabular}
\end{table}

\subsection{Cross-Modal Extrinsics}
\label{app:calib-crossmodal}

RGB cameras have the highest resolution, the most reliable target detection, and a field of view that overlaps every other camera and the lidar. As such, we register all sensors to the optical frame of the left RGB camera.

\paragraph{Calibration graph.} Starting from the stereo calibrations (App.~\ref{app:calib-intrinsics}), we calibrate the left camera of each non-RGB pair and the lidar against RGB$_L$, and the IMUs jointly against the ZED~X (App.~\ref{app:calib-imu}). Together, these edges form a tree rooted at RGB$_L$, and the transform between any two sensors is composed along the path between them, e.g. $T_{B \leftarrow A} = T_{B \leftarrow \mathrm{rgb}_L} \, T_{\mathrm{rgb}_L \leftarrow A}$. For thermal and event, we also calibrate the right camera against RGB$_R$; this closes a loop whose residual serves as a consistency check (App.~\ref{app:calib-verify}). Intrinsics are held fixed during all cross-modal solves.

\paragraph{RGB--Event}
Because a static target does not generate events, we display a ChArUco board that alternates between the full-contrast pattern and an alpha-blended version~\cite{rgb_event_target}. Unlike full on/off switching, alpha blending keeps the pattern continuously visible to the RGB camera while still triggering events at every transition. For each static hold, we retain the central RGB frame, accumulate events over the hold, and mark pixels firing in both polarities to form a binary target image. Corners are detected in both images and associated by ChArUco ID, so that partial views within the narrower event field of view remain usable, and the extrinsic transform is estimated from the resulting correspondences.

\paragraph{RGB--Thermal}
A heated checkerboard is used to increase corner contrast in the thermal imagery, and the extrinsic is estimated from synchronized RGB--thermal frames.

\paragraph{RGB--Lidar}
The lidar--camera extrinsic is calibrated with FAST-Calib~\cite{fast-calib} using a planar target with four circular holes and four ArUco markers. In the camera frame, the 3D hole centers are recovered from the estimated marker poses; in the lidar frame, the board plane is segmented, edge points around each hole are extracted, and a fitted circle yields the hole center. The extrinsic is the rigid transform that aligns the two sets of centers in the least-squares sense over multiple board placements spanning the shared field of view.

\subsection{Inertial Calibration}
\label{app:calib-imu}

\sysname\ carries three IMUs (Table~\ref{tab:sensor_config}): the GQ7 GNSS/INS, and the IMUs built into the OSDome-128 and the ZED~X. We estimate the extrinsics and time offset of each IMU relative to the left RGB camera in a single multi-IMU Kalibr calibration~\cite{furgale2013unified, rehder2016extending}, which fits a continuous-time trajectory to the camera's target observations and the IMU measurements (Table~\ref{tab:calib-imu}).

\paragraph{Motion} Each recording begins with the rig static to initialize the IMU biases, then excites all six degrees of freedom with increasingly aggressive motion while keeping the target in view. Short pauses throughout give the camera sharp views of the target.

\begin{table}
\centering
\small
\caption{\textbf{Inertial calibration.} $\Delta t$: estimated time offset to left RGB ($t_\text{IMU} = t_\text{RGB} + \Delta t$). All three IMUs are calibrated jointly with the ZED~X stereo pair in a single Kalibr run (shared reprojection error: 0.53\,px). Residuals are RMS over the calibration recording.
}
\vspace{-6pt}
\label{tab:calib-imu}
\setlength{\tabcolsep}{3pt}
\begin{tabular}{lccc}
\toprule
 & GQ7 & OSDome & ZED~X \\
\midrule
Rate (Hz)                          & 100     & 100      & 200     \\
$\Delta t$ (ms)                    & $-3.5$  & $+10.6$  & $+3.4$  \\
Gyro Residuals (rad/s)             & 0.0032  & 0.0241   & 0.0081  \\
Accelerometer Residuals (m/s$^2$)  & 0.026   & 0.356    & 0.394   \\
\bottomrule
\end{tabular}
\end{table}

\subsection{Verification}
\label{app:calib-verify}

We verify the calibration with held-out transfer error (Table~\ref{tab:calib-verify}) and the loop-closure, inertial, and natural-scene checks below.

\begin{table}
\centering
\caption{\textbf{Cross-modal verification.} RMSE: reprojection error of the extrinsic solve. Held-out transfer: corner error on views not used in calibration, predicted from RGB detections alone. Loop residual: rotation and translation of $T_\mathrm{loop}$, one per stereo pair. Pixel errors are in each sensor's own pixels.}
\label{tab:calib-verify}
\small
\setlength{\tabcolsep}{4pt}
\begin{tabular}{@{}l cc cc@{}}
\toprule
 & \multicolumn{2}{c}{RGB--Event} & \multicolumn{2}{c}{RGB--Thermal} \\
\cmidrule(lr){2-3} \cmidrule(l){4-5}
 & L & R & L & R \\
\midrule
Views                      & 36   & 56   & 40   & 38   \\
RMSE (px)                  & 0.50 & 0.49 & 0.43 & 0.59 \\
Held-out transfer (px)     & 0.88 & 0.84 & 0.70 & 0.78 \\
Loop rotation ($^\circ$)   & \multicolumn{2}{c}{0.030} & \multicolumn{2}{c}{0.096} \\
Loop translation (mm)      & \multicolumn{2}{c}{0.48}  & \multicolumn{2}{c}{0.81}  \\
\bottomrule
\end{tabular}
\end{table}

\begin{figure*}[t]
  \centering
  \includegraphics[width=\linewidth]{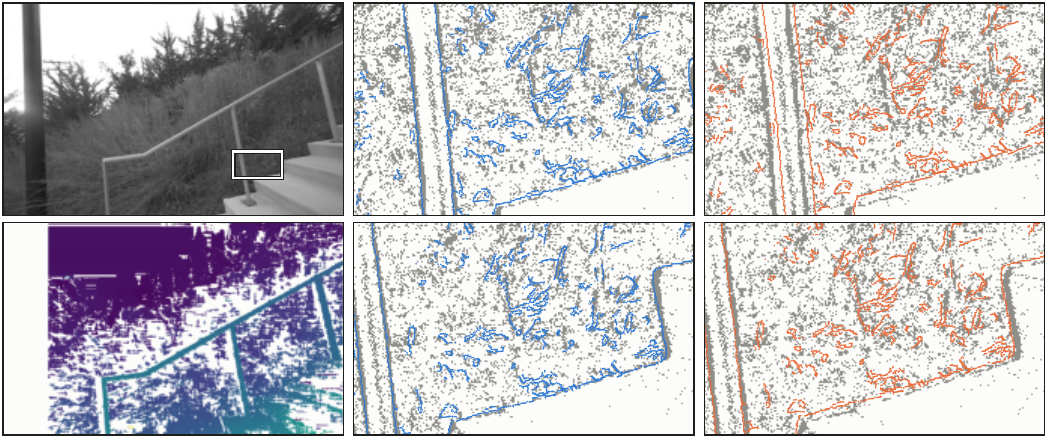}%
  \vspace{-6pt}%
    \caption{\textbf{RGB--event alignment on a natural scene.} Left: RGB image (box marks the crop shown) and stereo depth. RGB edges are lifted to 3D with stereo depth and projected into the left (top) and right (bottom) event cameras, overlaid on 6\,ms of events (gray). With our calibration (blue), 89--91\% of edge points lie within 1\,px of an event, vs.\ 59--71\% with CAD extrinsics (orange).}
  \label{fig:calib-transfer}
\end{figure*}

\paragraph{Consistency} The stereo and cross-modal extrinsics are estimated separately, so composing them around a cycle should return the identity:
\begin{equation}
T_\mathrm{loop} = T_{\mathrm{rgb}_L \leftarrow X_L} \; T_{X_L \leftarrow X_R} \; T_{X_R \leftarrow \mathrm{rgb}_R} \; T_{\mathrm{rgb}_R \leftarrow \mathrm{rgb}_L},
\end{equation}
where $X$ is thermal or event. We report the rotation angle and translation norm of $T_\mathrm{loop}$ (Table~\ref{tab:calib-verify}).

\paragraph{Inertial} As IMU calibration has no target-based equivalent, we instead report the gyroscope and accelerometer residuals of the joint multi-IMU solve~\cite{rehder2016extending} over the calibration recording (Table~\ref{tab:calib-imu}).

\paragraph{Natural Scenes} Since target-based checks only cover poses where the target was visible, we also check alignment on natural scenes. We lift RGB edges to 3D using stereo depth and project them into each event camera (Fig.~\ref{fig:calib-transfer}). With our calibration, 89--91\% of edge points fall within 1\,px of an event, compared with 59--71\% using the CAD extrinsics. The extrinsics are also used directly by the reference trajectories, which rely on lidar--camera alignment and IMU integration (App.~\ref{app:slam}).

\section{Data Processing and Labeling}
\label{app:labels}

Beyond the raw sensor streams, \sysname\ provides labels and derived data computed from the lidar, IMU, and stereo RGB recordings.

\subsection{Reference Trajectories}
\label{app:slam}

\paragraph{Frontend} We use SE3-LIVOM~\cite{shin2026icra}, which estimates SE(3) states at the lidar rate from the OSDome-128 lidar scans, the GQ7 IMU, and the stereo ZED~X images (App.~\ref{app:sensors}). Specifically:
\begin{itemize}
    \item Each scan is down sampled with a grid between 0.1 and 0.5m, adapted per scan to keep about 2000 inliers, and registered with a probabilistic point-to-plane model against a 0.4m voxel map that slides with the sensor ($\pm$100m).
    \item Images are down scaled by half and every third frame (10\,Hz) is used for a sparse direct photometric update in the style of FAST-LIVO2~\cite{zheng2024fast}.
    \item Short GQ7 IMU outages are filled with the lidar's built-in IMU. Lidar gaps of 4--10s reset the local map; gaps exceeding 10s stop the trajectory.
\end{itemize}

\paragraph{Backend}
The backend uses top-down plane bundle adjustment, followed by scan-level refinement:

\begin{enumerate}[(1)]
    \item \textbf{Submap construction.}
    The trajectory is divided into rigid submaps whenever the motion exceeds 6\,m or 120$^\circ$.

    \item \textbf{Loop candidate selection.}
    A pair of keyframes is considered a loop candidate if
    (a) they are within 5\,m in the current trajectory estimate,
    (b) they are at least 30\,s apart, and
    (c) they pass a SOLiD~\cite{kim2024narrowing} similarity check.
    The start--end pair is also always tested, regardless of these conditions.

    \item \textbf{Loop registration and verification.}
    Each candidate is registered using KISS-Matcher~\cite{lim2025kissmatcher} and refined with point-to-plane ICP.
    A loop closure is then accepted only if it improves alignment on held-out scan pairs.

    \item \textbf{Submap optimization.}
    The rigid submaps are jointly optimized using shared-plane, odometry, gravity, and accepted loop-closure factors.

    \item \textbf{Scan-level refinement.}
    Individual scan poses are then refined in bounded windows, using IMU factors and re-deskewing.

    \item \textbf{Validation.}
    If the final result fails validation, the original frontend trajectory is returned unchanged.
\end{enumerate}

\begin{figure*}[t]
\centering
\includegraphics[width=\textwidth]{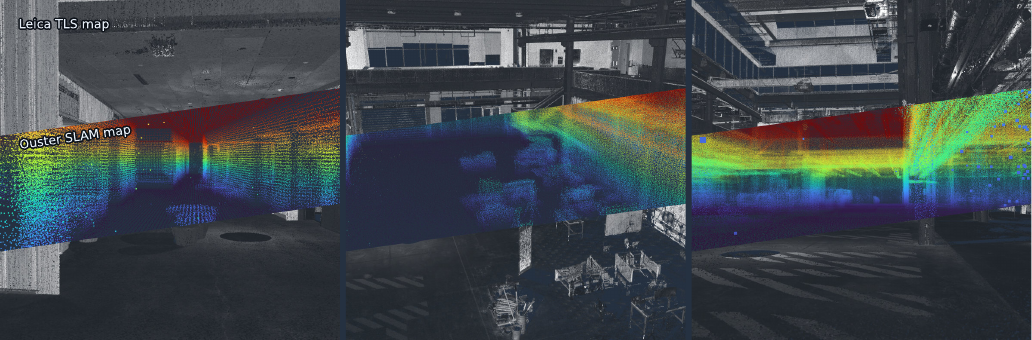}%
\vspace{-6pt}%
\caption{Ground-truth map versus lidar map. The 1\,cm Leica terrestrial laser scan (TLS) of the building, shaded by return intensity, with a stripe showing the Ouster lidar map of the same place.}
\label{fig:leica-scan}
\end{figure*}

\paragraph{IMU-Rate Trajectory} The 10\,Hz lidar-rate states are upsampled to 100\,Hz by re-integrating the GQ7 IMU measurements between consecutive states.
Integration starts from the earlier state, using its estimated accelerometer and gyroscope biases to correct the measurements; any remaining mismatch at the next state is then distributed linearly over the interval.

Poses in gaps over 0.5\,s (lidar dropouts) rely on the IMU alone are flagged in the release metadata as (\texttt{imu\_only}).

\paragraph{Early Termination} Trajectories are terminated early if a lidar gap exceeds 10\,s or the estimated speed exceeds 15\,m/s. At time of writing, 17 trajectories terminate early, leaving 3.9\,h of data without poses.

\paragraph{Quality Control}
Each candidate trajectory is automatically screened for two kinematic anomalies: speeds unrealistic for a handheld platform, and sudden jumps where the motion between consecutive poses differs sharply from the motion immediately before and after.
Each anomaly is flagged at one of two severity levels:
\begin{center}
\footnotesize
\setlength{\tabcolsep}{5pt}
\begin{tabular}{l c c c c}
\toprule
Level & Speed & Jump & Rotation & Traces/Total \\
\midrule
Warning & $>$3\,m/s & $>$0.15\,m & $>$18$^\circ$ & 13/406 \\
Severe & $>$5\,m/s & $>$0.30\,m & $>$45$^\circ$ & 11/406 \\
\bottomrule
\end{tabular}
\end{center}

Note that this screening does not detect gradual drift directly; it only identifies failures that produce implausible speeds or abrupt pose jumps.

A human reviewer inspects flagged trajectories and selects the result for release.
The screening results and reviewer notes are included in the release metadata.
Each released trajectory is also assigned one of two accuracy classes, depending on whether its drift is bounded over the full trajectory:
\begin{itemize}
    \item \textbf{Global} (50.8\,h):
    The backend result is accepted with a loop closure tying its endpoint, bounding drift over the entire trajectory.

    \item \textbf{Local} (58.0\,h):
    Without global loop closures, these remaining trajectories are accurate over short segments but may have unbounded drift.
    These include trajectories that do not return to their start, lack sufficient overlap for loop closure, fail loop-closure registration or backend validation, or terminate early.
\end{itemize}
We continue to improve the trajectory estimates and will release updated versions with the dataset.

\subsection{Ground-Truth Laser Scans}
\label{app:laserscan}

Evaluation against independently acquired terrestrial laser scans shows centimeter-level agreement with our reference trajectories, supporting their use for benchmarking state estimation and supervising learning-based odometry.

We constructed ground-truth trajectories at eight sites by registering each OSDome-128 lidar scan to a site map acquired with a Leica BLK360 terrestrial laser scanner (TLS), where each map combines many registered scans of a single site. The median scan-to-map residual ranges from 1.6 to 2.7cm across traces. Scans that could not be reliably registered with the map were omitted, yielding a median ground-truth coverage of 94\% per trace.

Using these maps, we find that the reference trajectories closely match both the ground-truth trajectories and the TLS maps.
After a single SE(3) alignment per trace with scale fixed, the median Absolute Trajectory Error (ATE) RMSE is 5.8cm, and the median rotation RMSE is 0.51\(^\circ\). Maps reconstructed from the reference trajectories also have a median symmetric Chamfer RMS distance of 5.4,cm from the TLS maps.
Crucially, \emph{local} trajectories are also nearly as accurate as \emph{global} trajectories, with median ATE RMSE values of 5.8 and 5.6cm, respectively.

\subsection{Camera-Based Pseudo-labels}
\label{app:camera-labels}

\begin{table*}
\centering
\small
\caption{Class descriptions.}
\vspace{-8pt}
\label{tab:coarse_ontology}
\begin{tabularx}{\textwidth}{r l l X}
\toprule
ID & Class & Signature & VIPSeg classes \\
\midrule
0  & void          & excluded from supervision                  & ambiguous, unreliable or absent classes (58) \\
1  & ground        & natural, rough support surface             & ground, grass \\
2  & pavement      & constructed, smooth support surface        & floor, road, path, crosswalk, athletic field, carpet \\
3  & stairs        & stepped range profile                      & stair, escalator \\
4  & wall          & large vertical plane                       & wall, building, house, door, window, pillar, bridge, tower, billboard, curtain, \ldots \\
5  & ceiling       & horizontal surface overhead                & ceiling \\
6  & pole          & thin vertical or linear structure          & pole, fence, handrail, lamp, traffic light, pipeline, roadblock, \ldots \\
7  & vegetation    & porous volumetric scatterer                & tree, flower, other plant \\
8  & water         & specular; lidar dropout                    & sea, river, lake, waterfall, water \\
9  & sky           & no return                                  & sky \\
10 & person        & small dynamic body                         & person, skateboard \\
11 & vehicle       & car-sized rigid body                       & car \\
12 & cycle         & thin two-wheeled body                      & bicycle, motorcycle \\
13 & large vehicle & bus- or truck-sized rigid body             & bus, truck, train \\
14 & object        & static obstacle above the support surface  & table, chair, bench, sofa, shelf, trash can, stone, sculpture, \ldots \\
\bottomrule
\end{tabularx}
\end{table*}

We provide three pseudo-label streams; each stream uses the left RGB camera frame, and is computed for the full 30Hz data rate.

\paragraph{Dense Stereo Depth}
We run Fast-FoundationStereo~\cite{fastfoundationstereo} on the rectified stereo pair at $960\times600$\footnote{
Since TensorRT requires all dimensions to be divisible by 32, we replicate-pad to $960\times800$, then crop after. 
} quarter-resolution, with a maximum disparity of 256 pixels (with respect to the downsampled image).
Disparity is stored as 16-bit fixed point in units of $1/256$px, and is compressed losslessly with JPEG-LS.
Metric depth then follows from $Z = f_x B / d$, with stereo baseline $B \approx 120$\,mm and rectified focal length $f_x$ (App.~\ref{app:calibration}).

\paragraph{Panoptic Segmentation}
We run VidEoMT~\cite{VidEoMT} with a ViT-L DINOv3 backbone and the released VIPSeg~\cite{vipseg} checkpoint on rectified left images at the model's native $1152\times720$ resolution.
\begin{itemize}
    \item Images are processed in clips of eight frames, with query class logits averaged within each clip and query state carried across clips. Note that a segment's class label may change at clip boundaries.
    \item We lower the object-mask and overlap thresholds from \(0.8\) to \(0.5\), since the defaults leave 12--18\% of pixels unlabeled in each sequence, mostly on large ground and wall regions.
    \item Queries that remain active across consecutive clips retain their track IDs; queries that become inactive and later reappear receive new IDs.
    \item Each \emph{stuff} class is merged into a single segment per clip without a track ID.
\end{itemize}

\paragraph{Coarse Class Definitions}
We merge VIPSeg classes into 15 coarse classes based on how radar, lidar, or thermal cameras would observe them (Tab.~\ref{tab:coarse_ontology}).
For example, indoor walls, building facades, and windows set into them all map to \texttt{wall}.
Grass maps to \texttt{ground} because it forms a support surface, whereas \texttt{vegetation} represents plants whose branches and leaves scatter sensor signals throughout a volume.

We map classes that are ambiguous, unreliable, rare, or absent in our data to \texttt{void} and exclude them from supervision.
These include \texttt{wheeled\_machine}, which includes cranes, robots, and strollers, \texttt{rail} which unreliably maps to railway tracks, as well as small household objects and animals.
Unlabeled pixels also map to \texttt{void}.

\begin{figure}
\includegraphics[width=\columnwidth]{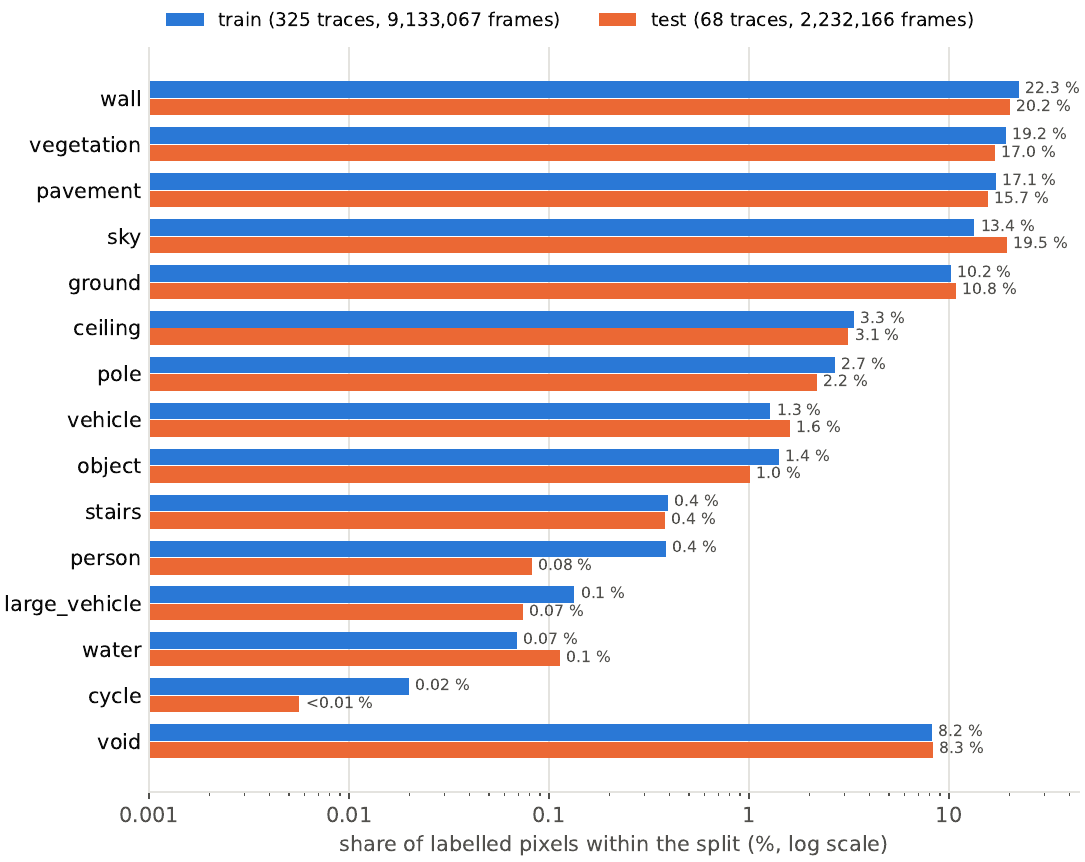}%
\vspace{-3pt}%
\caption{Pixel-wise segmentation label distribution; train and test splits have roughly equal distributions.}
\label{fig:seg_class_dist}
\end{figure}

Overall, the class distributions for the train and test splits are quite similar (Fig.~\ref{fig:seg_class_dist}).

\paragraph{Human Pose} We compute human pose in the form of COCO keypoints using \texttt{yolo26x-pose}~\cite{yolo26} at full resolution (with center cropping to $1920{\times}1184$). All detections use the default confidence threshold of 0.25.

\subsection{Radar Point Clouds}
\label{app:radar-pc}
We release radar point clouds computed from windows of 128 chirp cycles (80\,ms) with a stride of 64 (50\% overlap), yielding 25\,Hz frames (Tab.~\ref{tab:radar_chirp}). Each frame goes through range, Doppler and angle FFTs (64-bin azimuth/elevation, with TDM-MIMO Doppler phase correction). Points are detected with CASO-CFAR algorithm on the range--Doppler map and kept within a $\pm60^\circ$ field of view, each with its 3D position, radial velocity and signal-to-noise ratio.

\begin{figure*}[t]
\includegraphics[width=\textwidth]{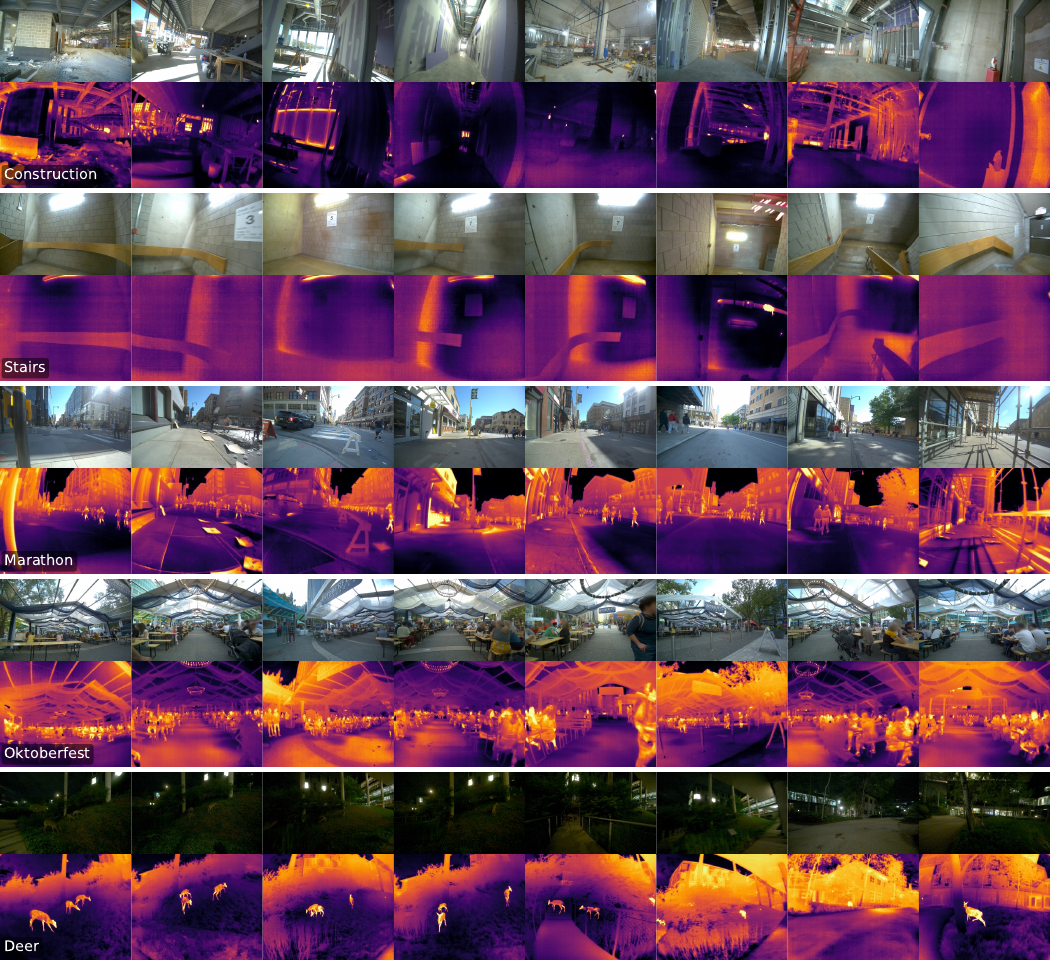}%
\vspace{-6pt}%
\caption{Each filmstrip shows eight moments from one trace, with the left RGB image above the corresponding left thermal image: an active construction site, enclosed stairwells, a city marathon, a festival beer tent, and deer on campus at night.}
\label{fig:special}
\end{figure*}

\section{Special Split}
\label{app:special}

In addition to indoor, outdoor, offroad, and night categories (Sec.~\ref{sec:env}), \sysname\ includes a \textit{Special} split of one-off traces, which totals 3.1 hours (2.9\% of the dataset; Fig.~\ref{fig:data_dist}). Fig.~\ref{fig:special} shows five examples:
\begin{itemize}
    \item \textbf{Construction}: a walk through an active construction site with unfinished interiors and other construction materials
    \item \textbf{Stairs}: climbing up and down enclosed stairwells
    \item \textbf{Marathon}: a marathon with runners and spectators, recorded from spectator areas
    \item \textbf{Oktoberfest}: a crowded festival, with hundreds of people both standing and seated
    \item \textbf{Deer}: a herd of deer at night, which is barely visible in RGB but stands out clearly in thermal images
\end{itemize}
Note that these scenes are challenging to replicate in order to obtain in-distribution training data; as such, this split is well-suited to evaluating the generalizability of models to novel scenarios.

\section{Odometry Benchmark}
\label{app:odometry}

In this section, we provide details for the \sysname\ odometry benchmark (Sec.~\ref{sec:odometry}), including the traces, inputs and parameters, and evaluation protocol, followed by the full results (\cref{tab:odometry}). All methods are implemented using their authors' publicly available code, and evaluated offline in a single run over each complete trace.

\subsection{Traces}
From our test split, we select the traces whose reference trajectory is loop-closed and therefore has higher global accuracy (\emph{global}, App.~\ref{app:slam}), and which pass the kinematic screening. This gives 41 traces (9.6\,h, 41.6\,km; \cref{tab:odometry_traces}) that span four environments, indoor, outdoor, off-road and night, with a comparable total distance in each (7--12\,km).

\begin{table}[t]
  \centering
  \caption{\textbf{Odometry benchmark traces.} Test traces with end point loop-closed ground truth trajectory, per environment. Motion: number of traces
    driven forward (F), lateral (L) and backward (B).}
    \vspace{-6pt}
  \label{tab:odometry_traces}
  \setlength{\tabcolsep}{4pt}
  \begin{tabular}{l ccccc}
    \toprule
    & Traces & Duration & Distance & Speed & Motion \\
    & & (h) & (km) & (m/s) & F/L/B \\
    \midrule
    Indoor   & 27 & 3.1 & 12.3 & 1.1 & 12/7/8 \\
    Outdoor  & 4  & 2.1 & 10.5 & 1.4 & 4/0/0 \\
    Off-road & 4  & 1.5 & 7.2  & 1.3 & 3/1/0 \\
    Night    & 6  & 2.8 & 11.6 & 1.1 & 5/1/0 \\
    \midrule
    Total    & 41 & 9.6 & 41.6 & 1.2 & 24/9/8 \\
    \bottomrule
  \end{tabular}
\end{table}

\subsection{Inputs and Parameters}
All methods are given the same sensor data and the released calibration (App.~\ref{app:calibration}). To keep the comparison fair, we keep each method's published defaults and only modify parameters which describe our sensors, such as the extrinsics and the radar Doppler resolution. The few other changes are noted below with their reasons. No parameters are tuned on the test split.
\paragraph{Radar} methods were all developed for point clouds with Doppler velocity, using point clouds we derive from the raw radar data (App.~\ref{app:radar-pc}). aaucns\_rio~\cite{michalczyk2024fgrio} uses its factor-graph back end on the 100 strongest points per scan to remain tractable.

\paragraph{IMU} data for sensor-fusion methods comes from the GQ7, which is factory calibrated and has the lowest noise (App.~\ref{app:sensors}). Learned inertial methods are evaluated on each of the three IMUs (GQ7, ZED~X and OSDome) separately, to compare IMUs of different grades.

\paragraph{Visual} methods use the left image of the rectified RGB stream ($960{\times}600$; App.~\ref{app:calib-crossmodal}), converted to grayscale. For the visual-event methods RAMP-VO~\cite{pellerito2024rampvo} and PL-EVIO~\cite{guan2024plevio}, which expect the image and the events in the same view, this image is instead warped onto the event camera with ZED stereo depth.

\paragraph{Thermal} methods use the left thermal image. CompSLAM~\cite{compslam} and ROVTIO~\cite{rovtio} take the raw 16-bit frames. For RRxIO-T, each 16-bit frame is stretched to 8 bits between its 1st and 99th percentiles, with the bounds smoothed over frames so that the brightness does not jump. Frames taken during a flat-field correction, plus two on each side, are dropped before input.

\paragraph{Event} methods all use the raw 1280$\times$720 events, synchronized with the other sensors through the camera trigger records, in the representation each method was designed for. DEVO~\cite{klenk2024devo} and SDEVO~\cite{zhong2025sdevo} use 5-bin voxel grids. DEVO builds them from one undistorted camera per 33\,ms trigger interval, and SDEVO from both cameras over 50\,ms windows at 10\,Hz after rectification with our calibrated extrinsics (\cref{app:calib-data}). RAMP-VO~\cite{pellerito2024rampvo} uses 5-bin event stacks of 250k events from one undistorted camera. PL-EVIO~\cite{guan2024plevio} and ESVIO~\cite{chen2023esvio} receive the raw events and build time surfaces in their own front ends.

\subsection{Metrics}
For each environment, we report the success rate and the local and global accuracy (\cref{tab:odometry}).

\paragraph{Accuracy} is computed on translation with evo~\cite{grupp2017evo}.
\begin{itemize}
    \item \textbf{RTE} (relative translation error) is the RMSE over all pose pairs 10\,m apart along the path, in percent of 10\,m.
    \item \textbf{ATE} (absolute trajectory error) is the RMSE of the position error as a percentage of the path length, after aligning only the first estimated pose to the reference.
\end{itemize}
Both are reported as the median over the successful runs of each environment, so low errors can come from completing only the easier traces.

\paragraph{Robustness} is measured by the success rate, the share of the reference distance tracked over all traces of an environment. How much of a trace counts as tracked depends on the outcome of the run.
\begin{itemize}
    \item \textbf{Diverged} runs count no distance. These have ATE above 100\%, where the estimator state runs away after a tracking failure rather than drifting slowly.
    \item \textbf{Crashed or stopped early} runs count the distance covered. In this case, the method exits with an error, or its estimate covers less than 90\% of the trace.
    \item \textbf{Successful} runs, count the whole trace.
\end{itemize}
The mean success rate averages the four environments equally, so that the many short indoor traces do not dominate.

\begin{table*}
  \centering
  \caption{\textbf{Odometry on the test split.} Relative translation error
    (RTE), absolute trajectory error (ATE) and success rate (Succ.) in \%,
    as defined in App.~\ref{app:odometry}. Mean: success rate averaged over
    the four environments. Sensors: radar (R), IMU (I), and RGB (V),
    thermal (T) and event (E) camera; single camera unless prefixed by 2
    for stereo (\eg 2V). $^\dagger$Monocular without IMU: evaluated after
    scale alignment.}
  \label{tab:odometry}
  \setlength{\tabcolsep}{4pt}
  \small
  \begin{tabular}{ll ccc ccc ccc ccc c}
    \toprule
    & & \multicolumn{3}{c}{Indoor}
      & \multicolumn{3}{c}{Outdoor}
      & \multicolumn{3}{c}{Off-road}
      & \multicolumn{3}{c}{Night}
      & Mean \\
    \cmidrule(lr){3-5} \cmidrule(lr){6-8} \cmidrule(lr){9-11}
    \cmidrule(lr){12-14} \cmidrule(lr){15-15}
    Sensors & Method
      & RTE & ATE & Succ.
      & RTE & ATE & Succ.
      & RTE & ATE & Succ.
      & RTE & ATE & Succ.
      & Succ. \\
    \midrule
    \multirow{5}{*}{R+I}
      & EKF-RIO~\cite{doer2020ekfrio,doer2020rioonline}
        & 6.0 & 1.7 & 94
        & 14.3 & 13.4 & 100
        & 13.6 & 8.9 & 70
        & 11.0 & 7.2 & 100
        & 91 \\
      & x-RIO~\cite{doer2022xrio}
        & 8.9 & 3.7 & 90
        & 15.6 & 8.7 & 69
        & 15.2 & 8.3 & 83
        & 14.2 & 5.6 & 100
        & 86 \\
      & MROSE~\cite{huang2024mrose}
        & 6.1 & 1.3 & 100
        & 11.6 & 4.5 & 100
        & 9.3 & 3.0 & 100
        & 6.8 & 1.3 & 100
        & 100 \\
      & aaucns\_rio~\cite{michalczyk2024fgrio}
        & 7.0 & 3.4 & 100
        & 13.3 & 27.0 & 43
        & 10.5 & 17.7 & 100
        & 9.4 & 10.2 & 100
        & 86 \\
      & RIG~\cite{nissov2026rig}
        & 5.0 & 1.9 & 96
        & 21.8 & 6.1 & 96
        & 15.7 & 3.4 & 100
        & 14.7 & 2.7 & 100
        & 98 \\
    \midrule
    \multirow{2}{*}{R+V+I}
      & RRxIO~\cite{doer2021rrxio}
        & 6.0 & 3.9 & 96
        & -- & -- & 0
        & 8.0 & 8.7 & 25
        & 9.9 & 11.1 & 68
        & 47 \\
      & RadVIO~\cite{nissov2026radvio}
        & 6.7 & 1.7 & 65
        & 24.7 & 2.5 & 29
        & 21.9 & 6.4 & 47
        & 21.1 & 4.4 & 100
        & 60 \\
    \midrule
    R+T+I
      & RRxIO-T~\cite{doer2021rrxio}
        & 5.8 & 5.4 & 82
        & 14.3 & 11.7 & 40
        & 28.0 & 11.5 & 70
        & 10.2 & 14.1 & 13
        & 51 \\

    \midrule
        \multirow{2}{*}{V+I}
      & ROVTIO~\cite{rovtio}
        & 7.8 & 1.0 & 100
        & 9.0 & 4.1 & 69
        & 18.8 & 8.6 & 45
        & 9.0 & 1.6 & 60
        & 68 \\
      & CompSLAM~\cite{compslam}
        & 7.0 & 1.0 & 100
        & 10.0 & 3.8 & 69
        & 22.8 & 8.9 & 22
        & 10.0 & 1.4 & 60
        & 63 \\
    \midrule
    \multirow{2}{*}{T+I}
      & ROVTIO~\cite{rovtio}
        & 17.3 & 2.7 & 75
        & 21.3 & 4.9 & 69
        & 9.9 & 4.1 & 25
        & 15.0 & 5.0 & 56
        & 56 \\
      & CompSLAM~\cite{compslam}
        & 22.2 & 3.6 & 64
        & 22.8 & 5.0 & 69
        & 10.1 & 3.4 & 25
        & 14.9 & 4.2 & 39
        & 49 \\
    \midrule
    \multirow{2}{*}{V+T+I}
      & ROVTIO~\cite{rovtio}
        & 7.3 & 1.0 & 100
        & 17.7 & 5.0 & 69
        & 18.3 & 7.0 & 45
        & 8.7 & 1.9 & 60
        & 68 \\
      & CompSLAM~\cite{compslam}
        & 11.3 & 2.0 & 100
        & 9.8 & 3.1 & 40
        & 24.1 & 19.7 & 25
        & 11.4 & 0.9 & 22
        & 47 \\
    \midrule
    E
      & DEVO$^\dagger$~\cite{klenk2024devo}
        & 65.2 & 4.5 & 24
        & 53.5 & 3.4 & 100
        & 43.8 & 6.1 & 47
        & 100.5 & 2.0 & 17
        & 47 \\
    \midrule
    2E
      & SDEVO~\cite{zhong2025sdevo}
        & 34.6 & 11.1 & 98
        & 36.3 & 10.9 & 100
        & 27.9 & 9.7 & 87
        & 48.8 & 5.5 & 100
        & 96 \\
    \midrule
    V+E
      & RAMP-VO$^\dagger$~\cite{pellerito2024rampvo}
        & 44.7 & 2.9 & 32
        & 86.4 & 4.9 & 69
        & 58.0 & 1.8 & 70
        & 16.9 & 0.9 & 55
        & 57 \\
    \midrule
    V+E+I
      & PL-EVIO~\cite{guan2024plevio}
        & 15.5 & 5.4 & 54
        & 339.0 & 11.1 & 44
        & 214.6 & 18.0 & 45
        & -- & -- & 0
        & 36 \\
    \midrule
    2V+2E+I
      & ESVIO~\cite{chen2023esvio}
        & 6.5 & 5.4 & 76
        & 6.5 & 7.2 & 44
        & 8.8 & 10.6 & 47
        & -- & -- & 0
        & 42 \\
    \midrule
    \multirow{3}{*}{I$_\text{GQ7}$}
      & TLIO~\cite{liu2020tlio}
        & 10.9 & 1.4 & 100
        & 15.5 & 1.9 & 100
        & 17.1 & 4.2 & 100
        & 14.1 & 2.6 & 100
        & 100 \\
      & EqNIO~\cite{jayanth2025eqnio}
        & 10.6 & 1.4 & 100
        & 15.1 & 1.7 & 100
        & 17.2 & 4.2 & 100
        & 14.0 & 2.4 & 100
        & 100 \\
      & AirIO~\cite{qiu2025airio}
        & 20.4 & 2.7 & 100
        & 17.3 & 2.0 & 100
        & 13.4 & 2.3 & 100
        & 11.4 & 1.6 & 100
        & 100 \\
    \midrule
    \multirow{3}{*}{I$_\text{ZED}$}
      & TLIO~\cite{liu2020tlio}
        & 10.0 & 1.7 & 100
        & 15.0 & 4.4 & 100
        & 12.7 & 3.7 & 100
        & 13.2 & 3.1 & 100
        & 100 \\
      & EqNIO~\cite{jayanth2025eqnio}
        & 9.7 & 1.5 & 100
        & 13.7 & 4.2 & 100
        & 11.9 & 3.4 & 100
        & 14.1 & 3.1 & 100
        & 100 \\
      & AirIO~\cite{qiu2025airio}
        & 20.7 & 2.7 & 100
        & 20.1 & 3.7 & 100
        & 14.3 & 4.4 & 100
        & 13.8 & 3.6 & 100
        & 100 \\
    \midrule
    \multirow{3}{*}{I$_\text{OSDome}$}
      & TLIO~\cite{liu2020tlio}
        & 10.3 & 1.6 & 100
        & 16.2 & 9.8 & 100
        & 12.1 & 6.7 & 100
        & 15.4 & 3.5 & 100
        & 100 \\
      & EqNIO~\cite{jayanth2025eqnio}
        & 10.0 & 1.4 & 100
        & 15.4 & 9.4 & 100
        & 13.5 & 6.2 & 100
        & 15.1 & 3.1 & 100
        & 100 \\
      & AirIO~\cite{qiu2025airio}
        & 22.2 & 3.5 & 100
        & 19.8 & 4.9 & 100
        & 23.2 & 5.1 & 100
        & 20.4 & 5.5 & 100
        & 100 \\
    \bottomrule
  \end{tabular}
\end{table*}

\subsection{Results by Sensor Groups}
\cref{tab:odometry} lists the full results. Each sensor group has its own strengths and problems.

\paragraph{Radar-Inertial} methods estimate the sensor velocity from the Doppler of each radar scan and fuse it with the IMU. EKF-RIO~\cite{doer2020ekfrio} and x-RIO~\cite{doer2022xrio} do this with a filtering approach. MROSE~\cite{huang2024mrose} uses a fixed-lag smoother instead. aaucns\_rio~\cite{michalczyk2024fgrio} and RIG~\cite{nissov2026rig} add the positions or ranges of the points as another factor constrains. Because radar is unaffected by lighting and texture, these are the most robust fusion methods across the four environments. Outdoors, however, fewer radar points are detected and the velocity estimate becomes noisier. Since velocity alone cannot correct position or heading, this error accumulates over the long outdoor traces.

\paragraph{Radar-Visual-Inertial} methods add the radar velocity to a visual-inertial filter that tracks image features. RRxIO~\cite{doer2021rrxio} adds it to a photometric filter, which runs on either RGB or thermal images. RadVIO~\cite{nissov2026radvio} also uses the radar points to initialize the depth of the visual features. Indoors, where features are easy to track, these methods are accurate however less robust because the camera adds a new way to fail: when feature tracking is lost, the whole estimate diverges. On thermal images, the radar velocity makes RRxIO-T~\cite{doer2021rrxio} more robust indoors, but it still diverges on most night traces.

\paragraph{Visual-Inertial} methods track image patches in a filter fused with the IMU. ROVTIO~\cite{rovtio} and CompSLAM~\cite{compslam} both build on ROVIO's ~\cite{rovio} iterated EKF, which updates the state directly with the photometric error of each patch. On the RGB camera, both track every indoor trace, as accurately as any method in the benchmark. Outdoors and at night they still track most of the distance. Off-road they diverge on most traces, with the largest drift of any environment.

\paragraph{Thermal-Inertial} methods run ROVTIO~\cite{rovtio} and CompSLAM~\cite{compslam} on the thermal camera alone. Thermal images have low contrast and few strong corners, especially indoors, where most surfaces are at room temperature, so tracking is weaker than with RGB. The periodic flat-field correction (App.~\ref{app:sensors}) can also interrupt tracking, leaving a gap of about a second. Indoors, where the visual-inertial variants complete every trace, the thermal variants drift more and often diverge. Thermal does not help at night either, and off-road they diverge on nearly every trace.

\paragraph{Visual-Thermal-Inertial} variants run both cameras in the same filter. ROVTIO~\cite{rovtio} selects features by corner strength, which favors the stronger RGB corners, so it behaves like its visual-inertial variant. CompSLAM~\cite{compslam} diverges more often than its visual-inertial variant, mostly outdoors and at night, because a failure in either camera can derail the shared estimate. Current methods therefore do not use thermal images effectively alongside visual or inertial modalities.

\paragraph{Event-Based} methods track event patches with a learned network and refine the poses by bundle adjustment. DEVO~\cite{klenk2024devo} uses one event camera and no IMU, so it cannot measure scale and has to carry any scale error over the entire trajectory. On most traces, it fails because its estimated speed drifts away from the true one. SDEVO~\cite{zhong2025sdevo} matches each patch between the stereo event cameras, which gives it metric depth and a fixed scale. Since events respond to changes in brightness rather than to its absolute level, SDEVO is able to track every night trace without diverging.

\paragraph{Visual-Event} odometry adds RGB frames to the same learned design in RAMP-VO~\cite{pellerito2024rampvo}. Compared to DEVO, the RGB frames make it more accurate on most traces. Since it is still a single camera without an IMU, it fails in the same way as DEVO.

\paragraph{Visual-Event-Inertial} methods track features on both the event and RGB images and fuse them with the IMU in a sliding-window optimization, with one camera of each (PL-EVIO~\cite{guan2024plevio}) or stereo pairs of both (ESVIO~\cite{chen2023esvio}). When it tracks, ESVIO is the most accurate event method. When these methods fail, however, the whole estimate diverges rather than drifting. PL-EVIO estimates scale and gravity from motion during initialization, and often diverges within seconds of it. ESVIO initializes from its stereo pair and tracks for longer before it fails.

\paragraph{Learned Inertial} methods estimate translational motion from IMU measurements. TLIO~\cite{liu2020tlio} predicts displacement and uncertainty from gravity-aligned IMU data, while EqNIO~\cite{jayanth2025eqnio} extends it with equivariance to yaw rotations and reflections. AirIO~\cite{qiu2025airio} predicts body-frame velocity and uncertainty from body-frame IMU and attitude. Each method was trained and evaluated separately on measurements from three IMUs. All methods complete every trace across all environments, as they do not rely on external scene observations. EqNIO generally achieves slightly lower translation errors than TLIO. AirIO has higher RTE in most cases. Across the three IMUs, GQ7 achieves the lowest ATE in most cases, whereas OSDome exhibits notably larger errors, particularly outdoors and off-road.

\subsection{Overall Trends}
\cref{fig:odometry} in the main paper plots each method's accuracy (RTE) against its robustness (success rate) for each environment. Across environments, we see the following trends.

\paragraph{Most Methods Do Well Indoors} Most methods cluster near the ideal top-left corner, completing most traces with an RTE of 5--10\%. Camera-based methods are among the most accurate here.

\paragraph{Robustness Separates Methods More than Accuracy} Outdoors, off-road and at night, the methods spread out mostly along the vertical axis. Their RTEs stay within a similar range (roughly 7--25\%), but their success rates range from about 15\% to 100\%. Methods that rely on cameras often lose track in these environments.

\paragraph{Few Methods Track Every Trace} Only the learned inertial methods and one radar-inertial method complete every outdoor, off-road and night trace, and the latter does so with an RTE of 12\% or less in every environment. Their drift, however, grows on the long outdoor traces. No method yet matches the accuracy of camera-based methods on easy traces while staying as robust as radar on hard ones, which leaves room for multimodal odometry that is reliable and accurate across environments.

\section{Depth Estimation Benchmark}
\label{app:depth}

\paragraph{Task}
Given a single-sensor input (thermal, event, radar, or monocular/stereo RGB), a method predicts a dense metric
z-depth map in a camera view. Thermal and radar methods are evaluated in the undistorted left thermal
camera, RGB methods in the rectified left RGB camera, and event methods in the
undistorted left event camera.
\begin{figure*}[t]
\centering
\begin{subfigure}[t]{0.329\textwidth}
  \includegraphics[width=\linewidth]{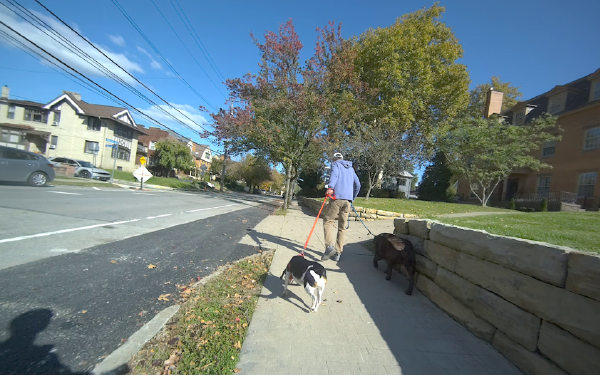}
  \caption{RGB}
\end{subfigure}\hfill
\begin{subfigure}[t]{0.329\textwidth}
  \includegraphics[width=\linewidth]{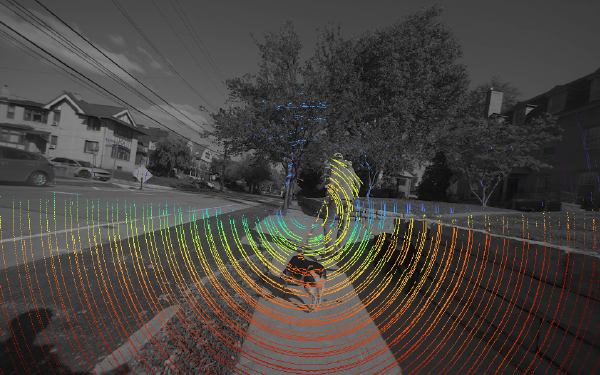}
  \caption{Reference scan}
\end{subfigure}\hfill
\begin{subfigure}[t]{0.329\textwidth}
  \includegraphics[width=\linewidth]{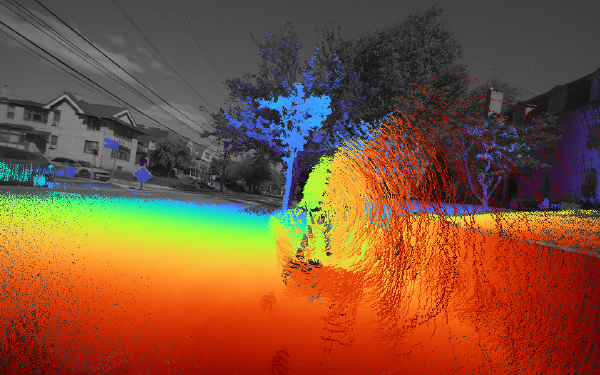}
  \caption{51 scans aggregated}
\end{subfigure}\\[2pt]
\begin{subfigure}[t]{0.329\textwidth}
  \includegraphics[width=\linewidth]{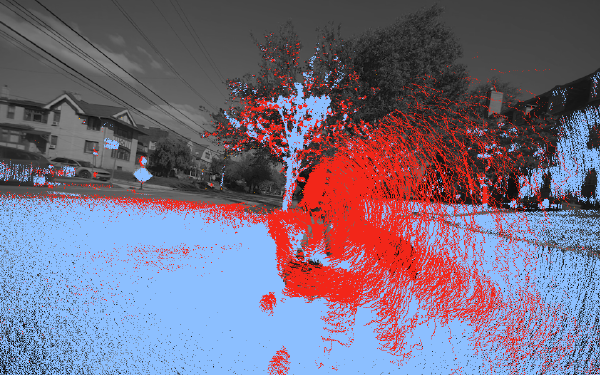}
  \caption{Ray votes: static (blue), dynamic (red)}
\end{subfigure}\hfill
\begin{subfigure}[t]{0.329\textwidth}
  \includegraphics[width=\linewidth]{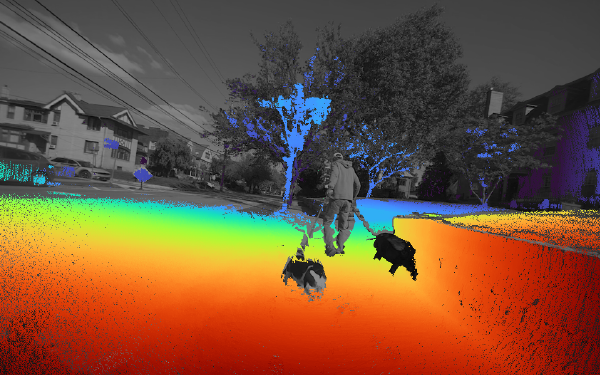}
  \caption{Static points}
\end{subfigure}\hfill
\begin{subfigure}[t]{0.329\textwidth}
  \includegraphics[width=\linewidth]{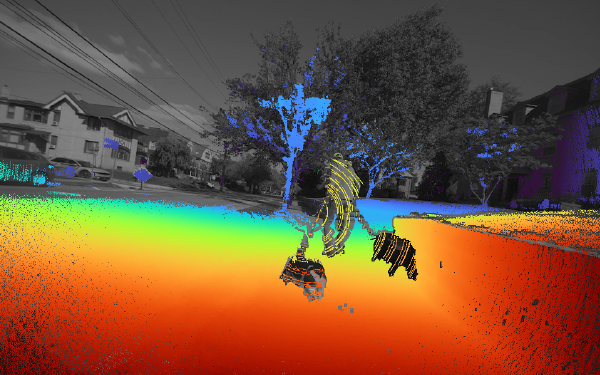}
  \caption{Ground truth: static + reference scan}
\end{subfigure}
\par\vspace{4pt}\hspace*{0.3355\textwidth}%
\includegraphics[width=0.6645\textwidth]{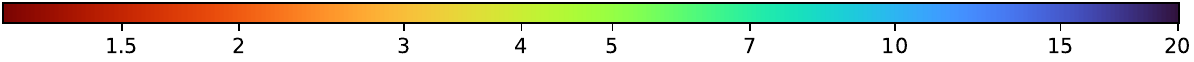}
\vspace{-12pt}%
\caption{\textbf{Lidar ground-truth depth} on the rectified left RGB frame (in meters). A single lidar scan is sparse. On the other hand, while aggregating all scans in the window fills the image, moving objects (the person and dogs) leave trails that hide the background. We therefore label each aggregated point as static (blue) if rays from other scans end at it, or dynamic (red) if they pass through it. The final depth keeps only the static points plus the reference scan, so moving objects appear where they were at capture time.}
\label{fig:lidar-gt-pipeline}
\end{figure*}
\subsection{Ground Truth}
\paragraph{GT Generation}
Since a single Ouster scan is too sparse (Fig.~\ref{fig:lidar-gt-pipeline}b), we derive dense GT by aggregation. Once per second, we select the reference scan $R$ whose mid-sweep time is closest to a camera frame and aggregate it with its $\pm 25$ neighboring scans (${\approx}\pm 2.5$,s), each deskewed into the world frame using our SLAM trajectory (App.~\ref{app:slam}). Na"ive aggregation retains ghosts of moving objects (Fig.~\ref{fig:lidar-gt-pipeline}c), so we label each point by ray voting over the remaining scans. A scan votes \emph{hit} if it observes a surface at the point and \emph{through} if it observes space beyond it. A beam without a return also votes \emph{through} if the point lies within the reflectivity-dependent detection range of the lidar; otherwise, objects backed only by sky (\eg, heads, bus roofs) would never be seen through and their ghosts would persist. 
We retain the static points that $R$ does not see through (Fig.~\ref{fig:lidar-gt-pipeline}e) and add the points of $R$ itself. Moving objects thus appear once, at their reference-time position (Fig.~\ref{fig:lidar-gt-pipeline}f).

Rendering restricts the cloud to camera-visible surfaces in three steps. First, near-side returns at depth edges are removed from every scan to prevent silhouettes from bleeding onto the background. Second, a ray-based visibility test against the range image of $R$ removes background points that appear between rings owing to the few-centimeter camera--lidar offset, as well as points whose line of sight the lidar never observed. Third, each pixel is assigned the median depth of its nearest surface, avoiding the near-bias of the minimum-samples. The cloud is rendered at the frame's capture time using the corresponding camera pose.

\begin{table}[t]
\centering
\small
\setlength{\tabcolsep}{4pt}
\begin{tabular}{l ccc}
\toprule
Stage (Fig.~\ref{fig:lidar-gt-pipeline}) & AbsRel $\downarrow$ & Within 5\% $\uparrow$ & Coverage $\uparrow$ \\
\midrule
Single scan (b) & 0.015 & 97.2 & 5.1 \\
Aggregated (c) & 0.028 & 92.3 & 66.2 \\
\textbf{Final GT} (f) & 0.021 & 94.7 & 64.9 \\
\bottomrule
\end{tabular}
\caption{\textbf{Our lidar-derived depth GT approaches single-scan accuracy of lidar but at ${\approx}13{\times}$ the coverage}. \emph{Within 5\%}:
GT pixels within 5\% of the held-out reference [\%]. \emph{Coverage}: image pixels with GT [\%].}
\label{tab:gt_stages}
\end{table}

\begin{table*}[t]
\centering\footnotesize
\setlength{\tabcolsep}{3pt}
\setlength{\aboverulesep}{0pt}\setlength{\belowrulesep}{0pt}\renewcommand{\arraystretch}{1.15}
\caption{\textbf{Depth benchmark on the test split by environment and by GT depth range}. Rel: AbsRel. Mod.: S stereo RGB, M mono RGB,
T thermal, R radar, E event. FFS: Fast-FoundationStereo. SSI is fitted on the whole image before each range is
scored. GRT has no prediction beyond about 20\,m. Bold: best per column within an alignment.}
\label{tab:depth_env}
\begin{adjustbox}{max width=\textwidth}
\begin{tabular}{ll|*{5}{cc|}|*{4}{cc|}cc}
\toprule
& & \multicolumn{10}{c||}{Environment} & \multicolumn{10}{c}{GT depth range} \\
\cmidrule{3-12}\cmidrule{13-22}
& & \multicolumn{2}{c|}{Day} & \multicolumn{2}{c|}{Indoor} & \multicolumn{2}{c|}{Outdoor} & \multicolumn{2}{c|}{Off-road} & \multicolumn{2}{c||}{Night} & \multicolumn{2}{c|}{0--2\,m} & \multicolumn{2}{c|}{2--5\,m} & \multicolumn{2}{c|}{5--10\,m} & \multicolumn{2}{c|}{10--20\,m} & \multicolumn{2}{c}{20--80\,m} \\
\cmidrule{3-4}\cmidrule{5-6}\cmidrule{7-8}\cmidrule{9-10}\cmidrule{11-12}\cmidrule{13-14}\cmidrule{15-16}\cmidrule{17-18}\cmidrule{19-20}\cmidrule{21-22}
Mod. & Method & Rel$\downarrow$ & $\delta_1\uparrow$ & Rel$\downarrow$ & $\delta_1\uparrow$ & Rel$\downarrow$ & $\delta_1\uparrow$ & Rel$\downarrow$ & $\delta_1\uparrow$ & Rel$\downarrow$ & $\delta_1\uparrow$ & Rel$\downarrow$ & $\delta_1\uparrow$ & Rel$\downarrow$ & $\delta_1\uparrow$ & Rel$\downarrow$ & $\delta_1\uparrow$ & Rel$\downarrow$ & $\delta_1\uparrow$ & Rel$\downarrow$ & $\delta_1\uparrow$ \\
\midrule
\multicolumn{2}{l|}{\textit{No alignment}} & & & & & & & & & & & & & & & & & & & & \\
S & FFS~\cite{fastfoundationstereo} & \textbf{0.19} & \textbf{0.94} & \textbf{0.16} & \textbf{0.96} & \textbf{0.16} & \textbf{0.96} & 0.26 & \textbf{0.92} & 2.05 & \textbf{0.71} & 0.93 & \textbf{0.93} & 0.62 & \textbf{0.89} & 0.50 & \textbf{0.80} & 0.39 & \textbf{0.75} & \textbf{0.29} & \textbf{0.70} \\
M & MapAnything & 0.23 & 0.69 & 0.18 & 0.73 & 0.26 & 0.67 & 0.26 & 0.65 & 0.29 & 0.56 & 0.27 & 0.68 & 0.23 & 0.69 & 0.24 & 0.61 & 0.27 & 0.51 & 0.34 & 0.34 \\
R & GRT & 0.21 & 0.64 & 0.24 & 0.56 & 0.20 & 0.69 & \textbf{0.19} & 0.69 & \textbf{0.20} & 0.69 & \textbf{0.17} & 0.79 & \textbf{0.21} & 0.68 & 0.28 & 0.46 & 0.36 & 0.35 & -- & -- \\
E & GEP & 0.20 & 0.72 & 0.20 & 0.71 & 0.17 & 0.81 & 0.23 & 0.64 & 0.41 & 0.59 & 0.42 & 0.69 & \textbf{0.21} & 0.75 & \textbf{0.21} & 0.66 & \textbf{0.23} & 0.56 & 0.32 & 0.36 \\
\midrule
\multicolumn{2}{l|}{\textit{SSI}} & & & & & & & & & & & & & & & & & & & & \\
S & FFS~\cite{fastfoundationstereo} & 0.17 & \textbf{0.94} & 0.13 & \textbf{0.95} & 0.15 & \textbf{0.96} & 0.23 & \textbf{0.92} & 0.28 & 0.75 & 0.16 & \textbf{0.93} & 0.20 & 0.90 & 0.32 & 0.81 & 0.32 & \textbf{0.74} & 0.28 & \textbf{0.70} \\
M & MapAnything & 0.11 & 0.89 & \textbf{0.07} & 0.94 & 0.12 & 0.89 & 0.15 & 0.85 & 0.17 & 0.78 & 0.11 & \textbf{0.93} & 0.12 & 0.89 & 0.18 & 0.75 & 0.23 & 0.59 & 0.32 & 0.36 \\
T & AnyThermal & 0.14 & 0.83 & 0.16 & 0.80 & 0.12 & 0.87 & 0.14 & 0.83 & \textbf{0.12} & \textbf{0.86} & 0.15 & 0.88 & 0.13 & 0.87 & 0.17 & 0.76 & 0.21 & 0.64 & \textbf{0.26} & 0.51 \\
R & GRT & 0.14 & 0.83 & 0.16 & 0.80 & 0.13 & 0.85 & 0.12 & 0.85 & 0.13 & 0.85 & \textbf{0.10} & 0.92 & 0.13 & 0.85 & 0.21 & 0.68 & 0.30 & 0.50 & -- & -- \\
E & GEP & \textbf{0.10} & 0.89 & 0.10 & 0.90 & \textbf{0.10} & 0.89 & \textbf{0.11} & 0.86 & 0.14 & 0.83 & 0.24 & 0.85 & \textbf{0.10} & \textbf{0.91} & \textbf{0.14} & \textbf{0.82} & \textbf{0.20} & 0.65 & 0.30 & 0.40 \\
\bottomrule
\end{tabular}
\end{adjustbox}
\end{table*}

\paragraph{GT Validation}

We validate the ground truth on windows spaced at least 5\,s apart by splitting the beams of the reference scan into two interleaved halves, rebuilding the ground truth from one half, and evaluating it against the other at the same instant. The final ground truth nearly matches single-scan accuracy while covering ${\approx}13{\times}$ more of the image (64.9\% vs.\ 5.1\%; Tab.~\ref{tab:gt_stages}). Naive aggregation reaches similar coverage but lower accuracy, since moving objects leave trails. The final ground truth is also more accurate than every baseline (Tab.~\ref{tab:depth_env}).

\subsection{Evaluation Setup}
\paragraph{Metrics}
Let $\hat d$ and $d$ denote the predicted and GT depth. For each image, we evaluate GT pixels in $(0.001, 80)$\,m for
which the method provides a prediction, with predictions clamped to the same range. Metrics are averaged over the
pixels of each image and then over the images of a split. We report
AbsRel $=\mathrm{mean}\,|\hat d - d|/d$ and $\delta_1$,
the fraction of pixels with $\max(\hat d/d,\, d/\hat d) < 1.25$.

\paragraph{Alignment}
As some methods predict metric depth and others predict depth only up to scale and shift, we report two alignments
and compare methods only within an alignment. \emph{None} evaluates the raw prediction and applies to metric methods
only. \emph{SSI} (scale- and shift-invariant) fits a per-image scale $s$ and shift $t$ by least squares on the
relative error,
\vspace{-0.4cm}
\begin{equation}
  (s, t) = \arg\min_{s,t} \sum_{i \in \mathcal{I}} \left(\frac{s\,\hat d_i + t - d_i}{d_i}\right)^2 ,
\end{equation}
where $\mathcal{I}$ excludes the 20\% of pixels with the largest relative residuals after median scaling,
following the trimmed loss of MiDaS~\cite{midas}. All pixels, including trimmed ones, are subsequently evaluated.

\paragraph{Depth Ranges}
We additionally evaluate each method by GT depth range (0--2, 2--5, 5--10, 10--20 and 20--80\,m), fitting the
alignment on the full image and scoring only the pixels within each range.

\subsection{Baselines}
We use the following baselines:
\begin{itemize}
  \item \textbf{Fast-FoundationStereo}~\cite{fastfoundationstereo} (stereo RGB, metric).
  \item \textbf{MapAnything}~\cite{mapanything} (monocular RGB, metric): given the camera intrinsics.
  \item \textbf{AnyThermal}~\cite{maheshwari2026anythermal} (monocular thermal, relative) with a DPT head; evaluated
    under SSI only.
  \item \textbf{GRT}~\cite{huang2025towards} (radar, metric): depth of the first occupied voxel along each camera ray
    of its 3D occupancy grid, which extends to ${\approx}20$\,m.
  \item \textbf{GEP}~\cite{gep} (events, metric): Stage-1 event encoder and Stage-2 transformer with the GEP depth
    head, evaluated on its Stage-2 token region (central columns).
\end{itemize}

\begin{figure*}[t]
  \centering
  \includegraphics[width=0.8\textwidth]{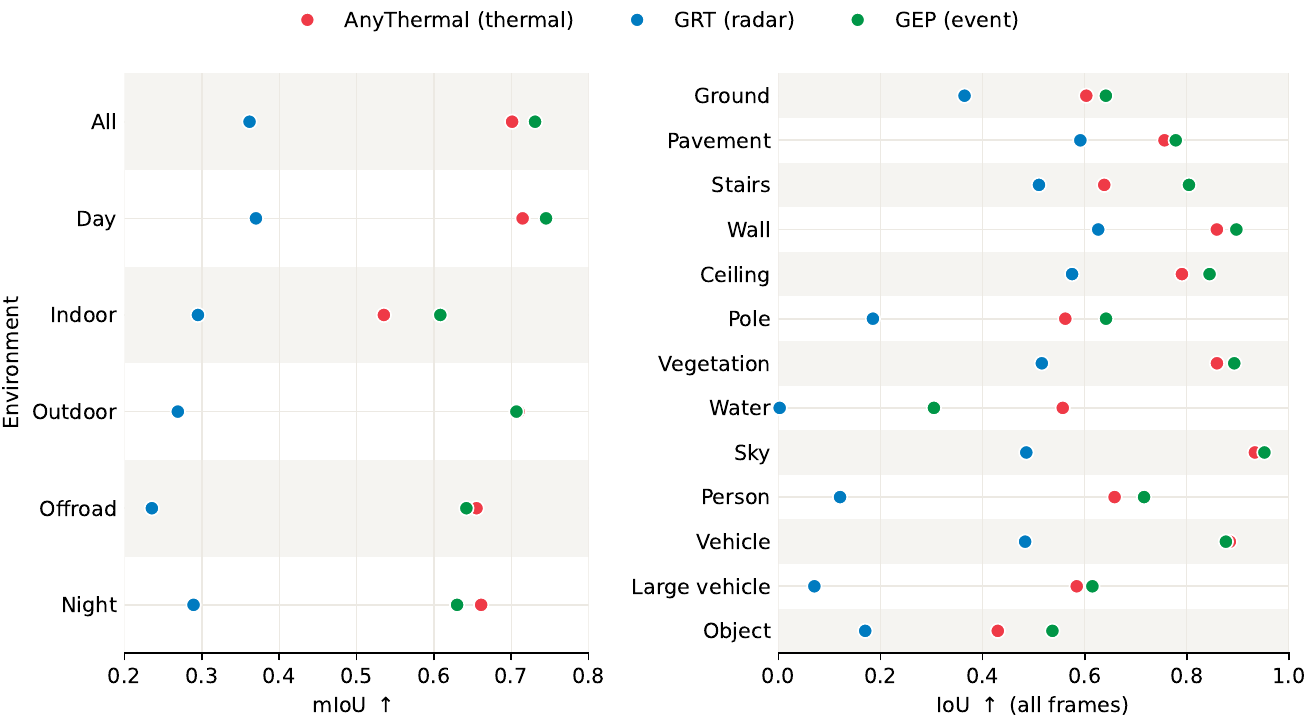}
  \caption{\textbf{Semantic segmentation benchmark} (test split, p100 models). Left: mIoU by environment. Right:
    per-class IoU over all frames; cycle is omitted as it accounts for less than 0.01\% of labeled pixels.
    AnyThermal and GRT are evaluated in the left thermal camera and GEP in the left event camera (central region),
    so frames and pixels differ between the two groups.}
  \label{fig:bench_seg}
\end{figure*}

\subsection{Overall Trends}
Based on our results (Tab.~\ref{tab:depth_env}), we draw the following conclusions:
\paragraph{Stereo RGB Is the Strongest Metric Method by Day} Fast-FoundationStereo attains the highest daytime $\delta_1$ (0.94 \vs at most 0.72) with an AbsRel of 0.19, but at night its AbsRel rises to 2.05, the worst of any method, as dark frames yield near-zero disparity that maps near surfaces to far depth. Five night traces dominate this error, which also explains its large 0--10\,m AbsRel. SSI largely mitigates this (night 0.28) but cannot recover the corrupted pixels.

\paragraph{Scale Dominates the Error of Metric Monocular, Radar, and Event Methods} SSI reduces their AbsRel by one to two thirds in every environment (day: MapAnything 0.23$\to$0.11, GEP 0.20$\to$0.10, GRT 0.21$\to$0.14), so unaligned rankings primarily reflect scale calibration rather than structure.

\paragraph{Thermal and Radar Are Illumination-Invariant} AnyThermal and GRT vary by at most 0.04 AbsRel across environments and are as accurate at night (0.12 and 0.13) as by day, making them the most accurate SSI methods at night. All RGB and event methods degrade at night, consistent with Fig.~\ref{fig:lighting}.

\paragraph{Indoor Scenes Favor Monocular RGB} MapAnything reaches 0.07 SSI AbsRel indoors, the best of any method in any environment, whereas AnyThermal and GRT perform worst there, plausibly owing to low thermal contrast at room temperature and high clutter and multipath for radar.

\paragraph{Depth Range Affects Error More than Environment} Under SSI, $1-\delta_1$ rises from 0.07--0.15 at 0--2\,m to 0.30--0.64 at 20--80\,m. GRT is the most accurate below 2\,m (SSI AbsRel 0.10) but degrades fastest with range and has no prediction beyond 20\,m.

\paragraph{Events Are Accurate but Miss Nearby Surfaces} On its central token region, GEP achieves the lowest SSI AbsRel by day (0.10), outdoors (0.10), and off-road (0.11), yet the highest 0--2\,m error among SSI methods (0.24), consistent with nearby textureless surfaces generating few events.

\subsection{Doppler Resolution}
\label{app:doppler}

By using a continuous-chirp radar modulation, \sysname\ enables ablating the number of chirps per frame (equivalently, the number of Doppler bins after range-Doppler processing), including for large values which cannot be achieved in hardware processing on this radar. We find that longer frames improve perception up to 128 Doppler bins (80\,ms temporal aperture), beyond which gains vanish, likely because motion blur (i.e., range and Doppler migration) outweighs the increased resolution.

\begin{figure}
\centering
\includegraphics[width=0.75\columnwidth]{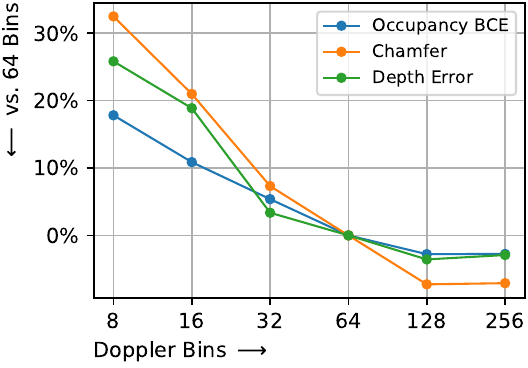}%
\vspace{-6pt}%
\caption{With equal context sizes (4096 tokens), higher Doppler resolutions (i.e., longer frames) improve radar perception up to 128 chirps (80\,ms temporal aperture), matching the setting selected for point cloud processing (App.~\ref{app:sensors}). Quality metrics (BCE loss, chamfer, and depth) are shown relative to the 64-bin default used by I/Q-1M~\cite{huang2025towards}.
}
\label{fig:doppler}
\end{figure}

\section{Semantic Segmentation Benchmark}
\label{app:semseg}

\paragraph{Task}
Given a single image from a non-RGB sensor (thermal, event or radar), a method predicts a per-pixel class in the
coarse ontology of App.~\ref{app:labels} (Tab.~\ref{tab:coarse_ontology}).
\subsection{Semantic Label Generation}
\paragraph{Label Transfer}
Labels are transferred from RGB once per second for each paired thermal--RGB frame. The stereo depth of the RGB pair
is z-buffered into the thermal camera; each thermal pixel is back-projected with this depth, transformed into the
rectified left RGB camera using the calibrated extrinsics, and assigned the panoptic pseudo-label
(App.~\ref{app:labels}) of the nearest pixel, so that labels are never blended across boundaries. Pixels at zero
disparity use the ray at infinity, which is exact for sky. Pixels without depth, outside the RGB view, or void in the
panoptic output remain void. Event labels are obtained identically in the undistorted left event camera
($1280{\times}720$), using event frames centered on the triggers synchronized with the RGB images.

\paragraph{Untrusted Regions in RGB-Derived Labels}
Since transferred labels are only as reliable as their RGB source, we void them where the RGB is unreliable:
\begin{itemize}
  \item \emph{Underexposure:} the mean luma over a $31{\times}31$ window is below 10.
  \item \emph{Saturation:} the pixel lies within 2\,px of a pixel with luma ${\geq}250$ (glare, blown highlights).
    Sky is exempt, as overexposed sky is still labeled correctly, and is instead checked by the following rule.
  \item \emph{Unconfirmed sky:} as sky appears cold in thermal, a sky label is retained only if it connects, without
    crossing a thermal edge, to a region at least 200 raw counts colder than the remaining labeled pixels. This
    preserves clear sky, clouds and overcast, while voiding glass, canopy or buildings mislabeled as sky.
\end{itemize}

\subsection{Metrics}
For each split (all, day, indoor, outdoor, off-road and night), a single confusion matrix is accumulated over all
labeled pixels. We report mIoU and per-class IoU. To prevent sparse classes from dominating mIoU, a class is included in a split's mean only if it
accounts for at least 0.01\% of that split's labeled pixels.

\subsection{Baselines}
All baselines are trained on the full training split (p100) and cover all labeled pixels.
\textbf{AnyThermal}~\cite{maheshwari2026anythermal} uses a lightweight non-linear head trained with a Dice loss on the thermal labels.
\textbf{GRT}~\cite{huang2025towards} (radar) predicts classes in the RGB view, which are transferred into the thermal
camera following the label-transfer procedure. \textbf{GEP}~\cite{gep} (events) fine-tunes its Stage-1 encoder and
Stage-2 transformer end-to-end with a linear patch-wise head and convolutional refinement, and is evaluated on its
central token region in the event camera (App.~\ref{app:depth}).

\subsection{Overall Trends}
\paragraph{Thermal and Events Recover Most Scene Semantics without RGB} AnyThermal and GEP reach 0.701 and 0.731 mIoU. Large, extended classes approach saturation (sky 0.93--0.95, wall 0.86--0.90, vegetation 0.86--0.89, vehicle 0.88), whereas thin and small classes remain challenging (pole 0.56--0.64, object 0.43--0.54).

\paragraph{Thermal Is the Most Robust at Night} From day to night, AnyThermal loses 0.054 mIoU and GEP 0.115, falling below AnyThermal (0.630 \vs 0.661); outdoors and off-road, both are within 0.015. As underexposed regions are voided, performance in complete darkness is not assessed.

\paragraph{Indoor Scenes Are the Hardest for Every Sensor} Indoors, mIoU drops to 0.535 / 0.295 / 0.608, primarily due to classes that are rare indoors: AnyThermal predicts indoor ground (0.13\% of indoor labeled pixels) mostly as pavement and indoor vegetation as wall. Room-temperature surfaces further provide little thermal contrast.

\paragraph{Each Modality Has Complementary Strengths} Thermal clearly leads only on water (0.557 \vs 0.304 for events), owing to its distinct temperature and emissivity and its scarcity of stable events. Events lead on stairs (0.804 \vs 0.638), whose high-contrast edges are well captured by the event camera.

\paragraph{Radar Captures Geometry Rather than Objects} GRT performs reasonably on large surfaces resolved by its occupancy grid (wall 0.63, pavement 0.59, ceiling 0.58, stairs 0.51) but largely fails on small or thin classes (person 0.12, pole 0.19, object 0.17, large vehicle 0.07, water 0.00) due to its coarse angular resolution.

\subsection{Limitations}
The labels are pseudo-labels: an RGB model's output carried by geometry, not human annotation. They inherit the
errors of the panoptic model, which are worst on rare classes (water, cycle, large vehicle) and small objects. They
also inherit the errors of the projection, at thin structures, at depth edges, and from about 1\,px of extrinsic
error. The untrusted-region rules remove the regions where the RGB is known to be unreliable, but what they keep is
not verified pixel by pixel. Void pixels (dark, overexposed, unconfirmed sky, no depth) are not scored, so the
benchmark cannot measure a sensor's advantage in exactly the regions where RGB fails.

\end{document}